\pdfoutput=1 
\documentclass[11pt]{article}

\usepackage{microtype}
\usepackage{graphicx}
\usepackage{booktabs}
\usepackage{amsmath}
\usepackage{amsfonts}

\usepackage{amssymb}
\usepackage{bm}
\usepackage{enumitem}
\usepackage{xspace}
\usepackage{multirow}
\usepackage{float}
\usepackage{ziplab-tech-report}

\usepackage{multirow}
\usepackage{colortbl}
\usepackage{textcomp}
\usepackage{pifont}
\usepackage{bm}
\usepackage{microtype}
\usepackage{makecell}
\usepackage{tabularx}
\usepackage{stfloats}
\newcolumntype{Y}{>{\centering\arraybackslash}X}

\renewcommand{\paragraph}[1]{\vspace{.5em}\noindent\textbf{#1.}}

\DeclareMathOperator*{\argmax}{arg\,max}

\newcommand{\method}{UniGaussianGPT\xspace}
\newcommand{\na}{\mbox{\textendash}}
\newcommand{\cmark}{\ding{51}}

\definecolor{grouprowcolor}{HTML}{FBE3CB}
\definecolor{oursrowcolor}{HTML}{DDF0D2}
\definecolor{bestcellcolor}{HTML}{CFE0F5}

\newcommand{\oursrow}{\rowcolor{oursrowcolor}}
\newcommand{\best}[1]{\cellcolor{bestcellcolor}\textbf{#1}}
\newcommand{\bestbox}[1]{{\setlength{\fboxsep}{1pt}\colorbox{bestcellcolor}{\textbf{#1}}}}

\makeatletter
\def\slot@grab\includegraphics#1{\def\slot@file{#1}}
\newcommand{\slot}[3]{%
  \begingroup\slot@grab#3%
  \parbox[c][#2][c]{#1}{\centering\includegraphics[width=#1,height=#2,keepaspectratio]{\slot@file}}%
  \endgroup}
\makeatother
\newlength{\sg}\newlength{\rowlw}\newlength{\ph}\newlength{\wa}\newlength{\wb}
\newlength{\hc}\newlength{\gapcol}

\newlength{\qfW}\newlength{\qfH}\newlength{\qfG}\newlength{\qfL}
\newsavebox{\qfbox}
\makeatletter
\def\qf@grab\includegraphics#1{\def\qf@file{#1}}
\def\qf@cut#1 #2 #3 #4\@nil{%
  \sbox\qfbox{\includegraphics{\qf@file}}%
  \edef\qf@args{trim={\the\dimexpr#1\wd\qfbox\relax} {\the\dimexpr#2\ht\qfbox\relax}
    {\the\dimexpr#3\wd\qfbox\relax} {\the\dimexpr#4\ht\qfbox\relax},clip,
    width=\the\qfW,height=\the\qfH}%
  \expandafter\includegraphics\expandafter[\qf@args]{\qf@file}}
\newcommand{\qimg}[2][0 0 0 0]{%
  \parbox[c][\qfH][c]{\qfW}{\centering\qf@grab#2\expandafter\qf@cut#1\@nil}}
\makeatother
\newcommand{\qgap}{\hspace{\qfG}}
\newcommand{\qhd}[1]{\makebox[\qfW]{\scriptsize #1}}
\newcommand{\qrow}[1]{\parbox[c][\qfH][c]{\qfL}{\centering\rotatebox{90}{\scriptsize #1}}}
\newcommand{\qhdrow}{\makebox[\qfL]{}}
\newcommand{\qhdskip}{\par\vspace{1pt}}
\newcommand{\qrowskip}{\par\vspace{\qfG}}
\newcommand{\qbandskip}{\par\vspace{3pt}}

\makeatletter
\@ifpackageloaded{lineno}{%
  \ifdefined\IfFormatAtLeastTF
    \IfFormatAtLeastTF{2025-06-01}{%
      \IfHookEmptyTF{build/column/before}{}{%
      \RemoveFromHook{build/column/before}[lineno]%
      \AddToHook{build/column/after}[cvprlinenofix]{%
        \setbox\@outputbox\vbox{%
          \boxmaxdepth\@maxdepth
          \protected@write\@auxout{}{%
            \string\def\string\@LN@column{\if@firstcolumn1\else2\fi}}%
          \box\@outputbox}}}%
    }{}%
  \fi
}{}
\makeatother

\AtBeginDocument{\hfuzz=0pt\vfuzz=0pt}

\usetikzlibrary{arrows.meta,positioning}

\usepackage{hyperref}
\usepackage[capitalize]{cleveref}
\crefname{section}{Sec.}{Secs.}
\Crefname{section}{Section}{Sections}
\crefname{table}{Tab.}{Tabs.}
\Crefname{table}{Table}{Tables}

\newcommand{\reporttitle}{UniGaussianGPT: Unified Autoregressive Understanding and Generation of Composable 3D Gaussian Scenes}
\newcommand{\reportauthors}{Yuchen~Xie$^{1,*}$ \hspace{0.7em} Weijie~Wang$^{2,*}$ \hspace{0.7em} Zihui~Gao$^{1}$ \hspace{0.7em} Qihang~Cao$^{1}$\\ Jinghao~Guo$^{1}$ \hspace{0.7em} Donny~Y.~Chen$^{3}$ \hspace{0.7em} Jia-Wang~Bian$^{1,\dagger}$}
\newcommand{\reportaffiliations}{$^{1}$ Nanyang Technological University \quad $^{2}$ Zhejiang University \quad $^{3}$ Monash University}
\newcommand{\reportproject}{\url{https://aresxie.top/unigaussiangpt/}}
\newcommand{\reportemail}{\href{mailto:jiawang.bian@ntu.edu.sg}{\nolinkurl{jiawang.bian@ntu.edu.sg}}}
\newcommand{\reportfootnote}{Equal contribution. $^{\dagger}$ Corresponding author.}
\newcommand{\reportpdfauthors}{Yuchen Xie, Weijie Wang, Zihui Gao, Qihang Cao, Jinghao Guo, Donny Y. Chen, Jia-Wang Bian}
\newcommand{\reportlogoheight}{0.6cm}

\techreportsetlogoheight{\reportlogoheight}
\techreportdate{}
\techreportconference{}
\techreportcode{}
\techreportproject{\reportproject}
\techreportemail{\reportemail}
\techreportorcid{}
\techreportkeywords{}
\techreportfootnote{\reportfootnote}
\newcommand{\reportwordmarkheight}{0.42cm}
\techreportwordmark{\includegraphics[height=\reportwordmarkheight]{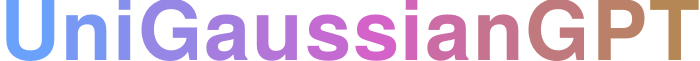}}

\techreportlogos{%
  \raisebox{-0.5\height}{\includegraphics[height=\reportlogoheight]{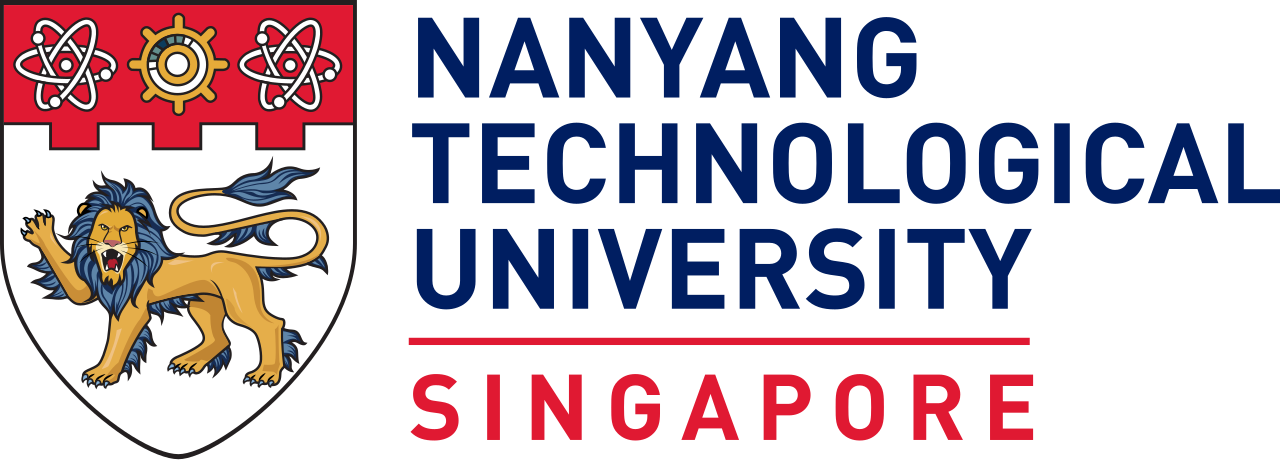}}\hspace{0.9em}
  \raisebox{-0.5\height}{\includegraphics[viewport=0 0 176 176,clip,height=\reportlogoheight]{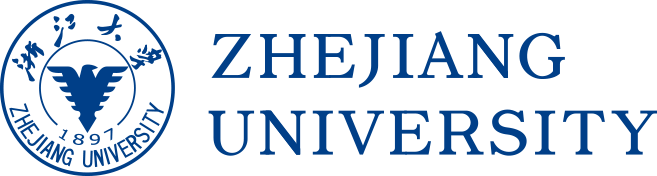}}\hspace{0.2em}%
  \raisebox{-0.5\height}{\includegraphics[viewport=208 20 657 145,clip,height=\reportlogoheight]{figures/logos/zju-logo-cropped.png}}\hspace{0.9em}
  \raisebox{-0.5\height}{\includegraphics[viewport=0 11 261 294,clip,height=\reportlogoheight]{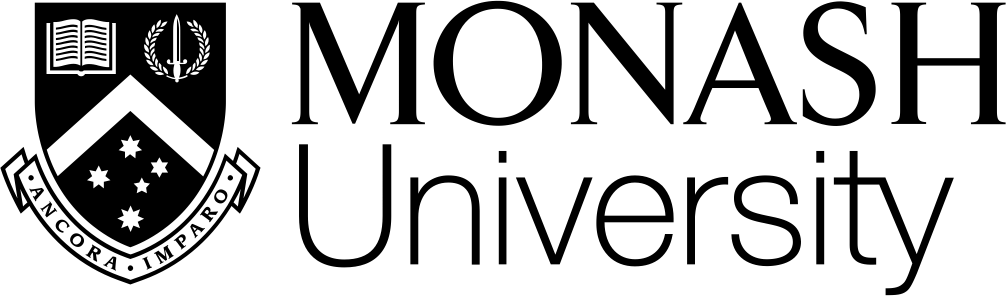}}\hspace{0.2em}%
  \raisebox{-0.5\height}{\includegraphics[viewport=291 0 1006 296,clip,height=\reportlogoheight]{figures/logos/monash-university-logo-cropped.png}}%
}
\makeatletter
\patchcmd{\ziplabmaketitle}{\includegraphics[width=2.6cm]{\ziplabreportwordmark}}{\ziplabreportwordmark}{}{\PackageError{main}{Could not patch the wordmark}{}}
\patchcmd{\ziplabmaketitle}{0.25\linewidth}{0.45\linewidth}{}{\PackageError{main}{Could not patch the wordmark slot}{}}
\patchcmd{\ziplabmaketitle}{0.74\linewidth}{0.54\linewidth}{}{\PackageError{main}{Could not patch the logo slot}{}}
\makeatother

\hypersetup{
  colorlinks=true,
  linkcolor=ziplabblue,
  citecolor=ziplabblue,
  urlcolor=ziplabblue,
  pdftitle={\reporttitle},
  pdfauthor={\reportpdfauthors}
}

\renewenvironment{abstract}{}{}

\newif\ifincludesupp
\includesupptrue

\begin{document}

\ziplabmaketitle{\reporttitle}{\reportauthors}{\reportaffiliations}{}
\ziplabendtitle{\begin{abstract}
Recent 3D generative models mostly refine whole scenes through diffusion. Autoregressive models offer a complementary paradigm that builds Gaussian scenes step by step from what already exists. Yet the resulting scenes are neither recognizable nor complete, as they carry no semantics and rendering-driven fitting leaves occluded surfaces hollow. We introduce \textbf{\method}, a unified autoregressive framework that recognizes content as it builds composable 3D Gaussian scenes. Because each cell holds an object fragment, naming it requires the same object-level context that decides what comes next. A per-cell readout therefore predicts categories after each feature token in the shared causal state, adding no tokens. To prevent hollow objects, complete targets and 3D attribute supervision preserve surfaces rendering rarely sees. On 3D-FRONT, \method achieves state-of-the-art semantic segmentation, visual fidelity, and layout coherence, surpassing dedicated 3D and multi-view segmenters. Ablations further confirm that semantic supervision improves generated layouts. 
\end{abstract}
}

\begin{figure}[H]
\centering
\setlength{\wa}{0.28\textwidth}%
\setlength{\gapcol}{12pt}%
\setlength{\sg}{2pt}%
\setlength{\rowlw}{12pt}%
\def\tileratio{1}%
\setlength{\wb}{\dimexpr(\textwidth-\wa-\gapcol-5\sg-1pt)/6\relax}%
\setlength{\hc}{\tileratio\wb}%
\setlength{\ph}{\dimexpr\rowlw+3\hc+2\sg\relax}%
\def\thead#1{\parbox[c][\rowlw][c]{\wb}{\centering\small\rmfamily #1}}%
\def\thpair{\thead{RGB}\hspace{\sg}\thead{Semantics}}%
\def\tpair#1#2{\slot{\wb}{\hc}{#1}\hspace{\sg}\slot{\wb}{\hc}{#2}}%
\begin{minipage}[c]{\wa}%
  \slot{\wa}{\ph}{\includegraphics{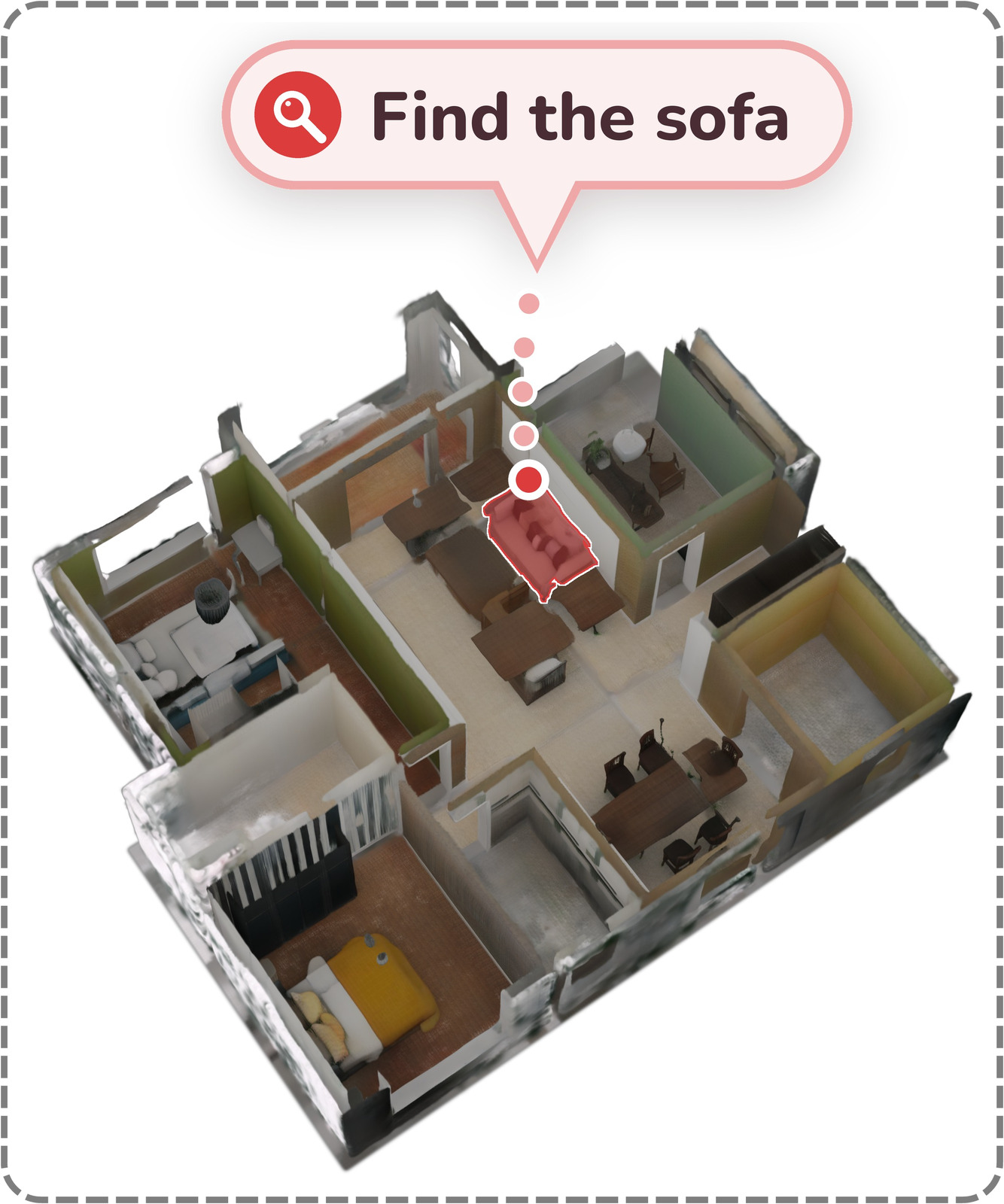}}%
\end{minipage}%
\hspace{\gapcol}%
\begin{minipage}[c]{\dimexpr6\wb+5\sg\relax}%
  \offinterlineskip
  \tpair{\includegraphics{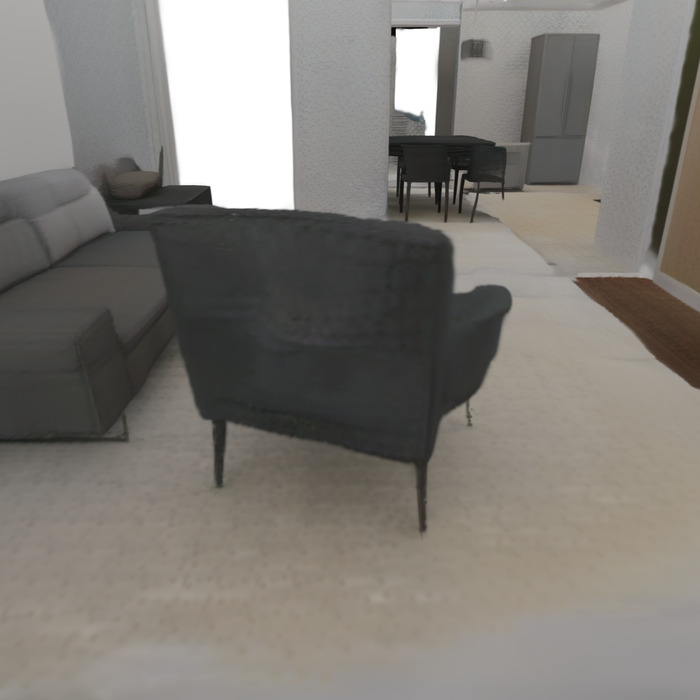}}{\includegraphics{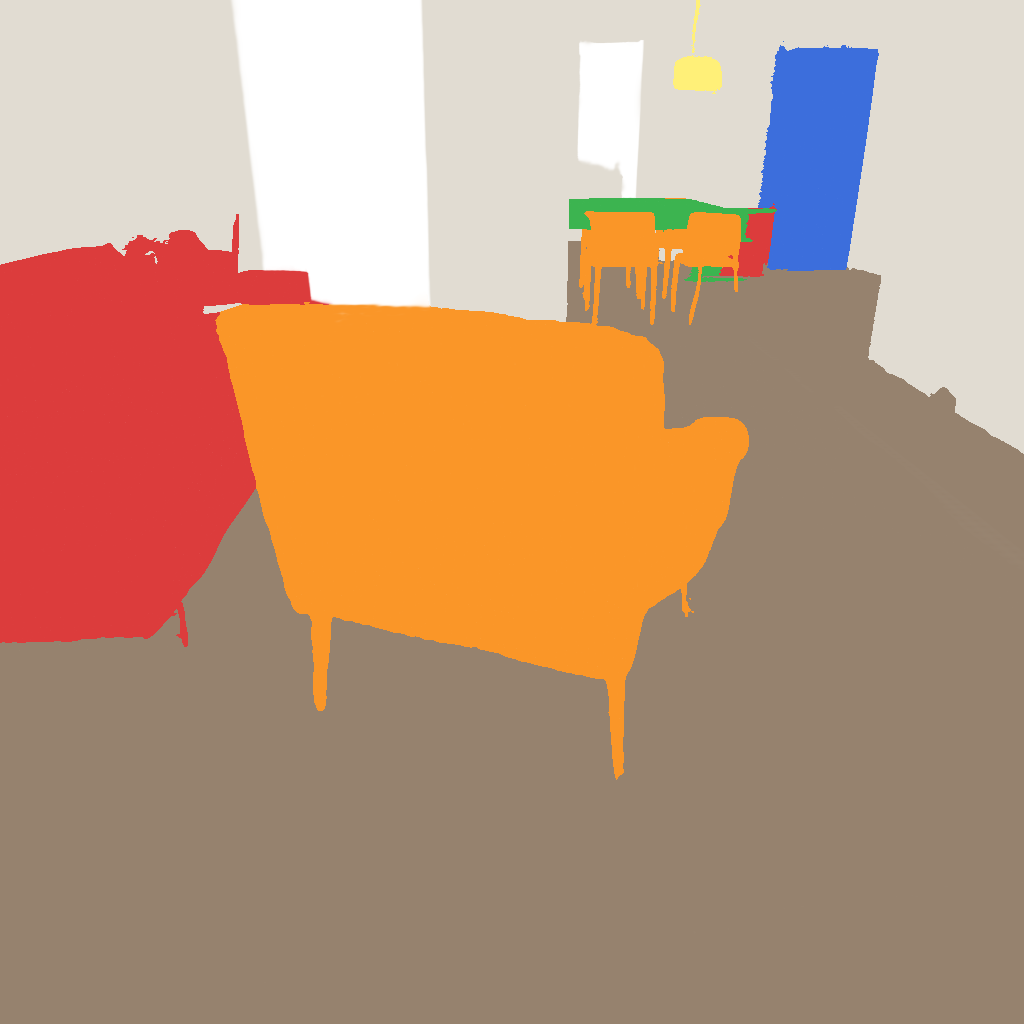}}\hspace{\sg}%
  \tpair{\includegraphics{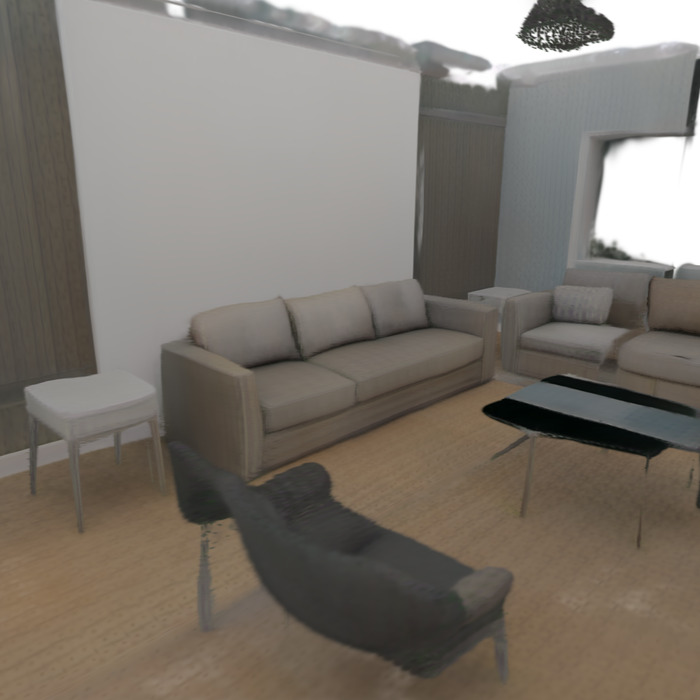}}{\includegraphics{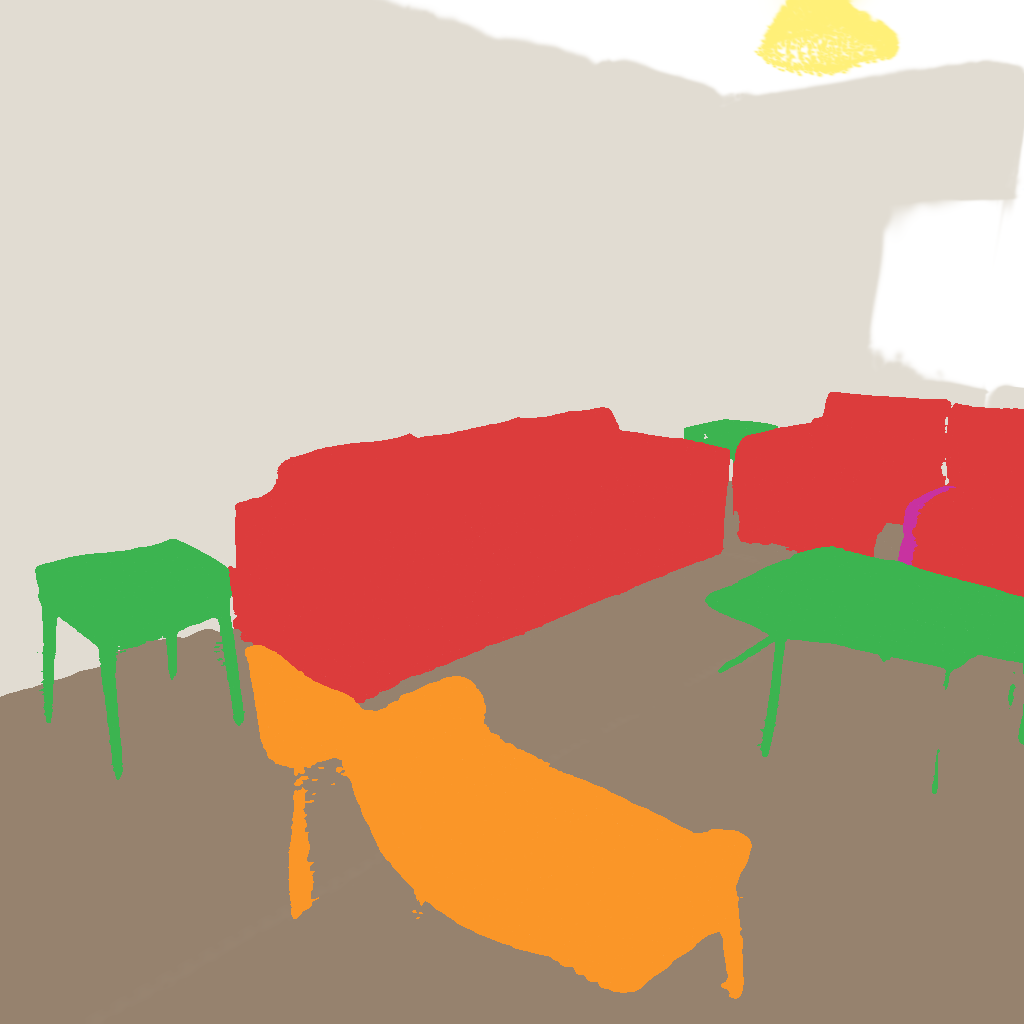}}\hspace{\sg}%
  \tpair{\includegraphics{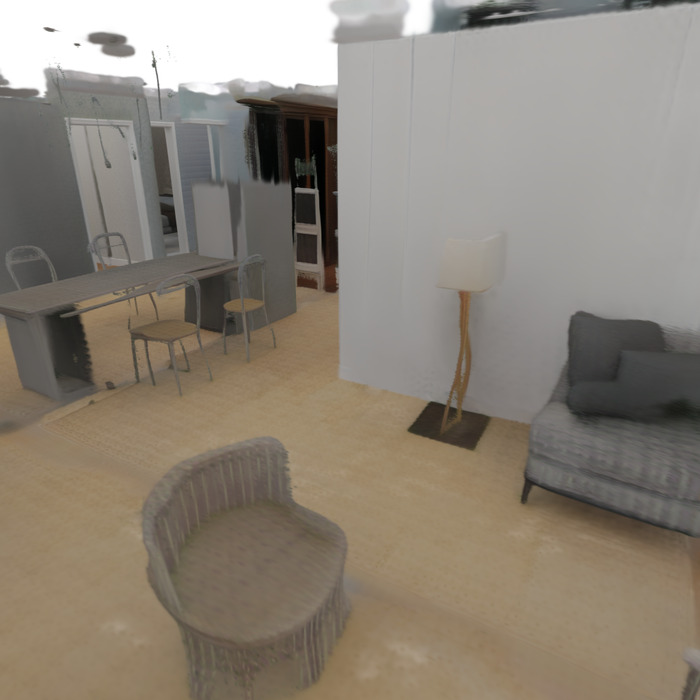}}{\includegraphics{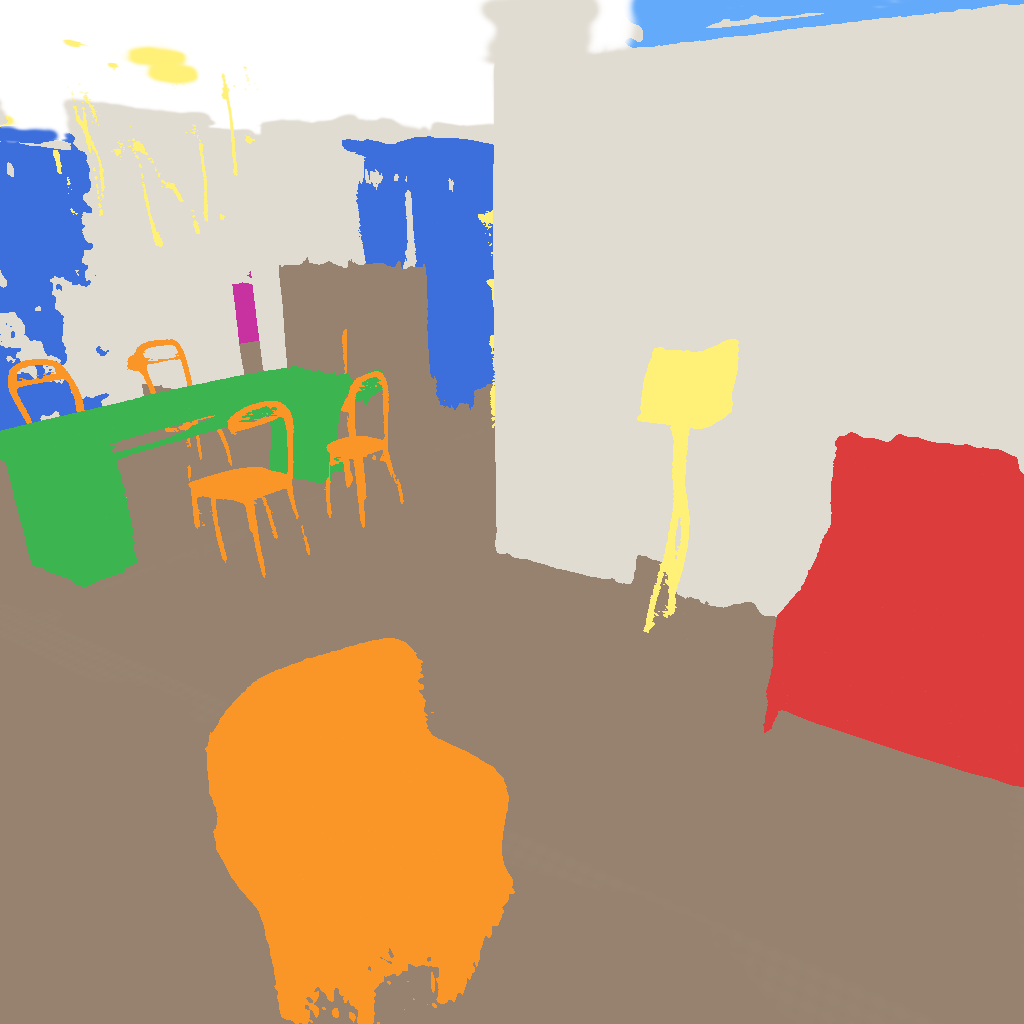}}\par\vskip\sg
  \tpair{\includegraphics{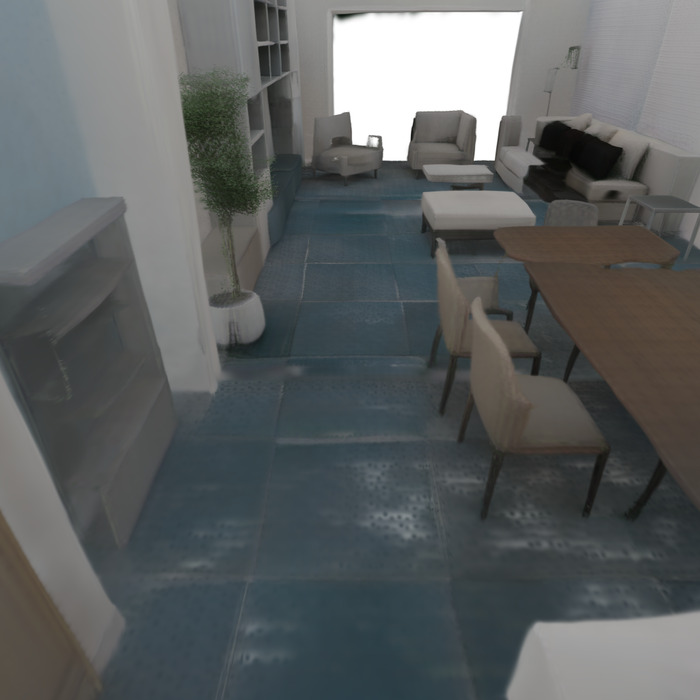}}{\includegraphics{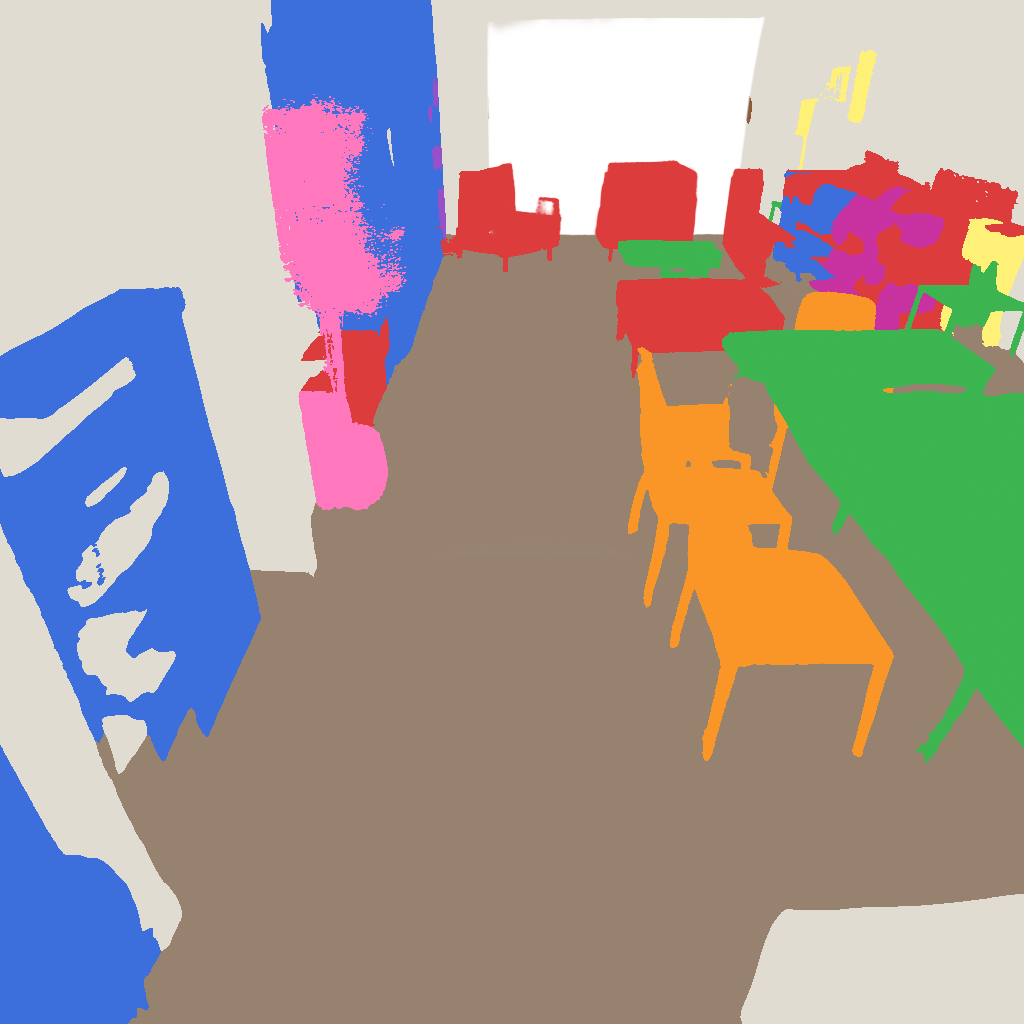}}\hspace{\sg}%
  \tpair{\includegraphics{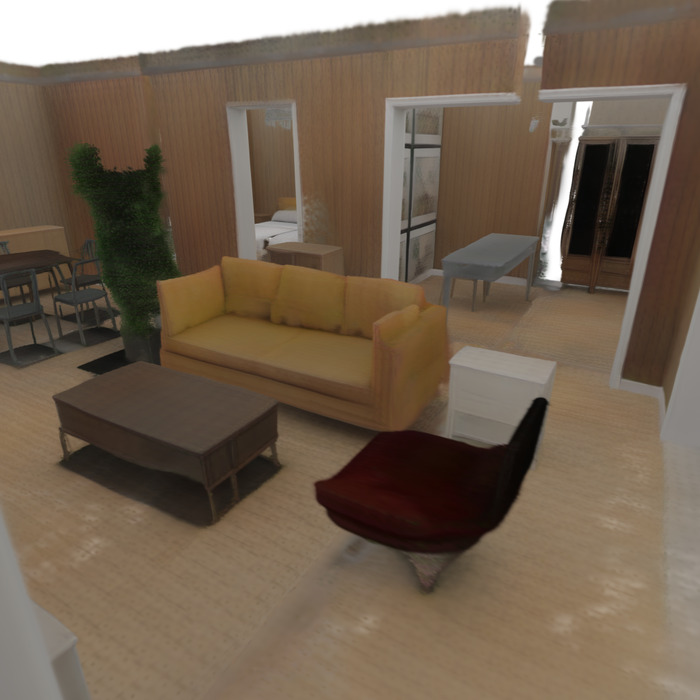}}{\includegraphics{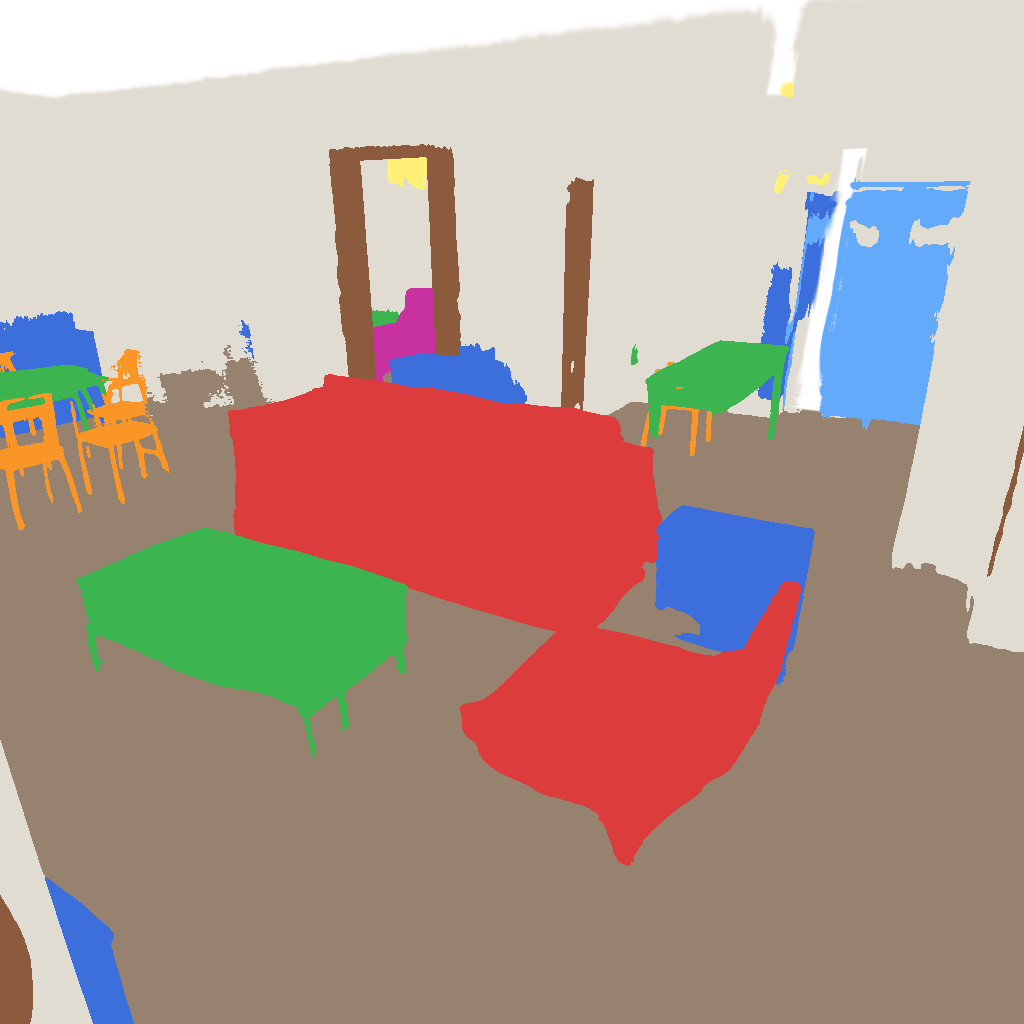}}\hspace{\sg}%
  \tpair{\includegraphics{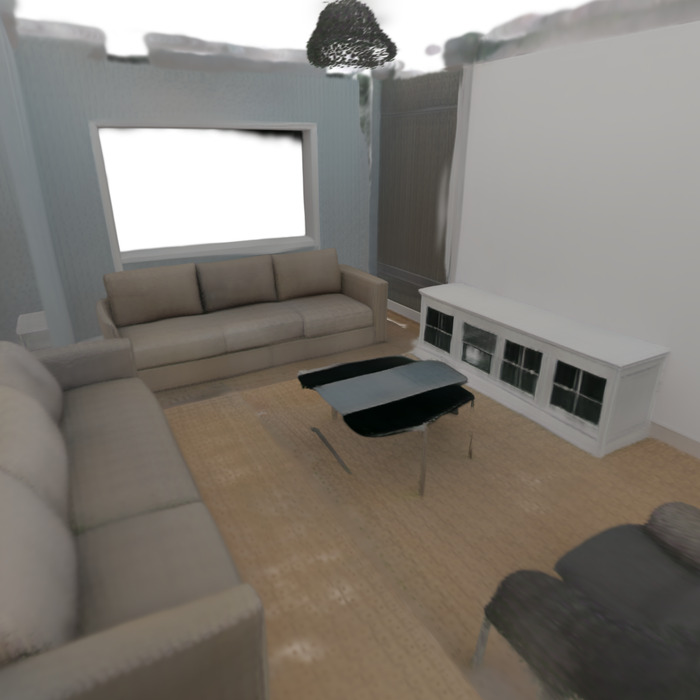}}{\includegraphics{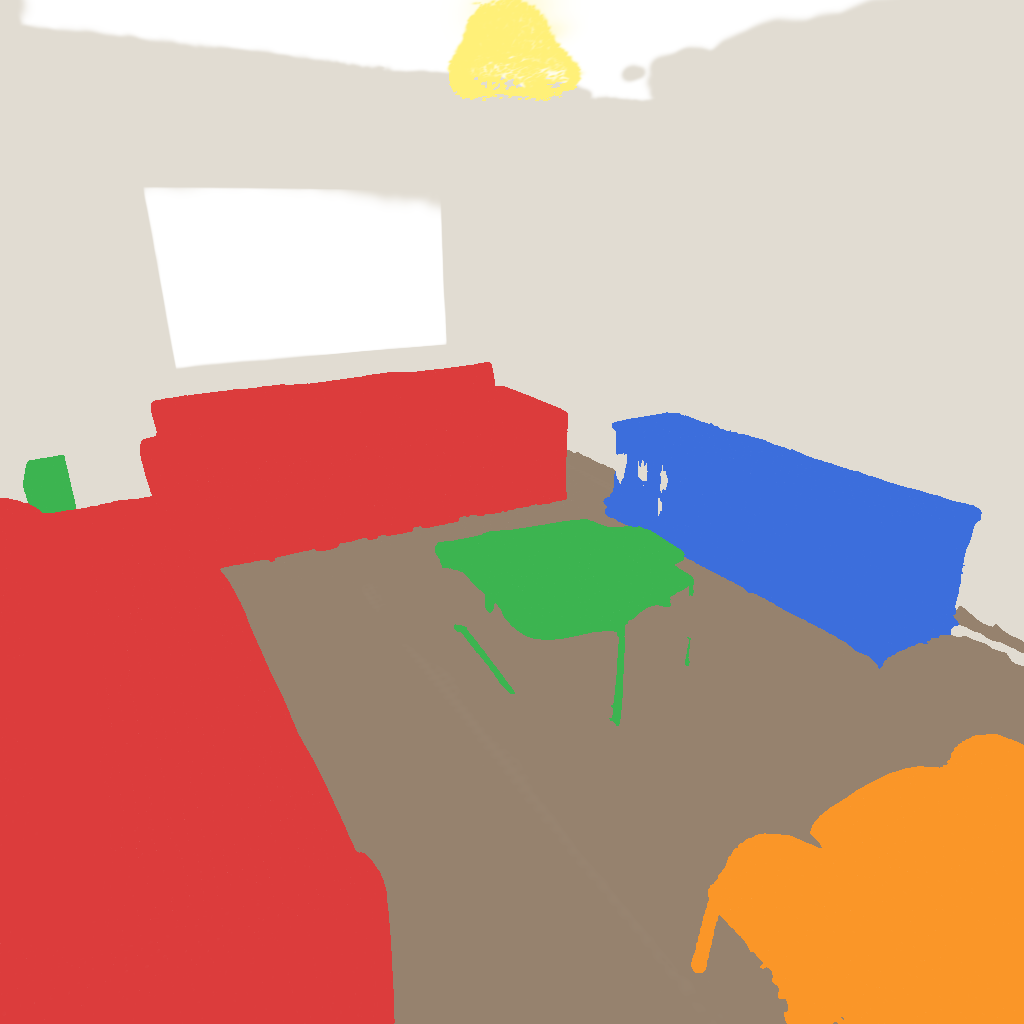}}\par\vskip\sg
  \tpair{\includegraphics{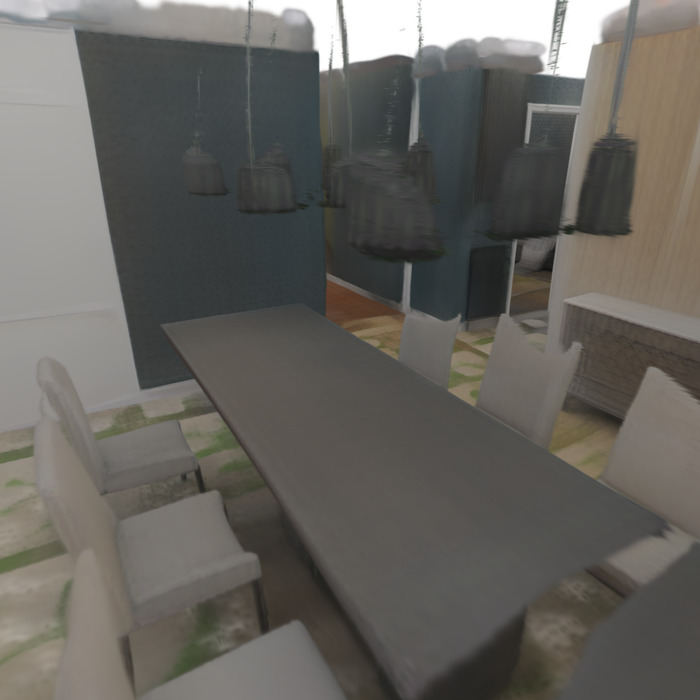}}{\includegraphics{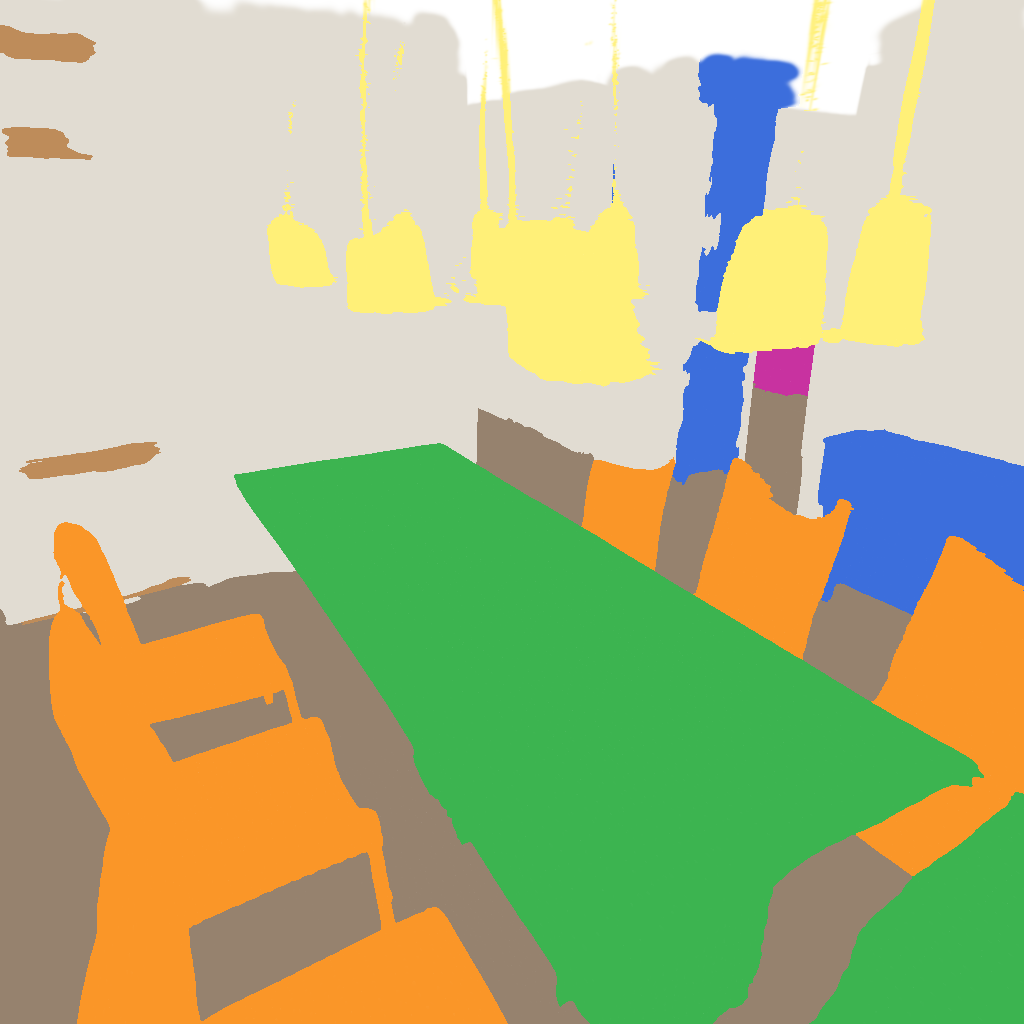}}\hspace{\sg}%
  \tpair{\includegraphics{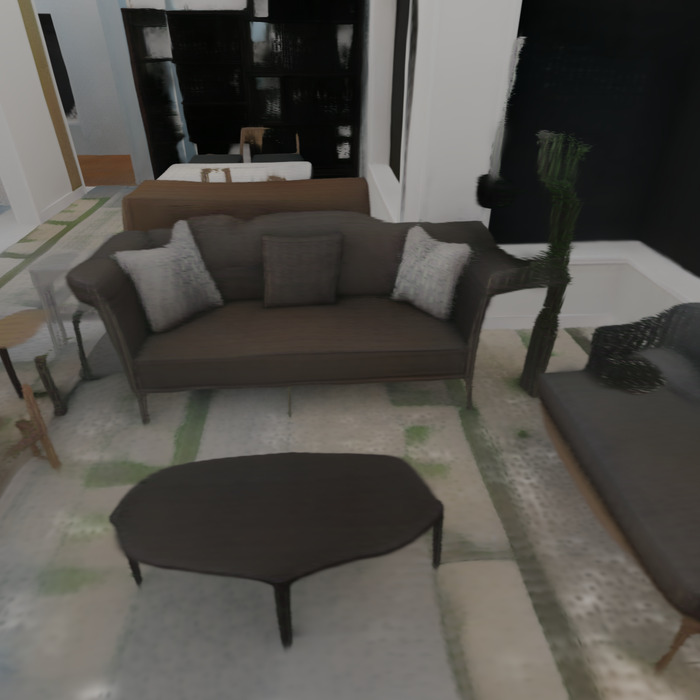}}{\includegraphics{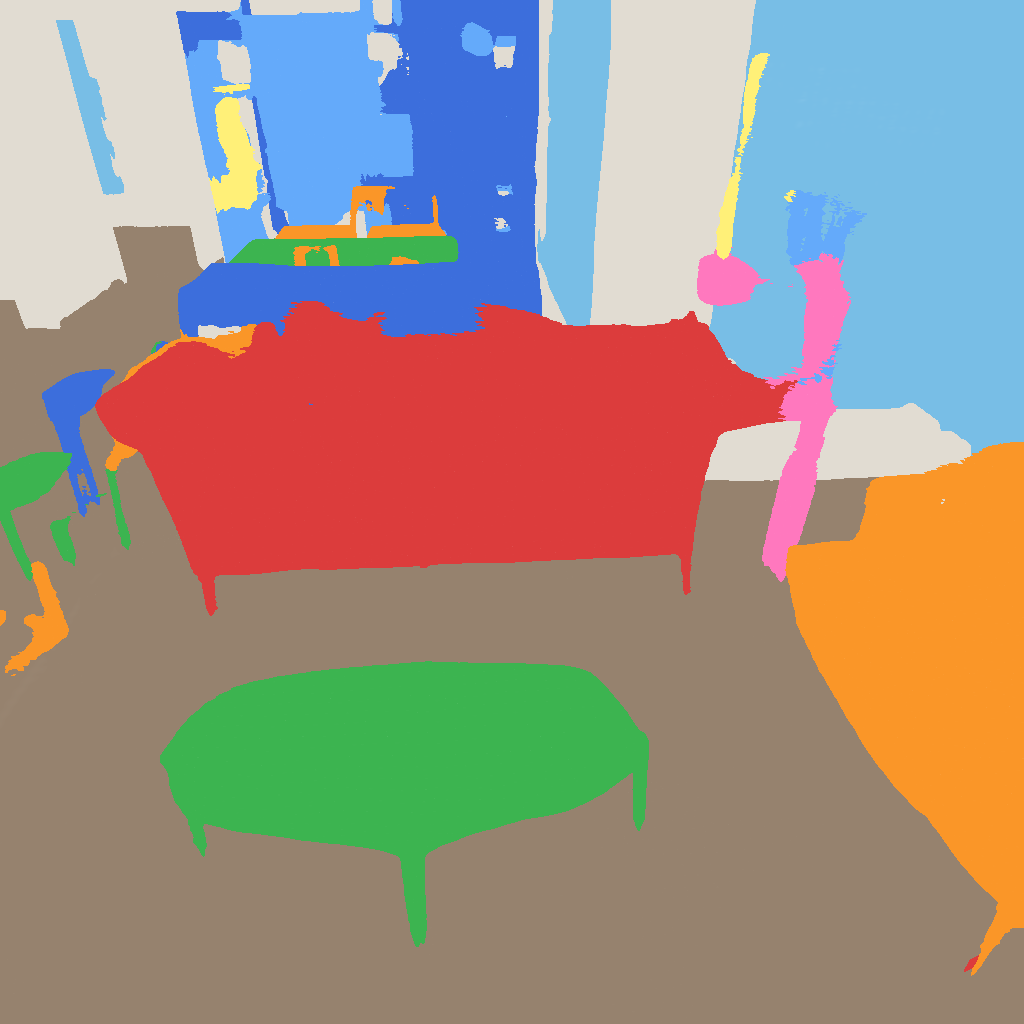}}\hspace{\sg}%
  \tpair{\includegraphics{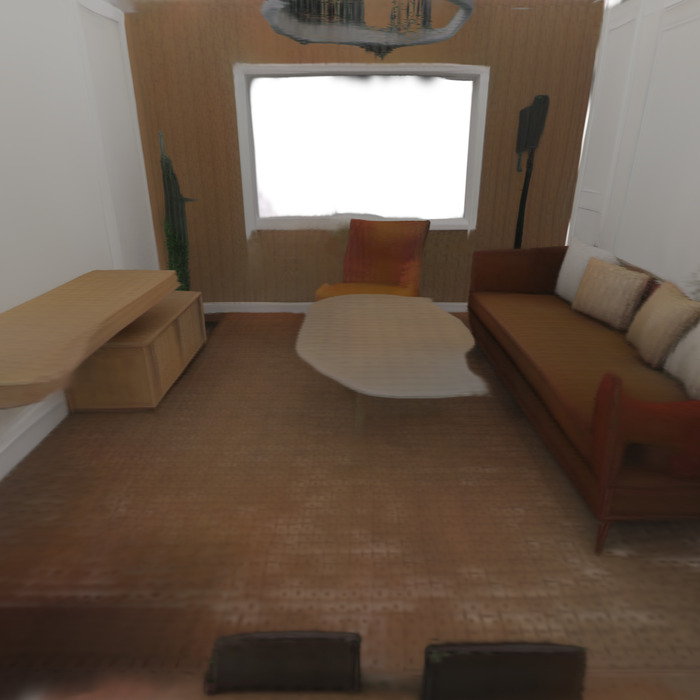}}{\includegraphics{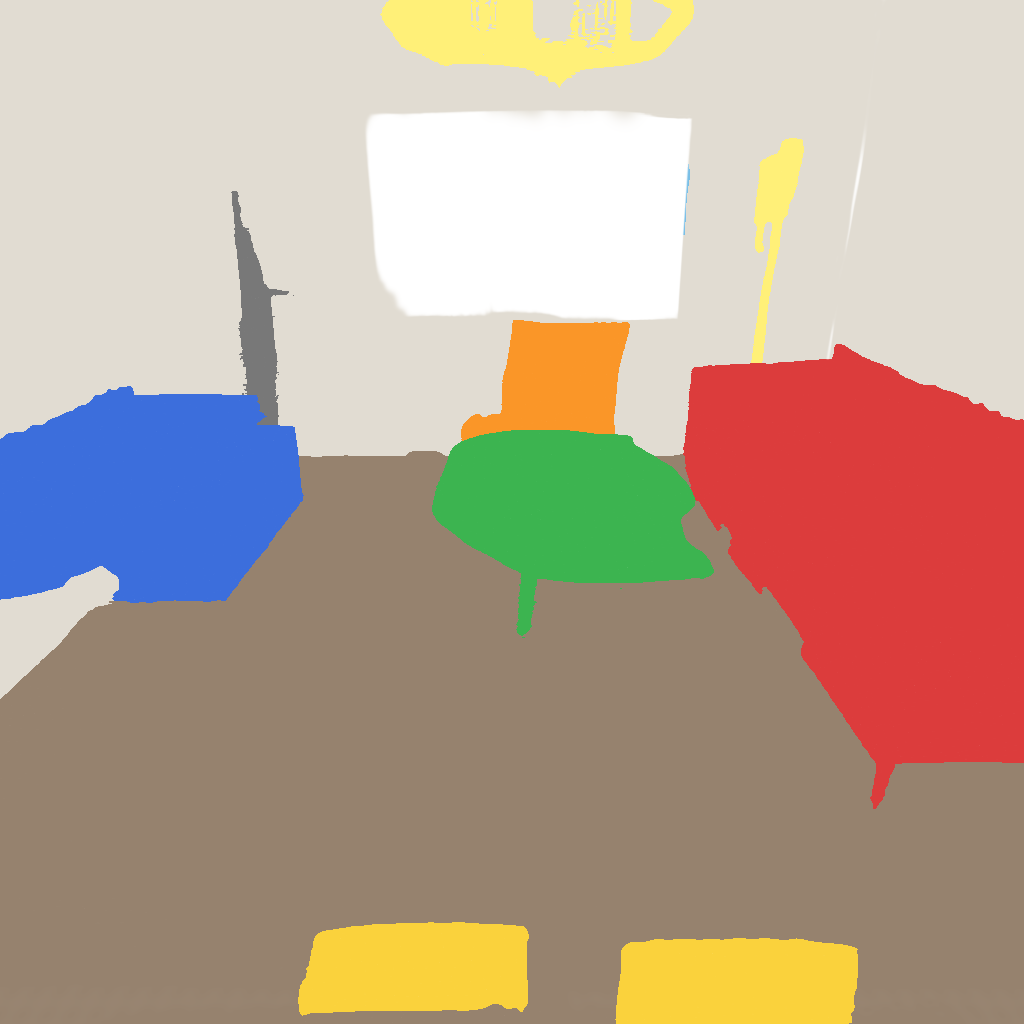}}\par
  \thpair\hspace{\sg}\thpair\hspace{\sg}\thpair\par
\end{minipage}
\caption{\textbf{\method recognizes scene content as it generates it autoregressively.} \textbf{Left}\,\,In a generated house-scale scene, predicted categories provide direct access to explicit 3D content, such as selecting Gaussians labeled \emph{sofa}. \textbf{Right}\,\,Generated scenes rendered in RGB and with their predicted categories. Scene tokens and semantic labels are produced from shared autoregressive states as scene generation~proceeds.}
\label{fig:teaser}
\end{figure}

\section{Introduction}
\label{sec:intro}

3D scene generation aims to synthesize environments with coherent appearance and spatial structure. Gaussian scene representations~\cite{kerbl20233d} make this content explicit and renderable from different viewpoints. Most recent generators use diffusion or flow matching to refine whole scenes jointly through iterative latent denoising~\cite{roessle2024l3dg,wu2024blockfusion,meng2025lt3sd,li2026worldgrow}. Yet scene construction also involves completing partial environments and extending existing ones, where each addition must fit the content already present and leave it fully intact.

Autoregressive (AR) modeling offers a complementary paradigm that builds Gaussian scenes step by step, retaining realized content as a token prefix and predicting what comes next~\cite{von2026gaussiangpt}. Because the prefix stays fixed as new tokens are appended, construction proceeds from available context without repeatedly denoising it. Generation and completion therefore share one prediction rule across different starting prefixes. This incremental structure provides a natural basis for joint understanding and generation because the state that adds content summarizes everything constructed so far.

Yet a renderable Gaussian scene remains an undifferentiated \emph{surface soup} when its generator exposes geometry and appearance without component identity. While a separate semantic predictor~\cite{ye2024gaussian,qin2024langsplat,wu2024opengaussian,li2025scenesplat} can label the final output, it leaves the generative state unaware of the objects being constructed. Moreover, photometric fitting and compression prioritize visible surfaces. Plausible renderings thus conceal hollow object shells with missing backs and undersides alongside holes in the floor beneath them. Moving beyond view-only surface soups to decomposable scenes of complete 3D components therefore requires both semantic identity in the generative state and preserved hidden geometry.

We introduce \method, a unified autoregressive framework for understanding and generating composable 3D Gaussian scenes with complete components (\cref{fig:teaser}). Our key insight is that the state that decides how a scene continues should also identify what the scene contains. Recognizing a chair beside a table and deciding what belongs around it draw on the same spatial relationships. We therefore learn recognition inside the generative state so that semantic supervision shapes the representation that builds the scene.

Where prior work serializes each occupied grid cell into a position token and a feature token for generation alone, we predict one of 20 indoor categories right after each realized feature token. This aligns recognition with observed or sampled cell content without adding tokens or sequence length. Because each cell holds only a local fragment and its token summarizes just its neighborhood, a lightweight per-cell readout leaves cross-cell reasoning to the shared transformer. Its causal state thus carries object context that both guides continuation and labels each decoded Gaussian.

Semantic labels alone, however, do not make a generated scene decomposable if its objects remain hollow shells. Because prior Gaussian scene data are fitted to multi-view images of furnished rooms, hidden surfaces are never observed. Objects thus fuse with their surroundings. We instead assemble each scene from its parts by converting complete furniture meshes~\cite{fu20213dfuture} in isolation and placing them in separately fitted empty rooms. Because rendering losses alone let hidden primitives fade during tokenization, we match Gaussian attributes in 3D, so occluded backs, undersides, and covered floors survive nearly as well as visible ones. Generated scenes are therefore composable, with every Gaussian labeled and hidden geometry kept. Furniture can be moved, removed, or duplicated over an intact floor (\cref{fig:edit}).

This design yields state-of-the-art semantic segmentation, visual fidelity, and layout coherence on 3D-FRONT~\cite{fu20213d} and outperforms dedicated 3D and multi-view segmenters. Ablations further show that semantic supervision consistently improves generated layouts, whereas heavier semantic readouts absorb scene context and thus hurt continuation.

In summary, our main contributions are as follows.
\begin{itemize}
\item We propose \textbf{\method}, a unified autoregressive framework that learns Gaussian scene generation and semantic recognition within one shared causal state.
\item \method produces composable scenes in which every Gaussian carries a category and occluded surfaces are preserved. This enables object-level editing and potential uses in interactive world modeling and robot learning.
\item Controlled experiments on 3D-FRONT establish state-of-the-art semantic segmentation, generation, and completion with one model. They also show that semantic learning improves the layouts of the scenes it generates.
\end{itemize}

\section{Related work}
\label{sec:related}

\begin{figure*}[t]
\centering
\includegraphics[width=\textwidth]{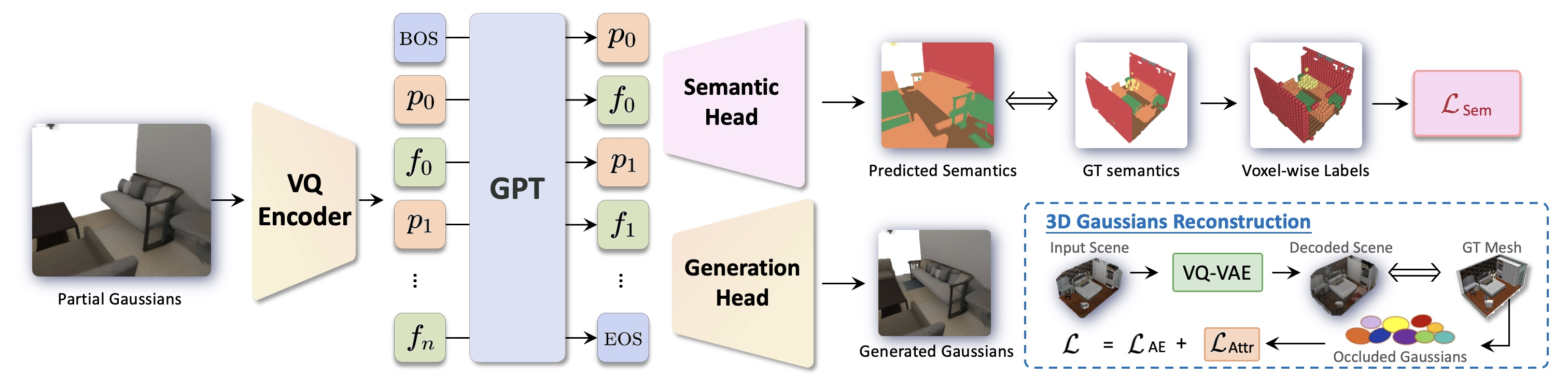}
\caption{\textbf{Unified autoregressive understanding and generation.} A causal transformer models position and feature tokens $p_i,f_i$ of a Gaussian scene. The state after each realized feature token resolves how the scene continues (generation head) and what the cell contains (semantic head, \cref{sec:head}). Semantic supervision shapes the same states that drive continuation. \textbf{Dashed box}\,\,Complete assets and empty rooms supply the scene targets, and the tokenizer's 3D attribute loss $\mathcal{L}_{\mathrm{attr}}$ complements $\mathcal{L}_{\mathrm{AE}}$ to preserve occluded content (\cref{sec:attr}).}
\label{fig:method}
\end{figure*}

\paragraph{3D scene generation}
Scene generation has been studied through both asset composition and direct synthesis of 3D content. Procedural systems assemble reusable objects into environments~\cite{raistrick2024infinigen,deitke2022procthor}, while learned layout and embodied-environment generators arrange labeled objects and retrieve complete assets~\cite{paschalidou2021atiss,tang2024diffuscene,yang2024physcene,yang2024holodeck}. Similarly, image-to-asset pipelines recover separate scene components from observations~\cite{huang2025midi,yao2025cast,qin2026lucida}. A complementary line learns scene geometry in structured latent spaces~\cite{wu2024blockfusion,meng2025lt3sd,bokhovkin2025scenefactor}. Semantic scene generators further synthesize category labels and geometry as semantic voxel scenes through latent diffusion~\cite{lee2024semcity,ren2024xcube}. Gaussian generators additionally model appearance, enabling renderable scene synthesis through latent diffusion~\cite{roessle2024l3dg} and spatial expansion through block-wise generation~\cite{li2026worldgrow}. Rather than retrieving catalog assets into predicted layouts, we synthesize dense Gaussian content and its categories from one shared autoregressive scene state.

\paragraph{Autoregressive and unified modeling}
Autoregressive models factorize scene construction into sequential predictions from existing content. ATISS predicts object categories and boxes from a partial scene~\cite{paschalidou2021atiss}, modeling layouts rather than dense Gaussians. GaussianGPT serializes quantized Gaussian scenes into spatial and feature tokens for causal generation and completion~\cite{von2026gaussiangpt}, but supervising token prediction alone leaves its state unaware of object identity. Unified transformers couple generation and understanding for images~\cite{xie2025show} and single 3D objects~\cite{chen2025sar3d}. Moreover, generative states can be probed for semantics~\cite{chen2020generative,baranchuk2021label}, and aligning hidden states with a pretrained encoder improves image generation~\cite{yu2024representation}. We instead learn categories inside the causal state of a scene-scale Gaussian generator. Supervising categories at each realized feature token aligns recognition with content already observed or sampled. A local readout then leaves cross-cell semantics to the shared generative transformer.

\paragraph{3D scene understanding}
Gaussian scene understanding methods associate primitives with masks, categories, or language features through distillation~\cite{ye2024gaussian,qin2024langsplat,wu2024opengaussian}, multi-view feature lifting~\cite{cheng2024occam,joseph2025gradient}, or direct 3D prediction~\cite{li2025scenesplat,wu2024point}. Feed-forward models also combine geometric reconstruction with scene understanding~\cite{fan2024large,zhou2026ff3r,li2025iggt,qu2026segvggt}. We bring category prediction into the causal scene representation, learning semantic understanding together with the generation of Gaussian geometry and appearance. Semantic grouping also makes generated scenes decomposable, complementing existing Gaussian selection and restoration methods~\cite{ye2024gaussian,wang2024learning,liu2026infusion}.

\section{Preliminaries}
\label{sec:prelim}

A 3D Gaussian scene is a set of primitives $g_j=(\boldsymbol\mu_j,\boldsymbol\Sigma_j,\alpha_j,\mathbf{c}_j)$ with center, covariance, opacity, and color~\cite{kerbl20233d}. Autoregressive Gaussian modeling~\cite{von2026gaussiangpt} compresses this set into a discrete latent grid using a sparse convolutional autoencoder with vector quantization (VQ) implemented as lookup-free quantization~\cite{yu2024language}. Each occupied cell $i$ is serialized in a fixed spatial order as a position token $p_i$ followed by a feature token $f_i$, giving $\mathbf{x}=(p_1,f_1,\ldots,p_N,f_N)$. A causal transformer models this sequence with separate position and feature predictors. Omitting boundary tokens, the likelihood and objective are
\begin{equation}
  p_\theta(\mathbf{x}) = \prod_{t=1}^{2N} p_\theta\big(x_t \mid x_{<t}\big),
  \quad
  \mathcal{L}_{\mathrm{LM}} = -\frac{1}{2N}\log p_\theta(\mathbf{x}).
  \label{eq:lm}
\end{equation}
We denote by $\mathbf{H}_t$ the final transformer state after consuming $x_t$, from which $x_{t+1}$ is predicted. In the autoencoder, the decoder progressively upsamples the latent grid, predicts occupancy at each level, and reconstructs attributes in occupied base voxels. The autoencoder is trained with the objective
\begin{equation}
  \mathcal{L}_{\mathrm{AE}} =
  \lambda_{\mathrm{RGB}}\mathcal{L}_{\mathrm{RGB}} +
  \lambda_{\mathrm{perc}}\mathcal{L}_{\mathrm{perc}} +
  \lambda_{\mathrm{occ}}\mathcal{L}_{\mathrm{occ}} +
  \lambda_{\mathrm{LFQ}}\mathcal{L}_{\mathrm{LFQ}},
  \label{eq:ae}
\end{equation}
where $\mathcal{L}_{\mathrm{RGB}}$ and $\mathcal{L}_{\mathrm{perc}}$ are L1 color and VGG perceptual losses between renderings of decoded and input Gaussians from sampled viewpoints. In addition, $\mathcal{L}_{\mathrm{occ}}$ is a binary cross-entropy on the occupancy predicted while upsampling, and $\mathcal{L}_{\mathrm{LFQ}}$ is the lookup-free quantization entropy regularizer. The rendering terms supervise each primitive through its contribution to sampled views, and $\mathcal{L}_{\mathrm{occ}}$ constrains where primitives exist rather than what attributes they carry.

Because this formulation models renderable content without semantic structure and provides little photometric gradient to occluded regions, decoded primitives form an incomplete \emph{surface soup}. \method therefore learns semantics in the generative state while supervising 3D attributes to preserve hidden surfaces through tokenization.

\section{UniGaussianGPT}
\label{sec:method}

Generating composable scenes requires a causal state that recognizes objects as it places them and tokens that retain complete 3D surfaces. We therefore supervise categories at realized feature tokens through a local readout while matching 3D attributes during tokenization so every generated component is both identifiable and complete (\cref{fig:method}).

\subsection{Semantic-generative state coupling}
\label{sec:head}

Because each cell captures a local fragment, classifying it requires the state to resolve object identity from surrounding context. This same context governs continuation. A local readout thus improves generated layouts (\cref{tab:factor,tab:lambda}) while this state recognizes the scenes it builds (\cref{tab:sem}).

\paragraph{Aligning recognition with realized content}
Before $f_i$, cell content is not yet sampled, whereas after $f_i$, the state holds the realized feature, its position, and prior context. Predicting the category right after $f_i$ ensures recognition describes content that actually exists, observed or sampled. Writing $h_i=\mathbf{H}_{2i}(x_{\leq2i})$, we obtain
\begin{equation}
  q_\phi(y_i=c\mid h_i)=\big[\hat{\mathbf{y}}_i\big]_c,
  \quad
  \hat{\mathbf{y}}_i=\operatorname{softmax}\big(g_\phi(h_i)\big),
  \label{eq:category}
\end{equation}
where $g_\phi$ projects the shared state into category logits. The same projection thus recognizes supplied content during evaluation and newly sampled features during scene generation.

\paragraph{Coupling category recognition and scene continuation}
Because $h_i$ also predicts where the scene continues, classifying the realized fragment shapes the representation that decides what to place next. With $\theta$ denoting the transformer and token predictors, the joint likelihood of scene tokens and categories is
\begin{equation}
  \begin{aligned}
  p_{\theta,\phi}(\mathbf{x},\mathbf{y})=\prod_{i=1}^{N}\Big[&
  p_\theta(p_i\mid x_{<2i-1})\,p_\theta(f_i\mid x_{<2i})\\
  &\cdot q_\phi(y_i\mid h_i(x_{\leq2i}))\Big],
  \end{aligned}
  \label{eq:joint-scene}
\end{equation}
where $\mathbf{y}=(y_1,\ldots,y_N)$ are the cell categories. Supervising $h_i$ rather than inserting label tokens keeps two tokens per cell and preserves the causal horizon of the sequence.

\paragraph{Semantics in the state}
To place cross-cell reasoning in the shared transformer, we parameterize $g_\phi$ as a point-wise projection applied to each state $h_i$ (\cref{sec:supp-impl}). Since this projection inspects one cell at a time, any context beyond the neighborhood summarized by the token encoder comes from the shared transformer. In turn, this shared state shapes scene continuation. As we verify in \cref{tab:readout}, this local readout surpasses larger multi-cell decoders in mAcc, next-token likelihood, and unconditional generation quality.

\paragraph{Objective}
Each labeled cell receives a target $y_i$ by majority vote over the categories of its input Gaussians. Over the supervised cells $\mathcal{I}$, we fit the joint distribution of \cref{eq:joint-scene} with the objective
\begin{equation}
  \mathcal{L} = \mathcal{L}_{\mathrm{LM}} + \lambda\,
  \underbrace{
  \frac{1}{|\mathcal{I}|}\sum_{i\in\mathcal{I}}
  \mathrm{CE}(\hat{\mathbf{y}}_i,y_i)
  }_{\mathcal{L}_{\mathrm{sem}}}.
  \label{eq:sem}
\end{equation}
Semantic gradients thus update both the projection and the shared transformer that predicts the next spatial or feature token. Residual target categories (\cref{tab:supp-classes}) are excluded from $\mathcal{I}$ and are masked out during category selection.

\paragraph{Transferring semantics to explicit geometry}
\label{sec:semantic-decoding}
Categories are predicted per latent cell, while the decoder reconstructs finer Gaussians within it. Each decoded Gaussian $j$ takes the prediction of the latent cell $v(\boldsymbol\mu_j)$ containing its final center, restricted to the non-residual categories $\mathcal{C}$,
\begin{equation}
  \hat{y}_j=\argmax_{c\in\mathcal{C}}\,
  \big[\hat{\mathbf{y}}_{v(\boldsymbol\mu_j)}\big]_c .
  \label{eq:assign}
\end{equation}
Assigning labels in latent space rather than rendered views labels occluded and visible primitives on equal footing.

\subsection{Occlusion-preserving tokenization}
\label{sec:attr}

The tokenizer determines whether occluded surfaces survive compression. Under alpha blending~\cite{kerbl20233d}, a primitive's color contribution along ray $r$ depends on its projected opacity $a_j(r)$ and transmittance $T_j(r)$, giving
\begin{equation}
  T_j(r)=\prod_{k<j}\big(1-a_k(r)\big),\qquad
  \frac{\partial C(r)}{\partial c_j}=T_j(r)\,a_j(r),
  \label{eq:occlusion}
\end{equation}
where $C$ and $c_j$ denote one color channel. As foreground transmittance tends to zero, rendering provides vanishing color supervision. While occupancy supervision preserves support, it leaves primitive opacity, scale, and color unconstrained. We therefore supply complete surface targets and supervise their 3D attributes regardless of visibility.

\paragraph{Composable scene targets}
\label{sec:data}
We build each scene from its parts. We convert complete 3D-FUTURE furniture meshes~\cite{fu20213dfuture} into Gaussian assets and prune each in isolation~\cite{hanson2025pup}, while fitting the empty room $\mathcal{B}$ to renders with furniture removed. Placing each asset $\mathcal{A}_k$ via its 3D-FRONT layout $\mathcal{T}_k$~\cite{fu20213d} yields the composed scene
\begin{equation}
  \mathcal{G}=\mathcal{B}\,\cup\,\textstyle\bigcup_{k=1}^{K}\mathcal{T}_k(\mathcal{A}_k).
  \label{eq:composition}
\end{equation}
Because components are constructed before assembly, our targets retain surfaces that become occluded in the room, such as the floor beneath a sofa or the back of a wardrobe. We then encode the assembled scene as a single spatial token sequence supervised by per-cell category labels (\cref{sec:supp-data}).

\paragraph{Correspondence-free attribute matching}
Compression can change primitive counts and locations, so we match input and reconstructed attributes through their shared base-voxel grid. Let $u(\hat g)$ denote the voxel of a decoded Gaussian $\hat g$, $n_u$ the number of input Gaussians in voxel $u$ before encoder subsampling, and $\bar{\mathbf{a}}_u$ their mean attributes. We minimize
\begin{equation}
  \mathcal{L}_{\mathrm{attr}} =
  \frac{1}{3}\sum_{k=1}^{3}
  \frac{\sum_{\hat g} n_{u(\hat g)}\,
  \big|\mathbf{a}_k(\hat g)-\bar{\mathbf{a}}_{k,u(\hat g)}\big|}
  {\sum_{\hat g} n_{u(\hat g)}},
  \label{eq:attr}
\end{equation}
with attribute groups $(\mathbf{a}_1,\mathbf{a}_2,\mathbf{a}_3)=(\alpha,\log\mathbf{s}/\rho,\mathbf{c})$, Gaussian scale $\mathbf{s}$, and scale normalizer $\rho=3$. The sums run over decoded Gaussians in supported input voxels, where the weight $n_u$ reflects local input density in each voxel. These three groups govern whether a primitive contributes when exposed, how far it extends, and how it appears. The loss thus directly supervises post-sigmoid opacity, scale, and color across hidden and visible primitives alike (\cref{sec:supp-impl}). The tokenizer objective thus becomes
\begin{equation}
  \mathcal{L}_{\mathrm{tok}}=\mathcal{L}_{\mathrm{AE}}+\lambda_{\mathrm{attr}}\mathcal{L}_{\mathrm{attr}}.
  \label{eq:tok-full}
\end{equation}

\section{Experiments}
\label{sec:exp}

We test whether a shared AR state supports leading recognition and generation, whether semantic learning improves synthesis, and whether tokenization preserves the hidden surfaces that make generated scenes composable.

\begin{figure}[t]
\centering
\renewcommand{\qhd}[1]{\makebox[\qfW]{\small\rmfamily #1}}
\newcommand{\qmid}{\hspace{6pt}}
\setlength{\qfG}{2pt}%
\setlength{\qfW}{\dimexpr(\linewidth-4\qfG-6pt)/6\relax}%
\setlength{\qfH}{0.865\qfW}%
\def\qtrim{0.13 0.151 0.15 0.226}%
\qimg[\qtrim]{\includegraphics{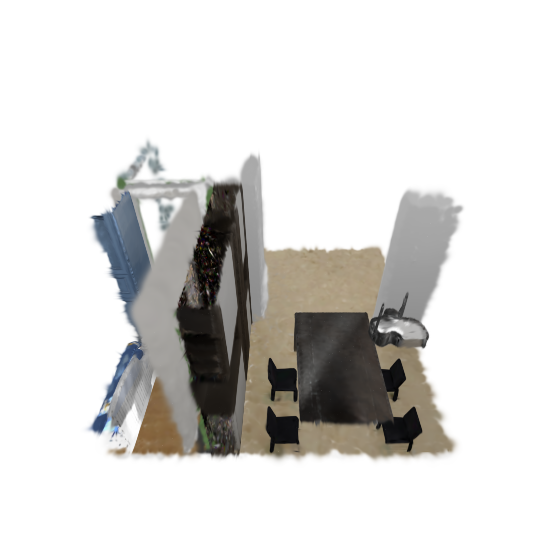}}\qgap
\qimg[\qtrim]{\includegraphics{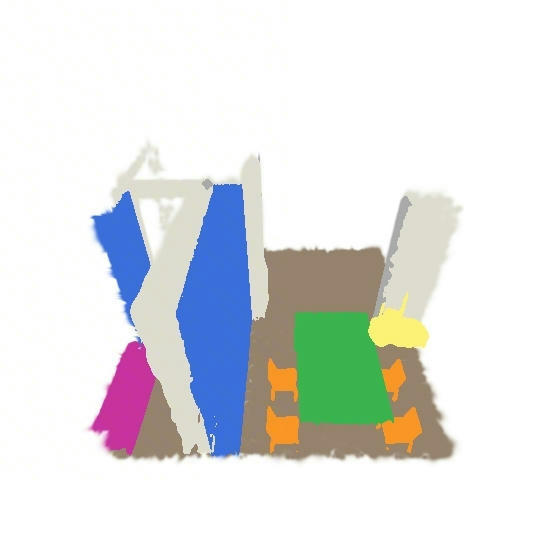}}\qgap
\qimg[\qtrim]{\includegraphics{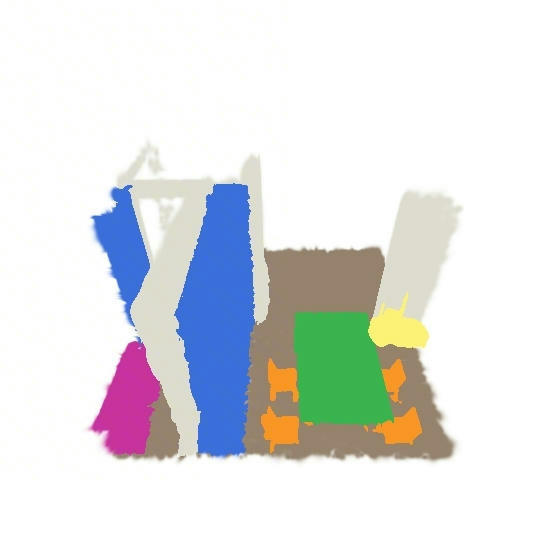}}\qmid
\qimg[\qtrim]{\includegraphics{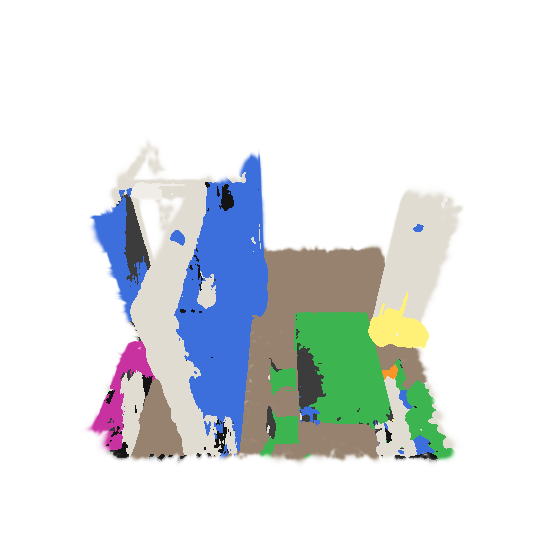}}\qgap
\qimg[\qtrim]{\includegraphics{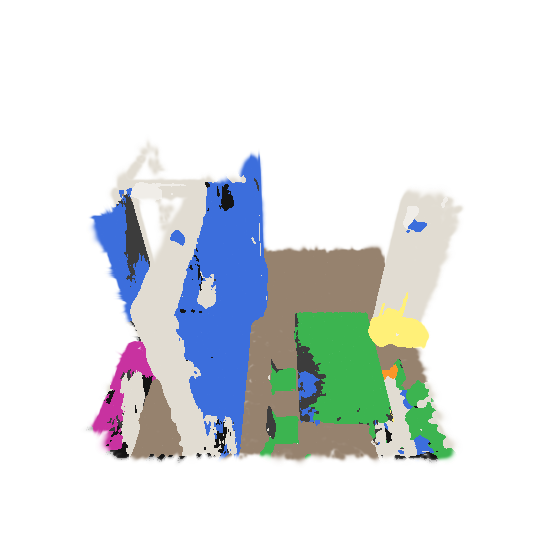}}\qgap
\qimg[\qtrim]{\includegraphics{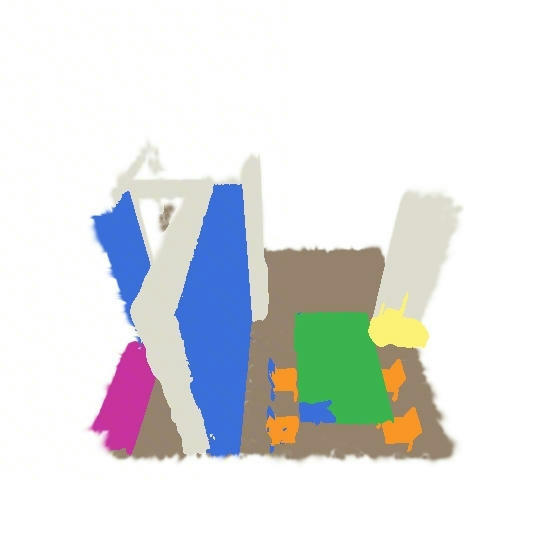}}\par\vspace{1pt}
\qhd{Input}\qgap\qhd{Ground truth}\qgap\qhd{\textbf{Ours}}\qmid
\qhd{IGGT}\qgap\qhd{3DGS-GBP}\qgap\qhd{SceneSplat}\qbandskip
\setlength{\qfH}{0.8\qfW}%
\qimg[0 0 0 0.2]{\includegraphics{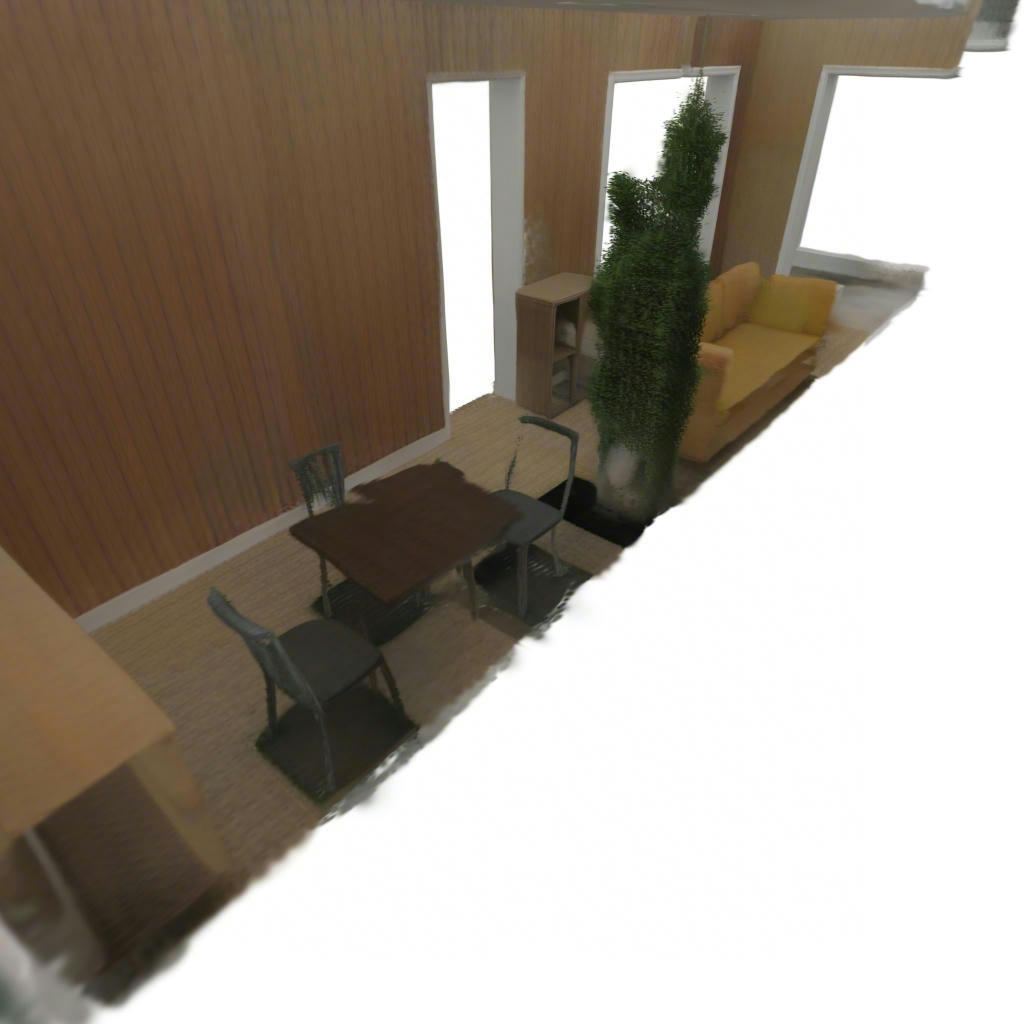}}\qgap
\qimg[0 0 0 0.2]{\includegraphics{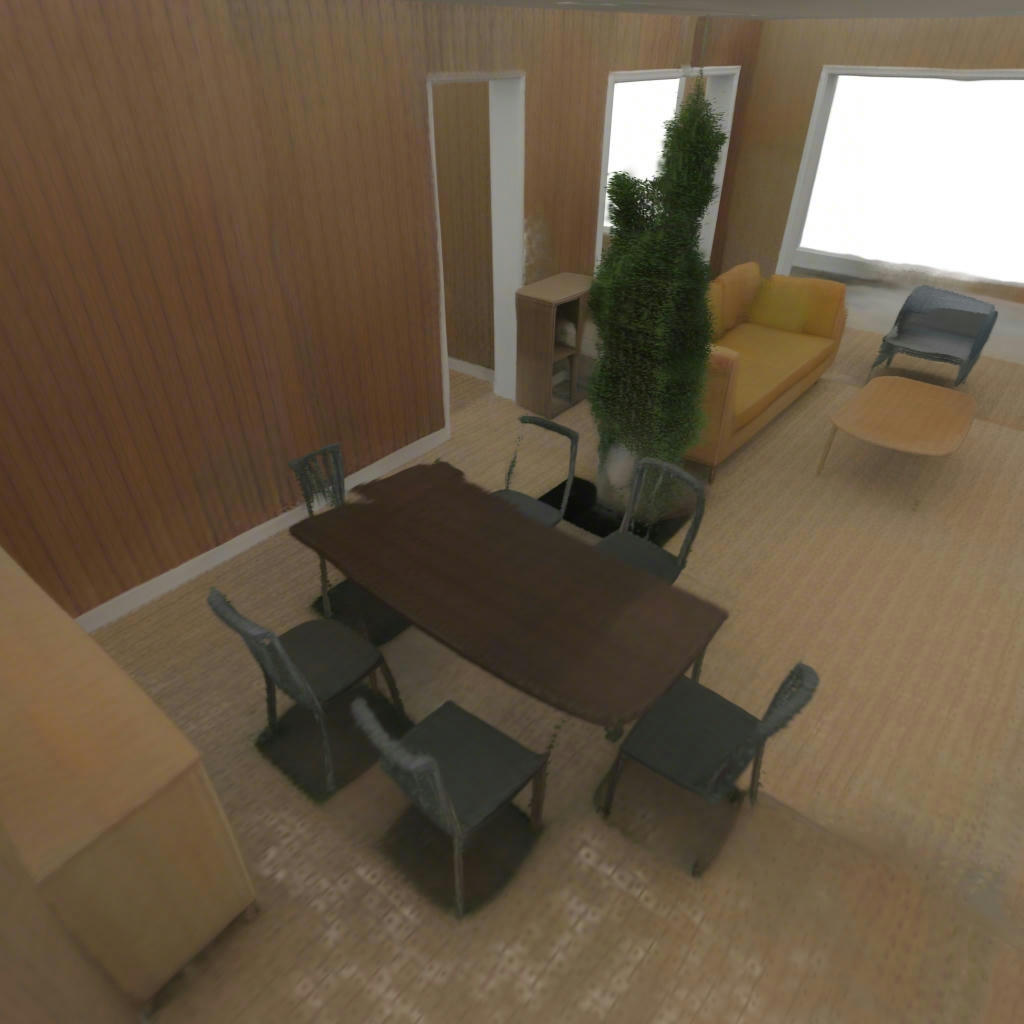}}\qgap
\qimg[0 0 0 0.2]{\includegraphics{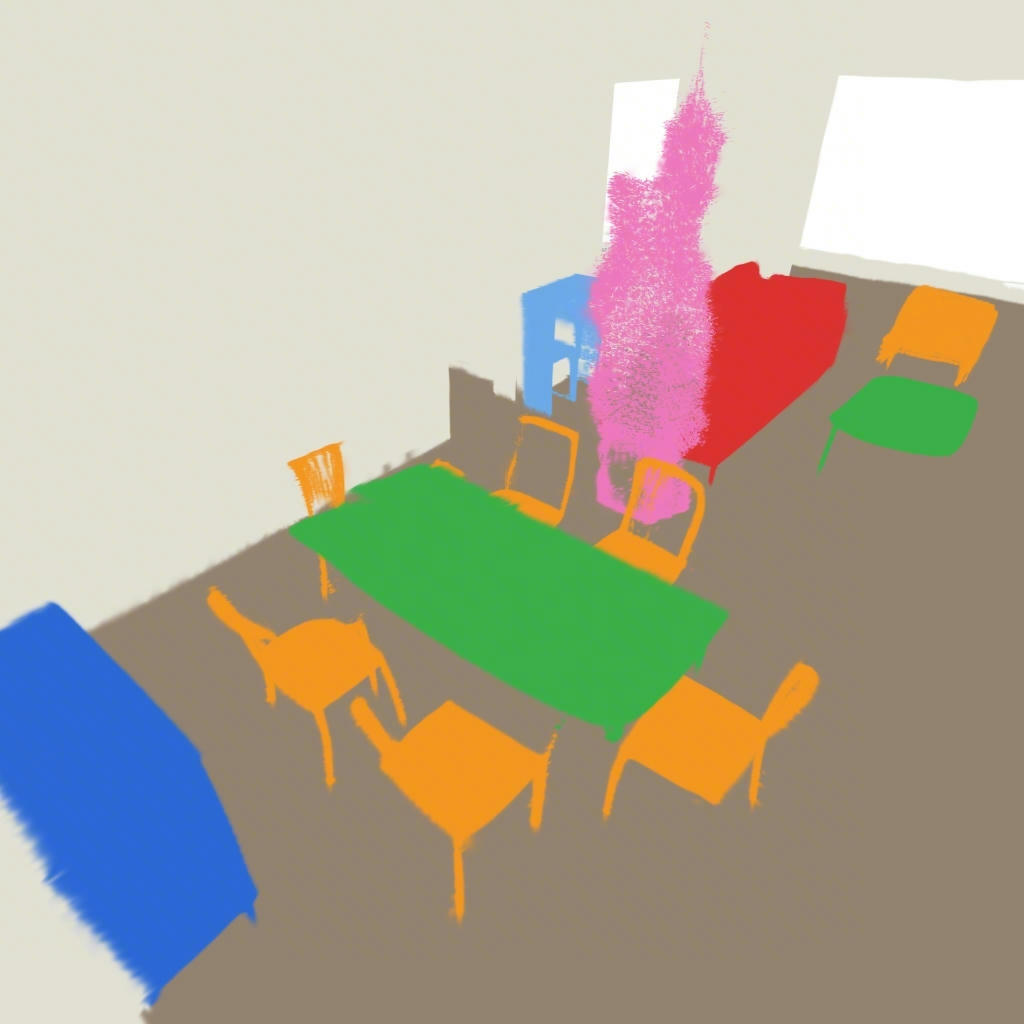}}\qmid
\qimg[0 0.2 0 0]{\includegraphics{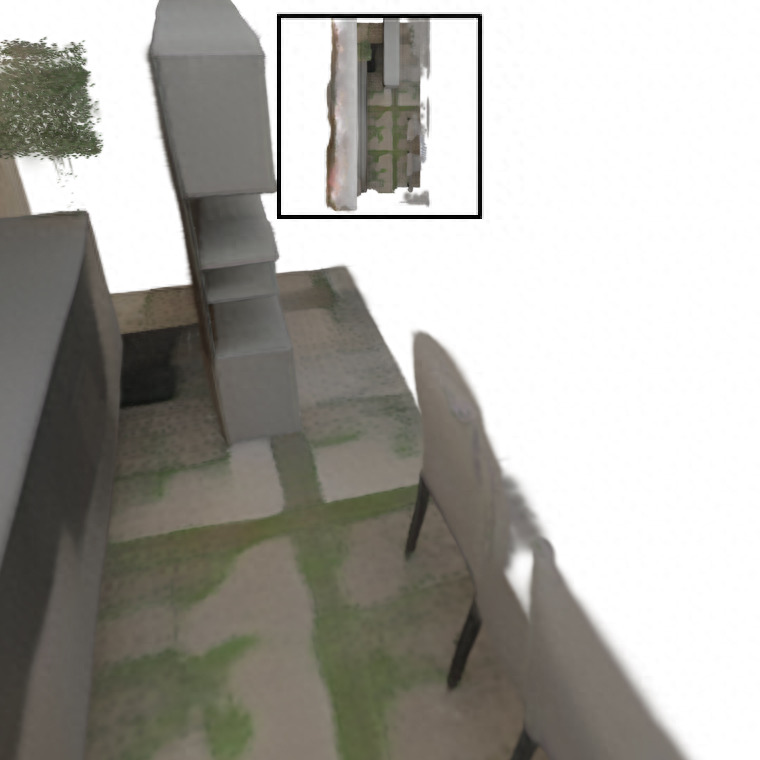}}\qgap
\qimg[0 0.2 0 0]{\includegraphics{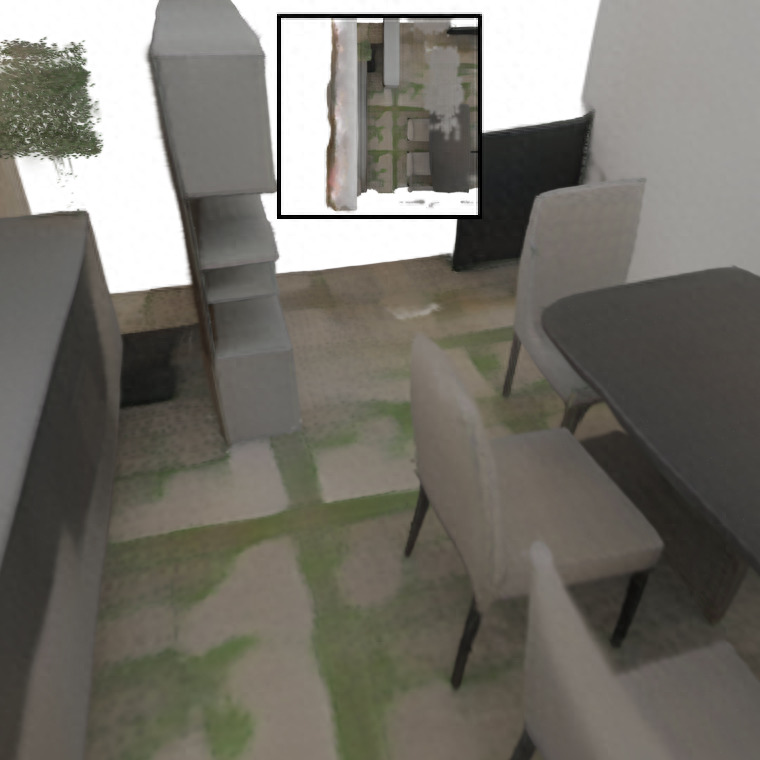}}\qgap
\qimg[0 0.2 0 0]{\includegraphics{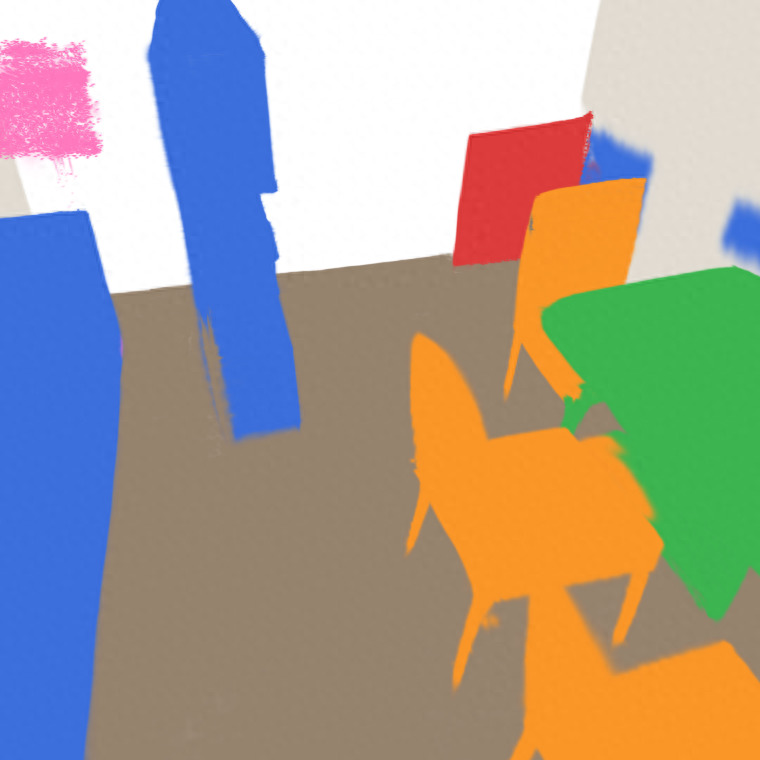}}\par\vspace{1pt}
\qhd{Given context}\qgap\qhd{Completion}\qgap\qhd{Semantics}\qmid
\qhd{Given context}\qgap\qhd{Completion}\qgap\qhd{Semantics}\par
\caption{\textbf{Semantics of observed and generated scenes.}
Top compares predictions on a held-out 3D-FRONT scene.
Bottom shows completions where the same readout labels prefix and new objects across the~boundary.}
\label{fig:semantic}
\end{figure}

\begin{figure}[t]
\centering
\renewcommand{\qhd}[1]{\makebox[\qfW]{\small\rmfamily #1}}
\newcommand{\qmid}{\hspace{6pt}}
\setlength{\qfG}{2pt}%
\setlength{\qfW}{\dimexpr(\linewidth-4\qfG-6pt)/6\relax}%
\setlength{\qfH}{0.75\qfW}%
\qimg{\includegraphics{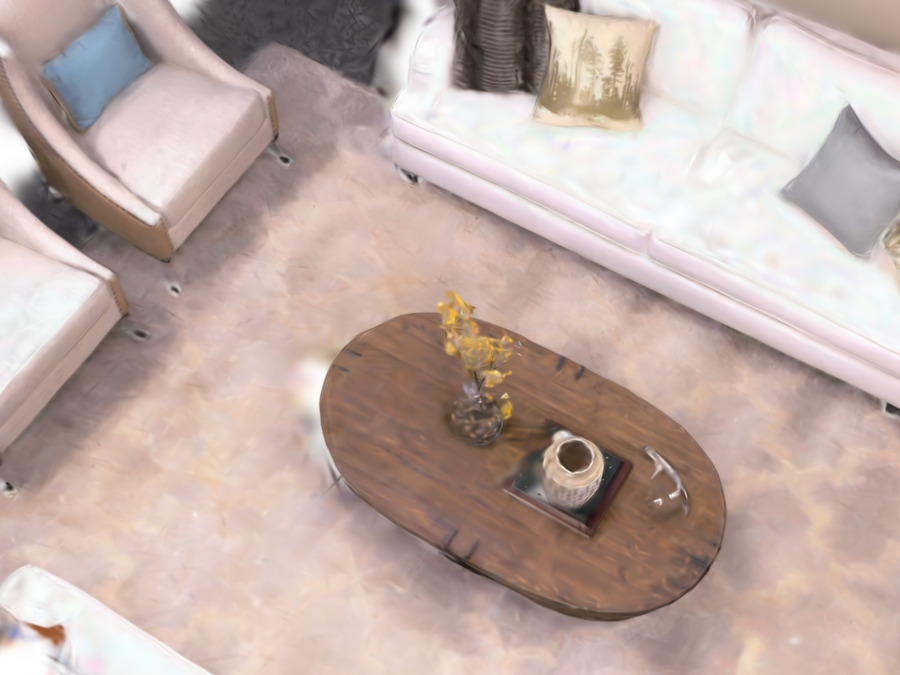}}\qgap
\qimg{\includegraphics{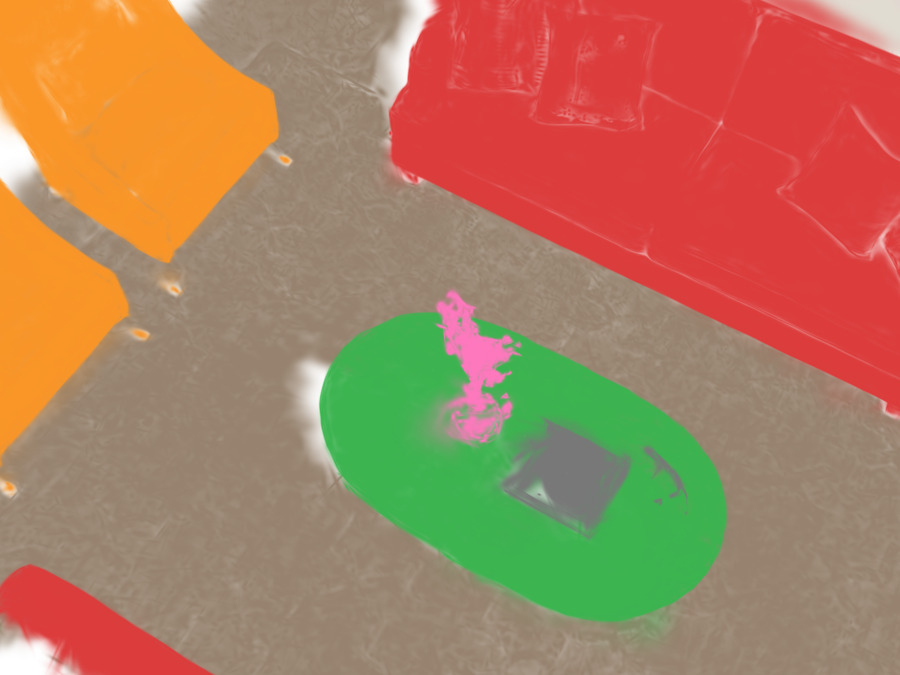}}\qgap
\qimg{\includegraphics{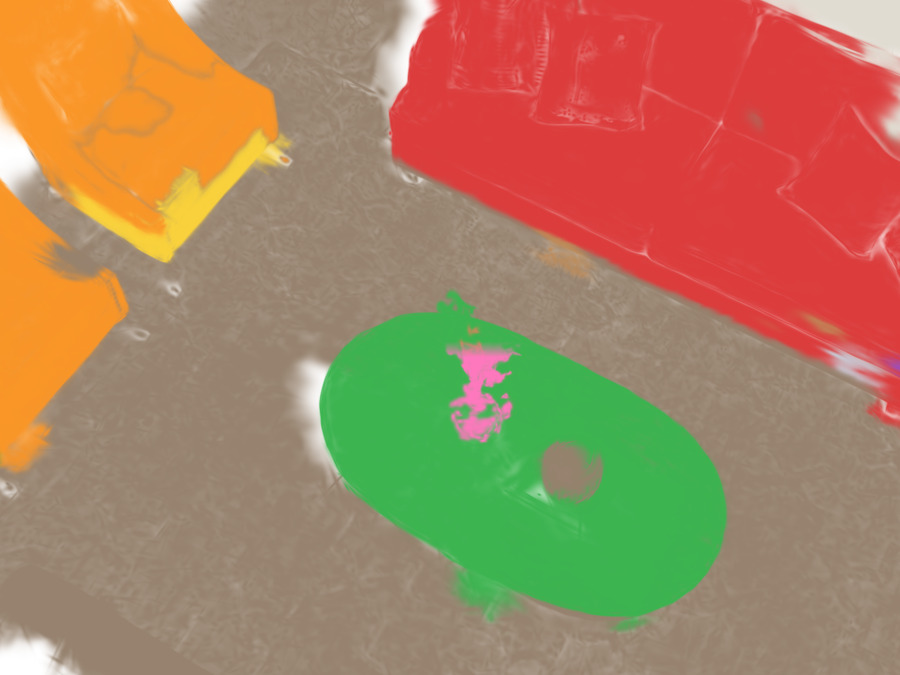}}\qmid
\qimg{\includegraphics{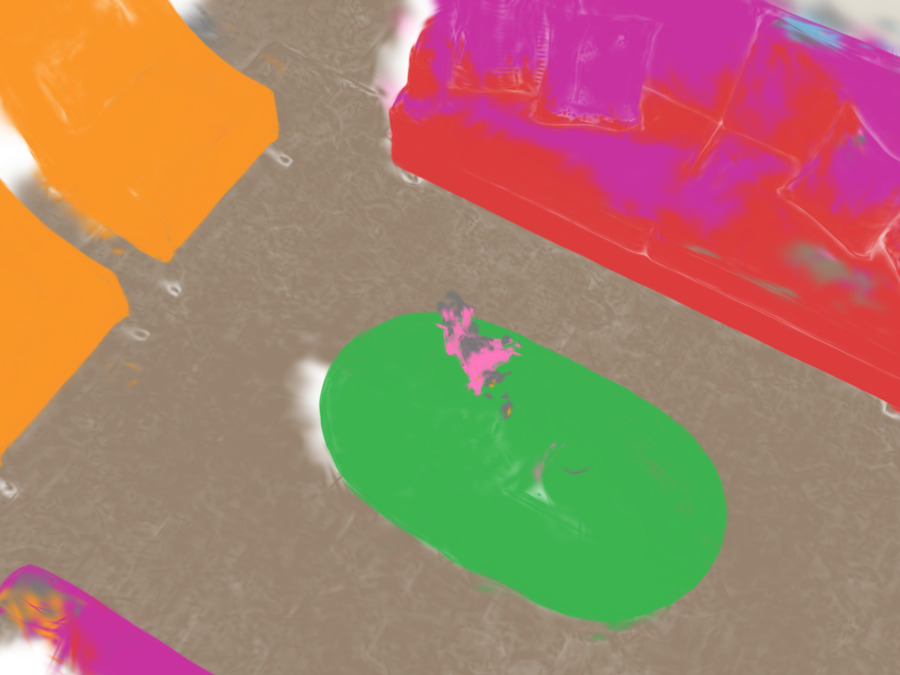}}\qgap
\qimg{\includegraphics{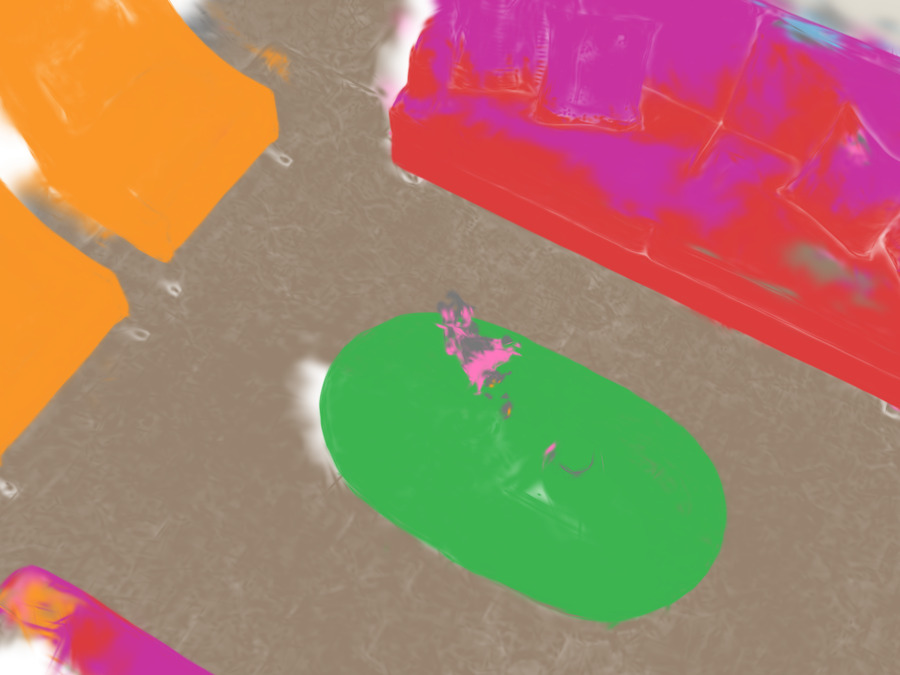}}\qgap
\qimg{\includegraphics{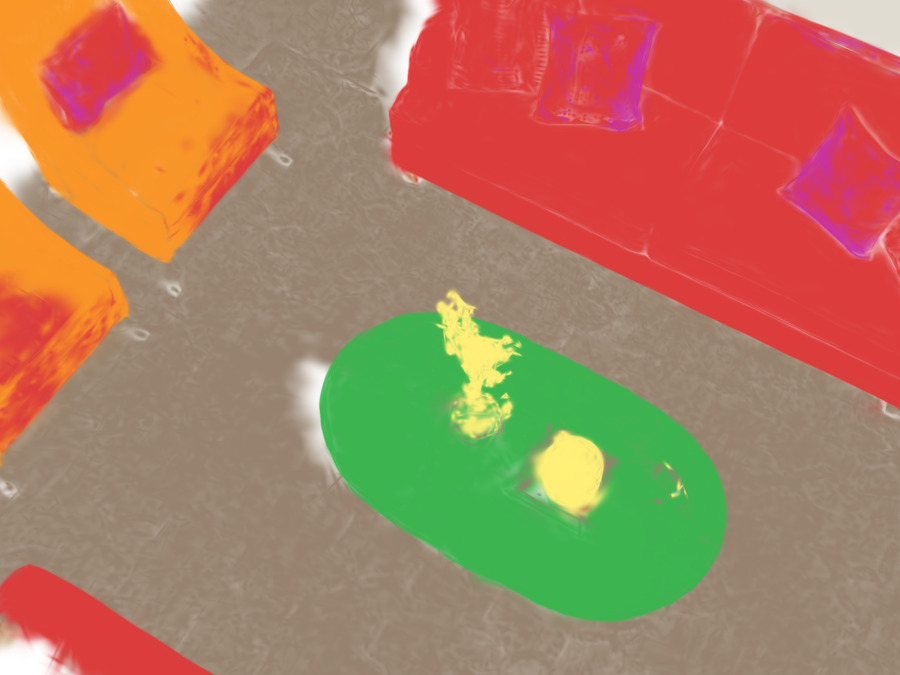}}\par\vspace{1pt}
\qhd{Input}\qgap\qhd{Ground truth}\qgap\qhd{\textbf{Ours}}\qmid
\qhd{IGGT}\qgap\qhd{3DGS-GBP}\qgap\qhd{SceneSplat}\par
\caption{\textbf{Qualitative zero-shot examples on Replica.}
All models are trained on 3D-FRONT and applied without fine-tuning.
\method identifies the sofa, armchairs, and table.}
\label{fig:zeroshot}
\par\bigskip
\begin{minipage}{\linewidth}
\centering
\captionof{table}{\textbf{Semantic understanding on 480 held-out 3D-FRONT chunks.} Baselines are fine-tuned on the same split, vocabulary, and training budget. fg excludes floor, wall, and ceiling. \bestbox{Blue} marks the best result, and \na{} denotes no per-Gaussian output.}
\label{tab:sem}
{\footnotesize\setlength{\tabcolsep}{4pt}\renewcommand{\arraystretch}{1.04}%
\begin{tabularx}{\linewidth}{l*{8}{Y}}
\toprule
& \multicolumn{4}{c}{3D latent cells} & \multicolumn{4}{c}{2D rendered views} \\
\cmidrule(lr){2-5}\cmidrule(lr){6-9}
Method & mIoU$\uparrow$ & mAcc$\uparrow$ & fg-mIoU$\uparrow$ & fg-mAcc$\uparrow$ & mIoU$\uparrow$ & mAcc$\uparrow$ & fg-mIoU$\uparrow$ & fg-mAcc$\uparrow$ \\
\midrule
LSeg~\cite{li2022language}            & \na & \na & \na & \na & 0.406 & 0.451 & 0.312 & 0.358 \\
SegVGGT~\cite{qu2026segvggt}          & 0.331 & 0.407 & 0.262 & 0.335 & 0.394 & 0.464 & 0.311 & 0.386 \\
IGGT~\cite{li2025iggt}                & 0.343 & 0.404 & 0.238 & 0.299 & 0.435 & 0.476 & 0.334 & 0.382 \\
3DGS-GBP~\cite{joseph2025gradient}    & 0.348 & 0.411 & 0.242 & 0.306 & 0.441 & 0.488 & 0.342 & 0.396 \\
SceneSplat~\cite{li2025scenesplat}    & 0.385 & 0.425 & 0.278 & 0.321 & 0.387 & 0.427 & 0.280 & 0.323 \\
\midrule
\cellcolor{oursrowcolor}\textbf{\method} & \best{0.578} & \best{0.731} & \best{0.509} & \best{0.685} & \best{0.547} & \best{0.719} & \best{0.476} & \best{0.676} \\
\bottomrule
\end{tabularx}}
\end{minipage}

\end{figure}

\subsection{Experimental setup}
\label{sec:setup}

\paragraph{Data and training}
Following GaussianGPT~\cite{von2026gaussiangpt}, we construct Gaussian scenes from 3D-FRONT and adopt its house-level split, $4\,\mathrm{m}$ scene-chunk sampling, and evaluation protocol. Where GaussianGPT fits each furnished room to multi-view renderings, we assemble every scene from separately built components (\cref{sec:attr}). This keeps occluded surfaces and makes the scenes composable. Because the released GaussianGPT and WorldGrow were trained on multi-view fitted scenes, we also train GaussianGPT \emph{w/ our data} as a controlled baseline. It starts from the same tokenizer and AR prior~\cite{von2026gaussiangpt} and uses the same optimization budget (\cref{sec:supp-impl}).

\paragraph{Baselines}
Semantic baselines cover direct 3D prediction, feature lifting, feed-forward reconstruction, and 2D segmentation. SceneSplat~\cite{li2025scenesplat} applies Point Transformer V3~\cite{wu2024point} to Gaussians, while 3DGS-GBP~\cite{cheng2024occam,joseph2025gradient} lifts LSeg~\cite{li2022language} features via gradient-weighted back-projection. In addition, IGGT~\cite{li2025iggt} and SegVGGT~\cite{qu2026segvggt} combine reconstruction with segmentation, and LSeg segments rendered views. All are fine-tuned with their official implementations on the same training split with the same vocabulary and evaluated on reference geometry (\cref{sec:supp-impl,sec:supp-protocol}). Whereas prior methods attach separate segmentation modules to scenes or views, \method reads categories directly from its generative state. For generation, we compare released WorldGrow~\cite{li2026worldgrow} and GaussianGPT~\cite{von2026gaussiangpt} with the matched control.

\paragraph{Metrics}
Semantic understanding is evaluated on 480 held-out $4\,\mathrm{m}$ chunks over 20 classes (\cref{tab:supp-classes}) with mIoU and mean class accuracy (mAcc). The 3D metrics majority-vote per-Gaussian predictions within each $0.2\,\mathrm{m}$ latent cell and compare them with reference cell labels. The 2D metrics instead render predicted and reference labels through the reference Gaussians across 72 views per chunk, evaluating pixel accuracy directly without cell voting. In both settings, image-based methods are scored on Gaussians observed in at least one view. Foreground (fg) variants exclude floor, wall, and ceiling, and residual content without a clear category is excluded throughout. Generation and completion follow the evaluation protocol of GaussianGPT~\cite{von2026gaussiangpt}. Generation uses 1000 generated and 1000 randomly selected held-out chunks. Completion uses 200 held-out chunks with five completions each, conditioned on the first 25\% or 50\% of the chunk along $x$. Appearance FID~\cite{heusel2017gans} and KID~\cite{binkowski2018demystifying} compare orbit renderings. To evaluate furniture arrangement, layout FID (L-FID) and KID compare top-down depth renderings of the bottom $60\%$ of Gaussians. COV and MMD measure diversity and fidelity under Chamfer distance on 16k points, while CLIP similarity~\cite{radford2021learning} compares each completion with the held-out reference chunk that it continues.

\begin{table*}[t]
\centering
\caption{\textbf{Generation and completion on held-out 3D-FRONT scenes.} WorldGrow and GaussianGPT are released models, and GaussianGPT \emph{w/ our data} fine-tunes GaussianGPT and its tokenizer on the composed scenes without $\mathcal{L}_{\mathrm{attr}}$. \bestbox{Blue} marks the best in each setting.}
\label{tab:gen}
{\footnotesize\setlength{\tabcolsep}{5pt}\renewcommand{\arraystretch}{1.04}%
\begin{tabularx}{\textwidth}{ll*{7}{Y}}
\toprule
& & \multicolumn{2}{c}{Appearance} & \multicolumn{2}{c}{Geometry} & \multicolumn{2}{c}{Layout} & \\
\cmidrule(lr){3-4}\cmidrule(lr){5-6}\cmidrule(lr){7-8}
Setting & Method & FID$\downarrow$ & KID$\downarrow$ & COV$\uparrow$ & MMD$\downarrow$ & FID$\downarrow$ & KID$\downarrow$ & CLIP$\uparrow$ \\
\midrule
\multirow{4}{*}{Unconditional}
& WorldGrow~\cite{li2026worldgrow}        & 84.78 & 0.086 & 0.390 & 0.085 & 97.08 & 0.076 & \na \\
& GaussianGPT~\cite{von2026gaussiangpt}   & 89.64 & 0.091 & 0.374 & 0.076 & 104.03 & 0.085 & \na \\
& GaussianGPT \emph{w/ our data} & 79.35 & 0.080 & 0.412 & 0.075 & 75.73 & 0.043 & \na \\
& \cellcolor{oursrowcolor}\textbf{\method} & \best{70.67} & \best{0.071} & \best{0.429} & \best{0.072} & \best{68.36} & \best{0.036} & \cellcolor{oursrowcolor}\na \\
\midrule
\multirow{3}{*}{25\% context}
& GaussianGPT~\cite{von2026gaussiangpt}   & 79.36 & 0.063 & \best{0.970} & \best{0.056} & 129.40 & 0.064 & 0.887 \\
& GaussianGPT \emph{w/ our data} & 79.49 & 0.063 & 0.955 & 0.061 & 108.66 & 0.036 & 0.883 \\
& \cellcolor{oursrowcolor}\textbf{\method} & \best{73.84} & \best{0.056} & \cellcolor{oursrowcolor}0.940 & \cellcolor{oursrowcolor}0.065 & \best{101.73} & \best{0.029} & \best{0.892} \\
\midrule
\multirow{3}{*}{50\% context}
& GaussianGPT~\cite{von2026gaussiangpt}   & 83.81 & 0.069 & 0.865 & 0.068 & 133.63 & 0.071 & 0.877 \\
& GaussianGPT \emph{w/ our data} & 78.54 & 0.064 & \best{0.965} & 0.058 & 106.87 & 0.040 & 0.889 \\
& \cellcolor{oursrowcolor}\textbf{\method} & \best{73.76} & \best{0.056} & \best{0.965} & \best{0.053} & \best{99.58} & \best{0.029} & \best{0.900} \\
\bottomrule
\end{tabularx}}
\end{table*}

\begin{figure}[t]
\centering
\renewcommand{\qhd}[1]{\makebox[\qfW]{\small\rmfamily #1}}
\newcommand{\qhdd}[1]{\makebox[\dimexpr2\qfW+\qfG\relax]{\small\rmfamily #1}}
\renewcommand{\qrow}[1]{\parbox[c][\qfH][c]{\qfL}{\centering\rotatebox{90}{\small\rmfamily #1}}}
\newcommand{\qmid}{\hspace{6pt}}
\setlength{\qfL}{12pt}%
\setlength{\qfG}{2pt}%
\setlength{\qfW}{\dimexpr(\linewidth-\qfL-3\qfG-12pt)/6\relax}%
\setlength{\qfH}{\qfW}%
\qrow{Unconditional}%
\qimg{\includegraphics{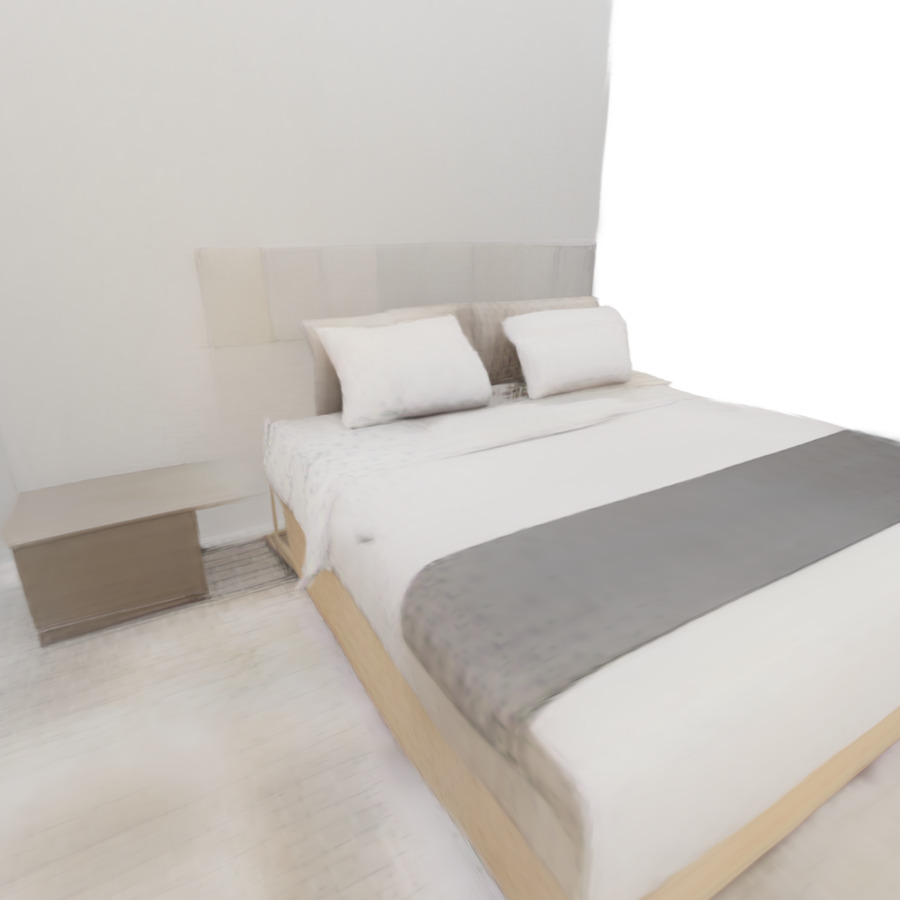}}\qgap
\qimg{\includegraphics{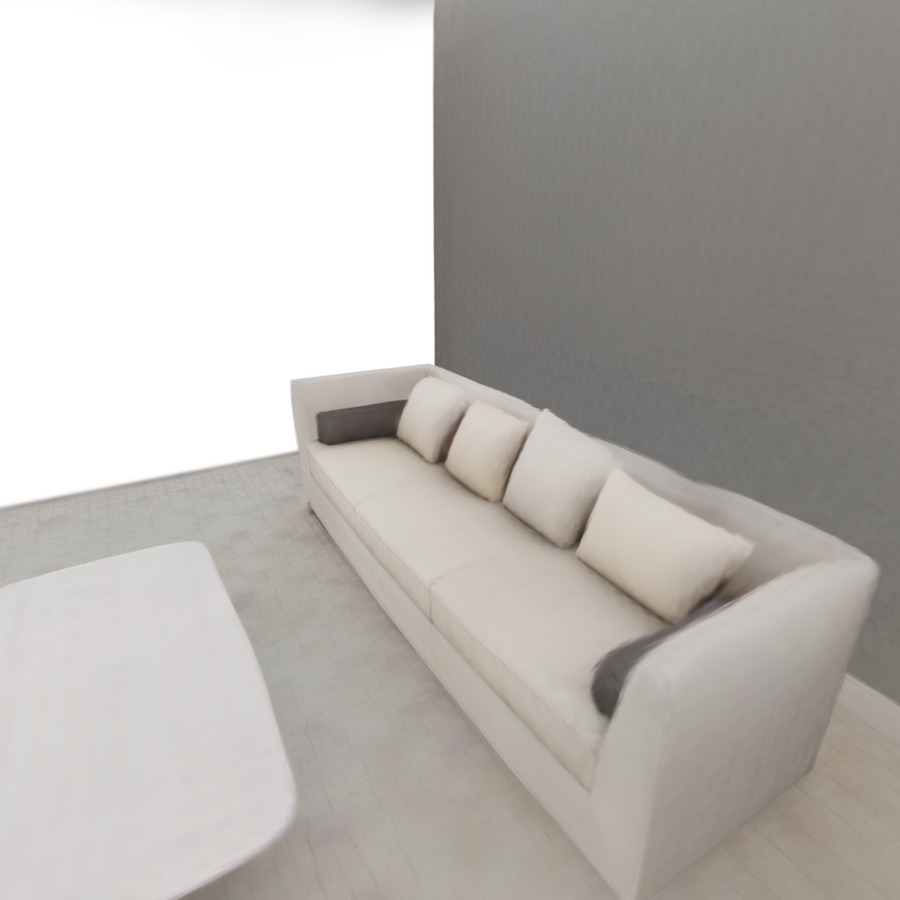}}\qmid
\qimg{\includegraphics{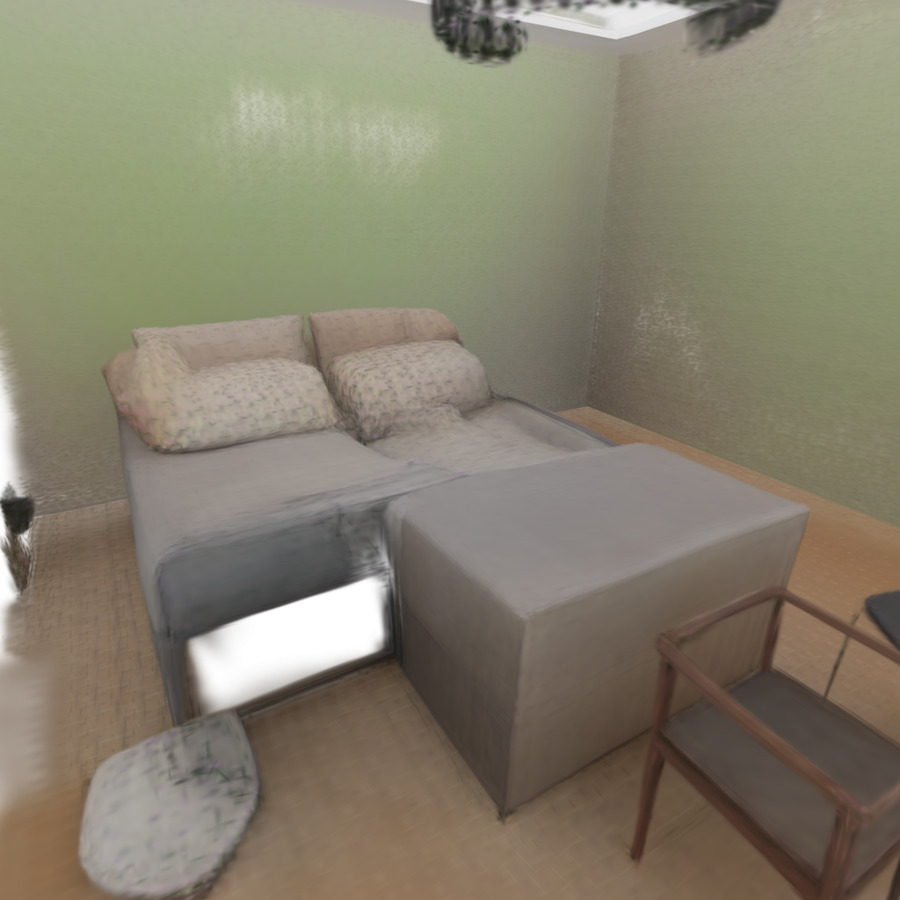}}\qgap
\qimg{\includegraphics{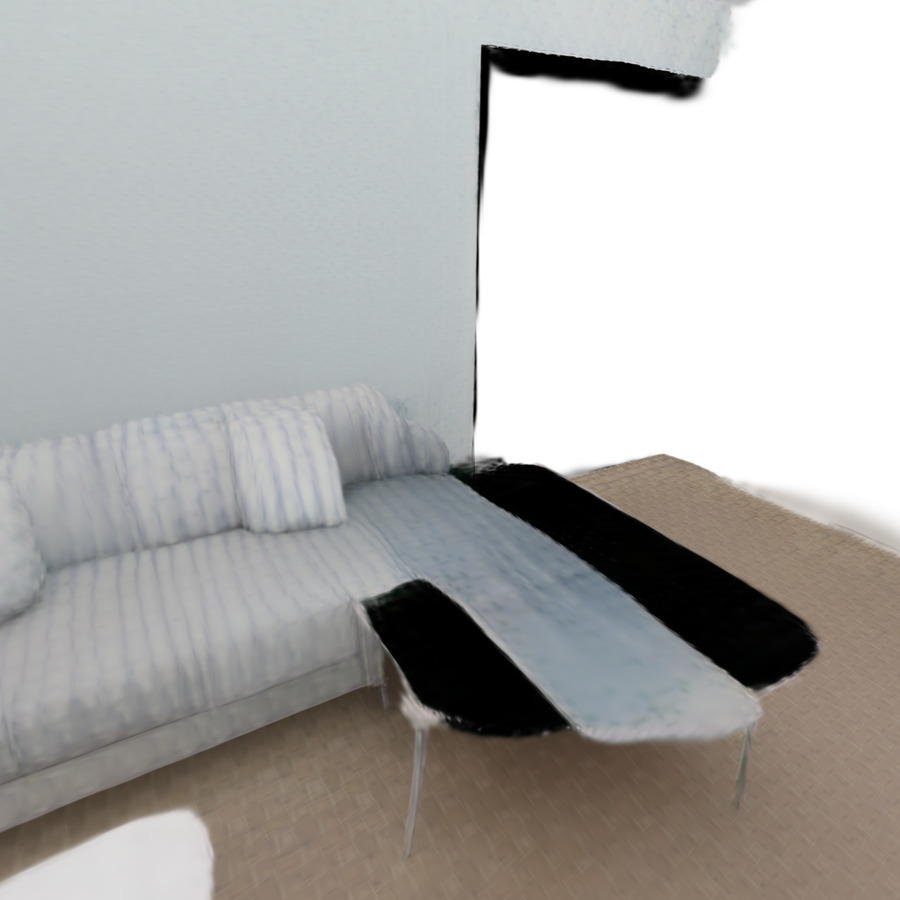}}\qmid
\qimg{\includegraphics{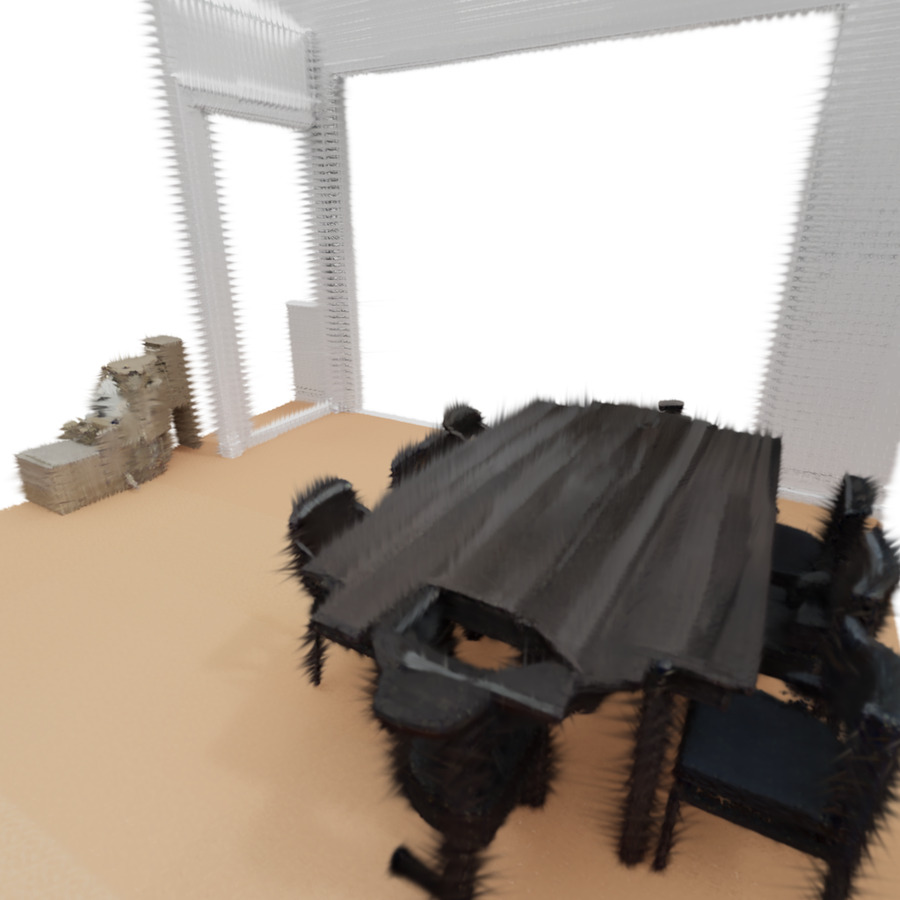}}\qgap
\qimg{\includegraphics{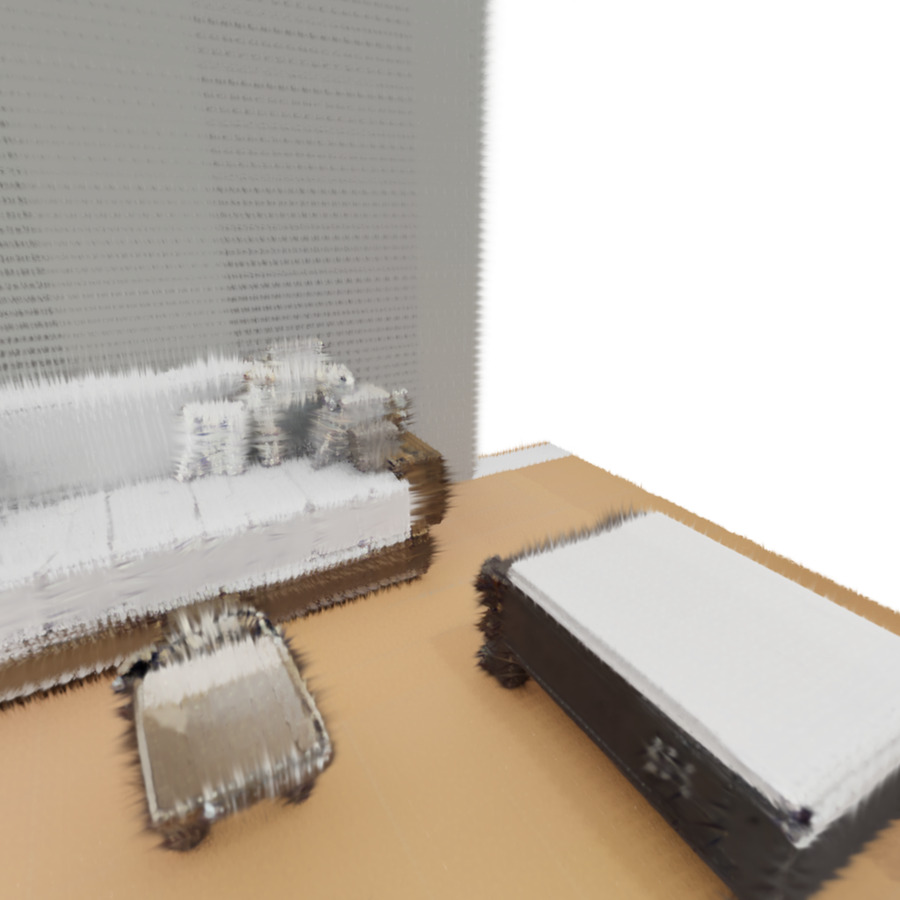}}\par\vspace{1pt}
\qhdrow\qhdd{\textbf{Ours}}\qmid\qhdd{GaussianGPT}\qmid\qhdd{WorldGrow}\qbandskip
\qrow{Completion}%
\qimg{\includegraphics{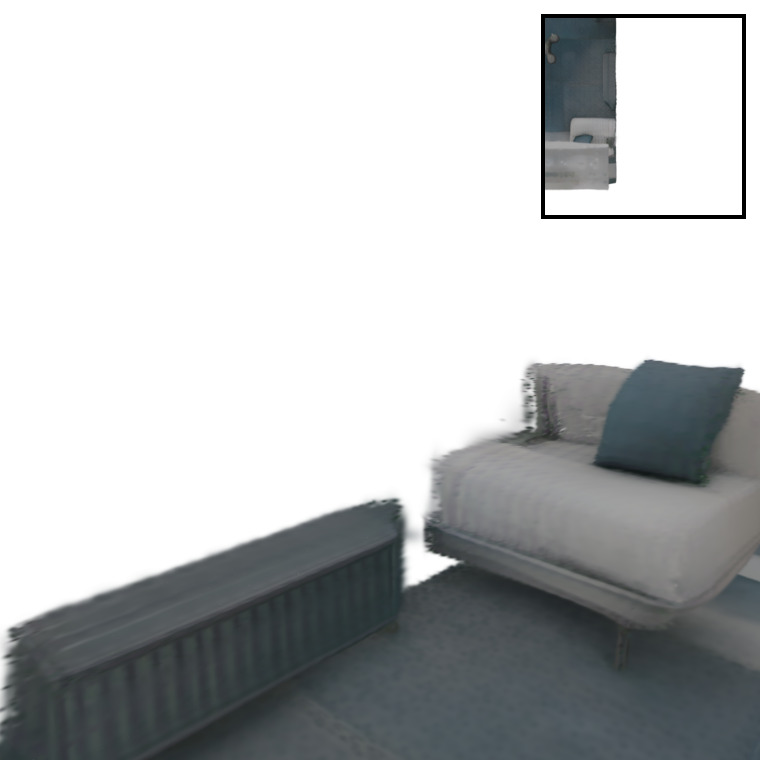}}\qgap
\qimg{\includegraphics{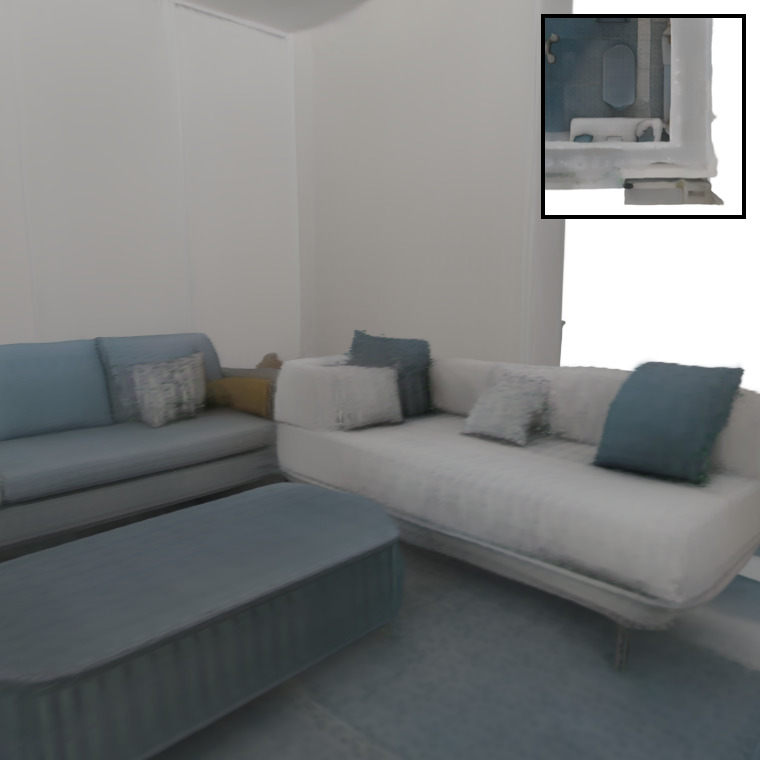}}\qmid
\qimg{\includegraphics{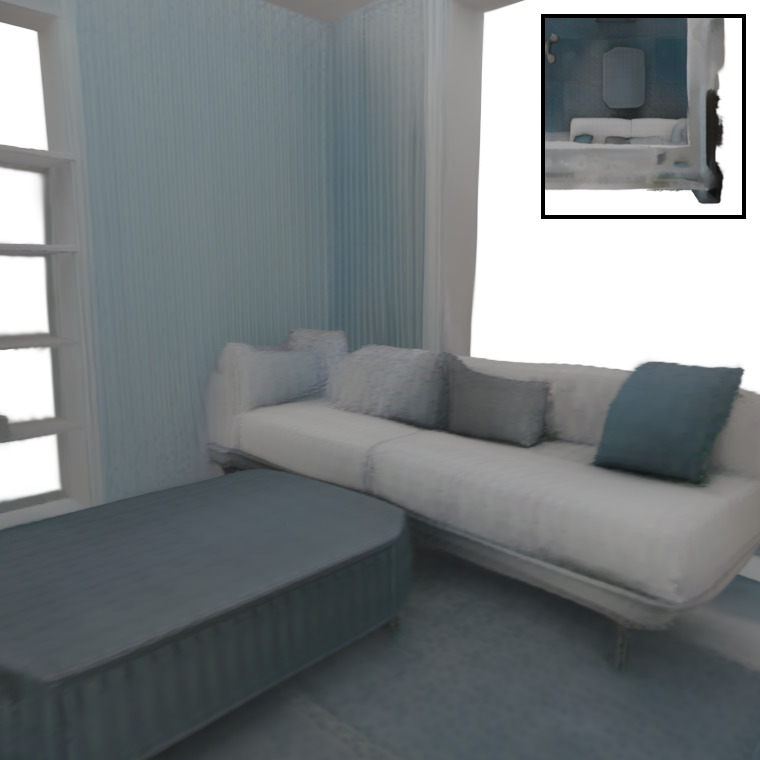}}\qgap
\qimg{\includegraphics{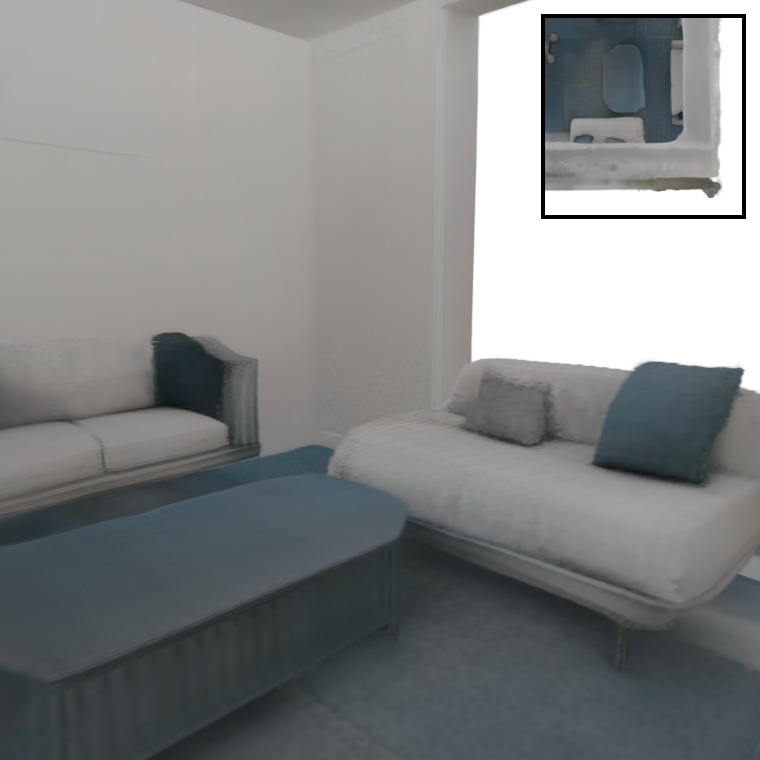}}\qmid
\qimg{\includegraphics{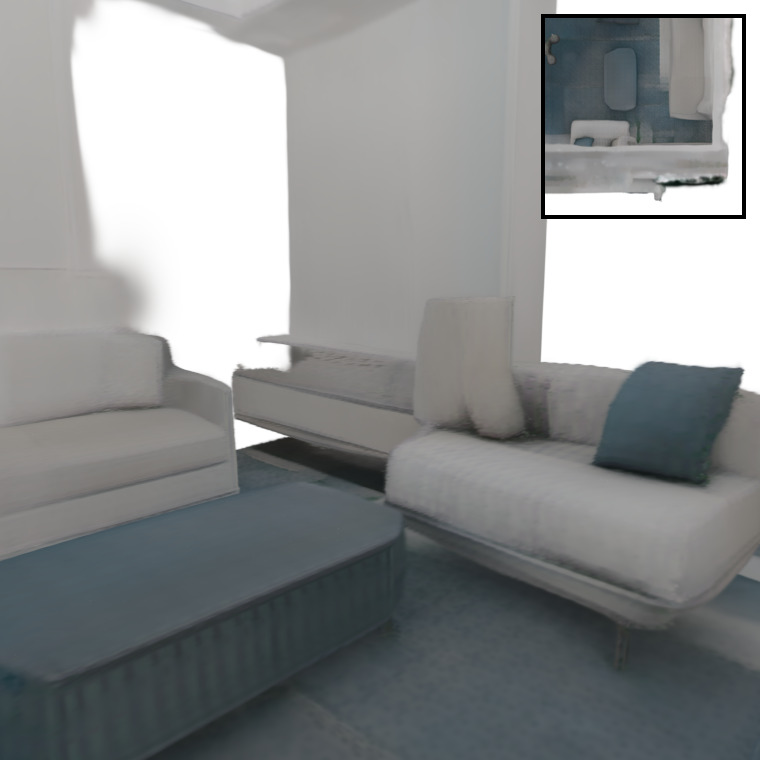}}\qgap
\qimg{\includegraphics{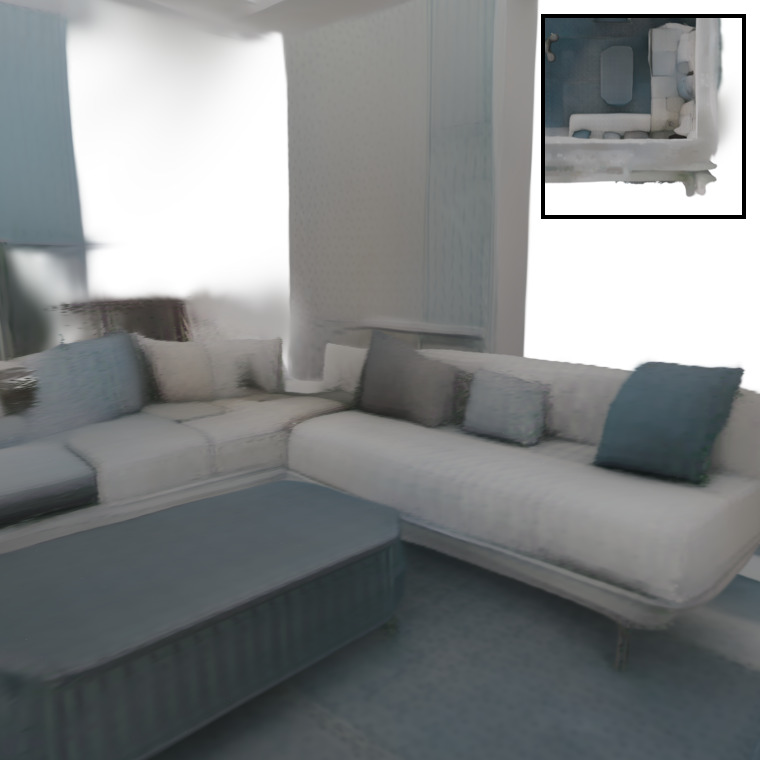}}\par\vspace{1pt}
\qhdrow\qhd{Context}\qgap\qhd{Ground truth}\qmid\qhdd{\textbf{Ours}}\qmid\qhdd{GaussianGPT}\par
\caption{\textbf{Autoregressive generation and completion.}
The top row shows two unconditional samples per method.
The bottom row compares two completions per method from a shared context, next to the reference. GaussianGPT denotes the released model.}
\label{fig:generation}
\end{figure}

\subsection{Semantic understanding}
\label{sec:semexp}

\paragraph{Recognition from the causal state}
\method leads on all eight metrics (\cref{tab:sem}, \cref{fig:semantic} top) from the causal prefix alone, whereas SceneSplat sees the whole chunk.

Specifically, \method reaches 0.578 in 3D mIoU, nearly 20 points above SceneSplat, and lifts mAcc by a wider margin. Foreground mAcc reaches 0.685 and more than doubles the strongest baseline. Thus, the causal prefix carries enough context to tell furniture categories apart. This margin holds in the voting-free 72-view pixel-level evaluation, where 2D mIoU reaches 0.547 and clearly surpasses every baseline. A single causal generative state therefore supports state-of-the-art recognition in both 3D and 2D settings.

\paragraph{Qualitative examples on Replica}
For a zero-shot comparison, we apply all 3D-FRONT models without fine-tuning to Replica~\cite{straub2019replica} (\cref{sec:supp-replica}). Its high-fidelity reconstructions of real indoor spaces differ from our composed scenes in shape and texture. As shown in \cref{fig:zeroshot}, \method distinguishes the sofa, armchairs, and table despite unseen shapes and real-world textures. IGGT and 3DGS-GBP assign bed labels to much of the sofa, while SceneSplat mixes sofa labels into the armchairs. Two further spaces in \cref{fig:supp-zeroshot} show consistent behavior across living and meeting rooms with clearly distinct furniture arrangements and styles.

\paragraph{Semantics of generated content}
The same semantic readout labels newly sampled content during generation, providing categories for both the given context and its continuation. In the first completion of \cref{fig:semantic} (bottom), added chairs, a table extended past the prefix, and the armchair and coffee table of a new seating area each receive distinct categories. Meanwhile, the split table keeps one label across the boundary. Label continuity across a truncated object alongside new functional groups indicates that the causal state tracks component identity as it continues the generated scene.

\subsection{Scene generation and completion}
\label{sec:genexp}

\method achieves state-of-the-art visual fidelity and layout coherence across generation and completion (\cref{tab:gen,fig:generation}). Training on composed scenes establishes a strong baseline by replacing fused shells with complete objects. Building on this foundation, \method improves every unconditional metric and cuts appearance and layout FID by about a tenth to 70.67 and 68.36. For completion, \method leads in appearance, layout, and CLIP alignment at both context ratios, reaching 99.58 layout FID at 50\% context. Semantic and attribute supervision thus guide continuation toward complete, coherent furniture within one shared set of weights (\cref{tab:sem,tab:gen}).

\begin{table}[t]
\centering
\caption{\textbf{Content retention through tokenization.} Recall counts reference Gaussians with a decoded Gaussian of opacity above 0.15 within $5\,\mathrm{cm}$, and $\Delta_\alpha$ is hidden recall lost to the opacity threshold. \bestbox{Blue} marks every best value, including the higher-weight variant.}
\label{tab:tokenizer}
{\footnotesize\setlength{\tabcolsep}{3pt}\renewcommand{\arraystretch}{1.04}%
\begin{tabularx}{\linewidth}{l*{7}{Y}}
\toprule
& & \multicolumn{3}{c}{Reconstruction} & \multicolumn{3}{c}{Retention} \\
\cmidrule(lr){3-5}\cmidrule(lr){6-8}
Tokenizer & $\lambda_{\mathrm{attr}}$ & PSNR$\uparrow$ & SSIM$\uparrow$ & LPIPS$\downarrow$ & Hid.$\uparrow$ & Vis.$\uparrow$ & $\Delta_\alpha\downarrow$ \\
\midrule
GaussianGPT~\cite{von2026gaussiangpt} & \na & 18.29 & 0.7819 & 0.4069 & 83.32 & 84.14 & 9.95 \\
\quad \emph{w/ our data} & 0 & 25.67 & 0.8669 & \best{0.3151} & 81.68 & 88.60 & 17.00 \\
\oursrow \textbf{\method}             & 3 & \best{26.01} & \best{0.8685} & 0.3262 & 92.96 & 93.38 & 0.38 \\
\midrule
\quad\textit{higher weight}           & 10 & 25.61 & 0.8547 & 0.3494 & \best{94.22} & \best{94.17} & \best{0.06} \\
\bottomrule
\end{tabularx}}

\vspace{12pt}
\caption{\textbf{Semantic readout design.} All readouts act on the same shared state with $\lambda=1$. Training throughput (it/s) is measured on one H100, CE is validation next-token cross-entropy, FID and \mbox{L-FID} are unconditional, and \bestbox{Blue} marks the best result.}
\label{tab:readout}
{\footnotesize\setlength{\tabcolsep}{3pt}\renewcommand{\arraystretch}{1.04}%
\begin{tabularx}{\linewidth}{l*{7}{Y}}
\toprule
& \multicolumn{2}{c}{Cost} & \multicolumn{2}{c}{Semantics$\uparrow$} & \multicolumn{3}{c}{Generation$\downarrow$} \\
\cmidrule(lr){2-3}\cmidrule(lr){4-5}\cmidrule(lr){6-8}
Readout & Params & it/s & mIoU & mAcc & CE & FID & \mbox{L-FID} \\
\midrule
\oursrow \textbf{Ours}           & \best{0.54M} & \best{3.24} & 0.578 & \best{0.731} & \best{2.213} & \best{70.67} & \best{68.36} \\
\midrule
Transformer & 25.7M & 2.70 & 0.576 & 0.727 & 2.257 & 72.85 & 74.97 \\
CLIP text~\cite{radford2021learning} & 0.79M & 2.94 & 0.561 & 0.721 & 2.254 & 74.35 & 75.31 \\
Query decoder                           & 3.98M & 2.21 & \best{0.582} & 0.706 & 2.320 & 81.53 & 72.25 \\
\bottomrule
\end{tabularx}}
\end{table}

\begin{figure}[t]
\centering
\renewcommand{\qhd}[1]{\makebox[\qfW]{\small\rmfamily #1}}
\newcommand{\qmid}{\hspace{6pt}}
\setlength{\qfG}{2pt}%
\setlength{\qfW}{\dimexpr(\linewidth-4\qfG-6pt)/6\relax}%
\setlength{\qfH}{0.96\qfW}%
\def\qtrim{0 0 0 0.04}%
\qimg[\qtrim]{\includegraphics{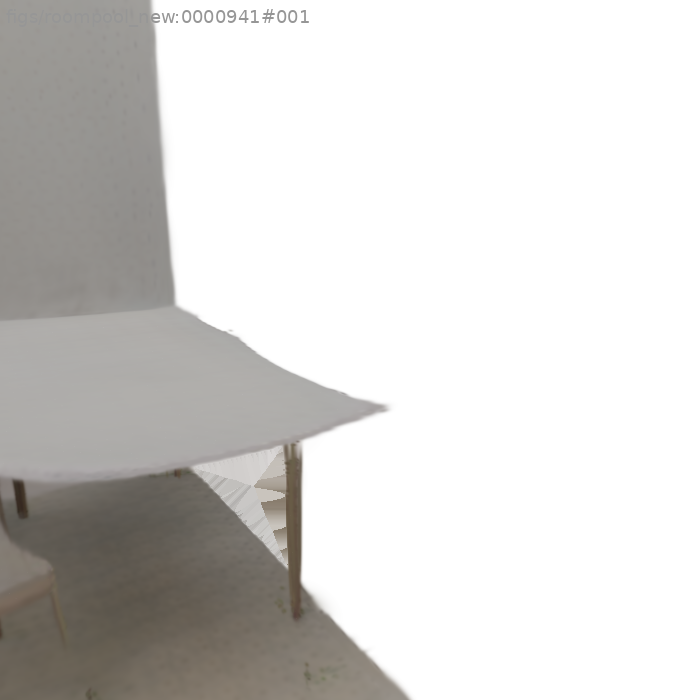}}\qgap
\qimg[\qtrim]{\includegraphics{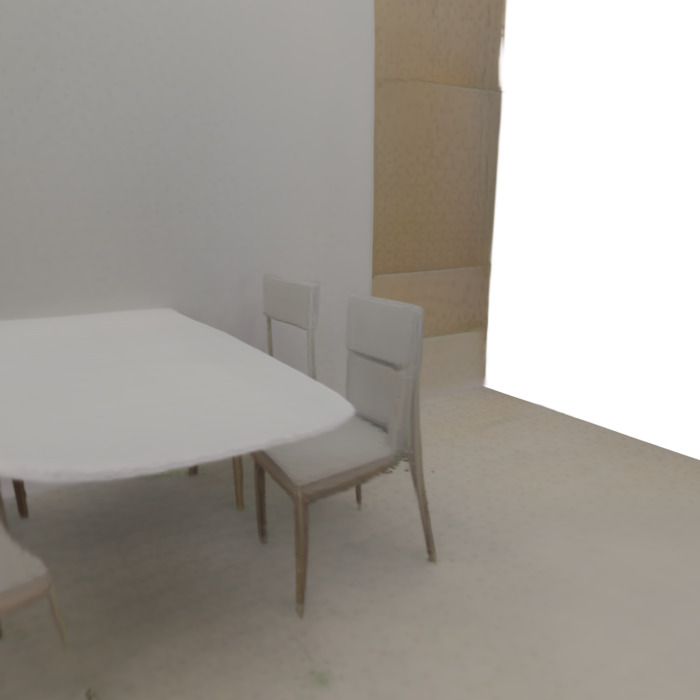}}\qmid
\qimg[\qtrim]{\includegraphics{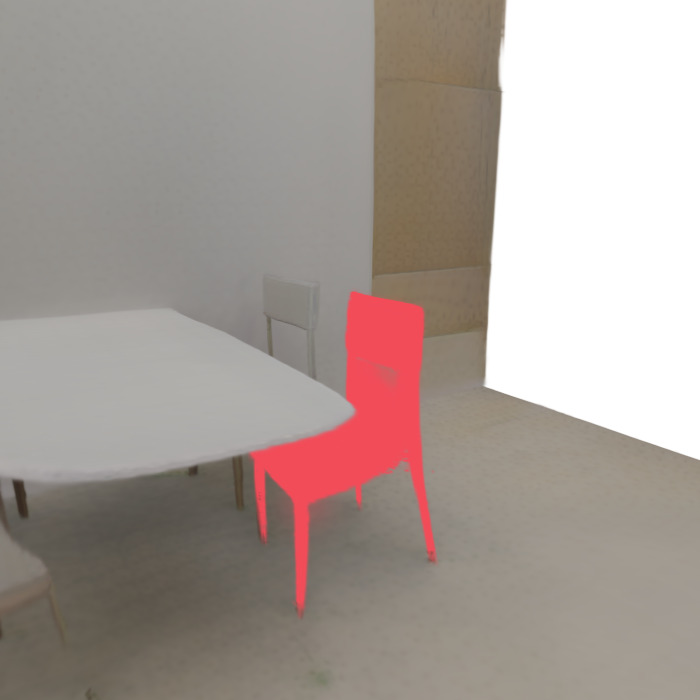}}\qgap
\qimg[\qtrim]{\includegraphics{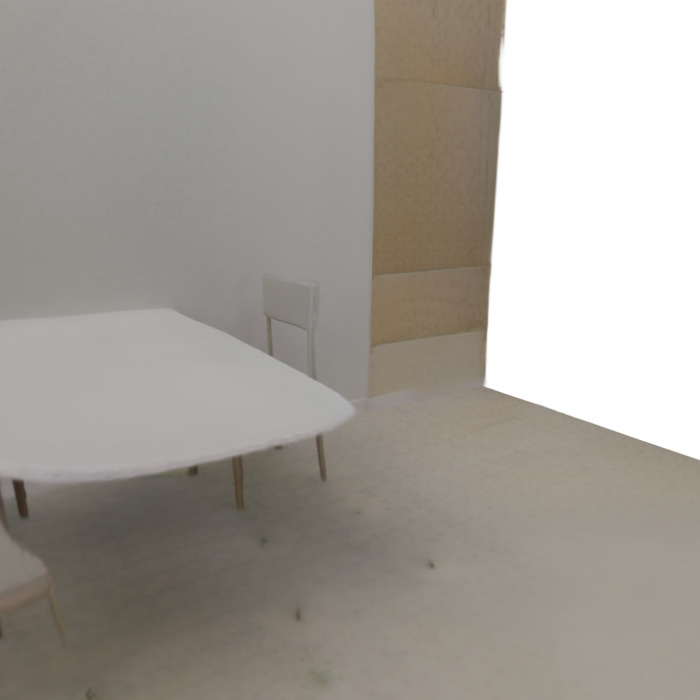}}\qgap
\qimg[\qtrim]{\includegraphics{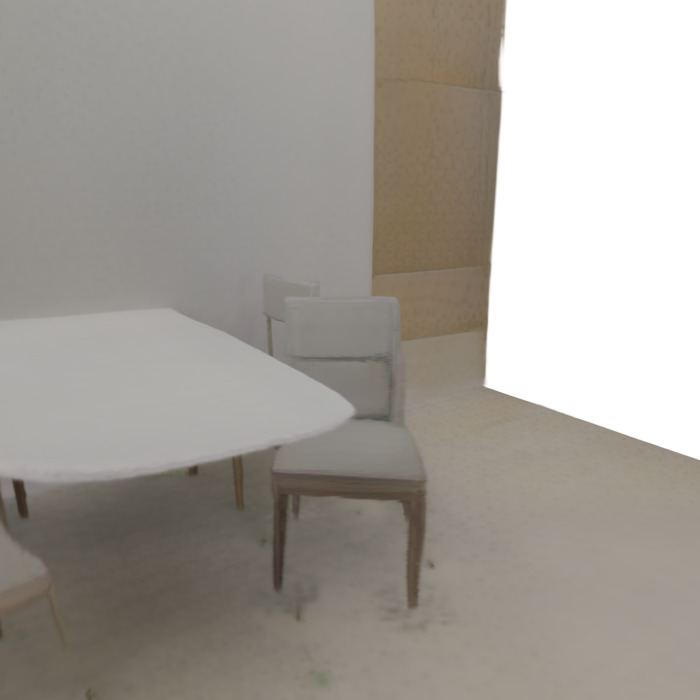}}\qgap
\qimg[\qtrim]{\includegraphics{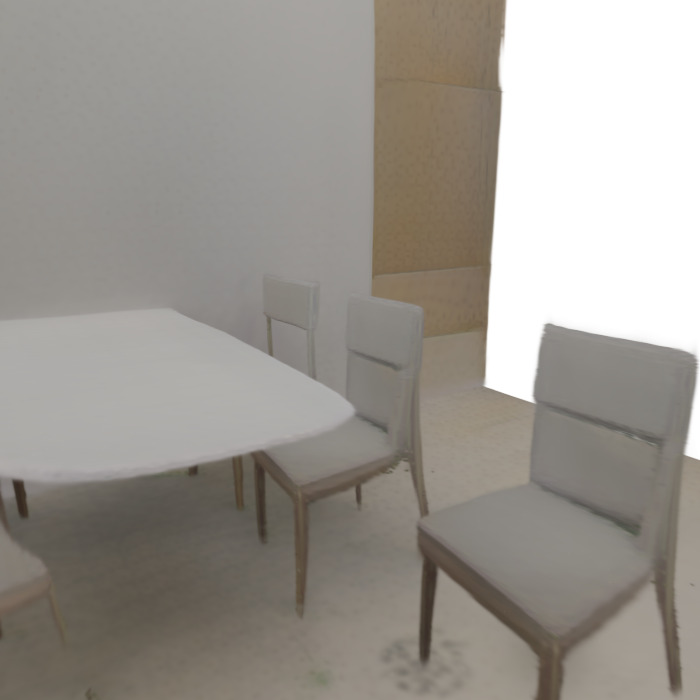}}\par\vspace{1pt}
\qhd{Context}\qgap\qhd{Generated}\qmid
\qhd{Selected}\qgap\qhd{Removed}\qgap\qhd{Rotated}\qgap\qhd{Duplicated}\par
\caption{\textbf{Downstream application on a generated scene.}
A chair grouped by predicted category and spatial connectivity is removed, rotated, or duplicated, and the floor beneath it remains intact.}
\label{fig:edit}
\end{figure}

\subsection{Hidden content preservation}
\label{sec:tokexp}

We evaluate whether hidden geometry survives tokenization by partitioning reference Gaussians by visibility before encoding. A primitive is visible if its projected depth agrees with a rendered house view within $5\,\mathrm{cm}$ in at least one view, and hidden otherwise. All tokenizers share these reference sets. A primitive is recalled when a decoded Gaussian with opacity above 0.15 lies within $5\,\mathrm{cm}$ of its center. We also measure hidden recall without this opacity threshold (\cref{sec:supp-hidden}). The resulting gap $\Delta_\alpha$ distinguishes missing geometry from decoded primitives that are present but low in opacity.

In \cref{tab:tokenizer}, training on complete scenes with rendering losses alone leaves hidden recall at 81.68\% and $\Delta_\alpha$ at 17.00. Thus, occupancy supervision places occluded primitives, whereas vanishing transmittance lets their opacity decay. Without attribute supervision, occluded primitives stay nearly transparent with inaccurate colors and fail to form solid surfaces once exposed. Direct attribute supervision at $\lambda_{\mathrm{attr}}=3$ raises hidden recall by over 11 points to 92.96\% and cuts $\Delta_\alpha$ to 0.38. It also lifts visible recall to 93.38\% with the best PSNR and SSIM. Raising the weight to 10 favors retention over rendering fidelity, whereas $\lambda_{\mathrm{attr}}=3$ brings hidden recall close to visible recall, so occluded backs, undersides, and covered floors survive tokenization.

\paragraph{Downstream application}
Because decoded Gaussians carry predicted categories and preserved hidden surfaces, spatial clustering on predicted labels separates individual furniture pieces (\cref{sec:supp-edit}). This isolates 83.8\% of held-out objects and leaves no hole in 94.0\% of removals from generated scenes. In \cref{fig:edit}, the selected chair is removed, rotated, or duplicated over the intact floor generated beneath it.

\subsection{Ablation studies}
\label{sec:ablation}

\begin{table*}[t]
\centering
\caption{\textbf{Controlled factor analysis.} The first configuration is GaussianGPT \emph{w/ our data}. Generation settings vary within each configuration, and 3D semantics is evaluated on held-out reference scenes as in \cref{tab:sem}. \bestbox{Blue} marks the best result per task and setting.}
\label{tab:factor}
{\footnotesize\setlength{\tabcolsep}{2.5pt}\renewcommand{\arraystretch}{1.00}%
\begin{tabularx}{\textwidth}{YYl*{9}{Y}}
\toprule
\multicolumn{2}{c}{Training} & & \multicolumn{2}{c}{Appearance} & \multicolumn{2}{c}{Geometry} & \multicolumn{2}{c}{Layout} & & \multicolumn{2}{c}{3D sem. (\cref{tab:sem})} \\
\cmidrule(lr){1-2}\cmidrule(lr){4-5}\cmidrule(lr){6-7}\cmidrule(lr){8-9}\cmidrule(lr){11-12}
$\mathcal{L}_{\mathrm{attr}}$ & $\mathcal{L}_{\mathrm{sem}}$ & Generation & FID$\downarrow$ & KID$\downarrow$ & COV$\uparrow$ & MMD$\downarrow$ & FID$\downarrow$ & KID$\downarrow$ & CLIP$\uparrow$ & mIoU$\uparrow$ & mAcc$\uparrow$ \\
\midrule
 &  & Unconditional & 79.35 & 0.080 & 0.412 & 0.075 & 75.73 & 0.043 & \na &  &  \\
 &  & 25\% context & 79.49 & 0.063 & \best{0.955} & \best{0.061} & 108.66 & 0.036 & 0.883 &  &  \\
\multirow{-3}{*}{\na} & \multirow{-3}{*}{\na} & 50\% context & 78.54 & 0.064 & \best{0.965} & 0.058 & 106.87 & 0.040 & 0.889 & \multirow{-3}{*}{\na} & \multirow{-3}{*}{\na} \\
\midrule
 &  & Unconditional & 76.68 & 0.078 & 0.426 & 0.073 & 73.48 & 0.041 & \na &  &  \\
 &  & 25\% context & 78.65 & 0.061 & 0.948 & 0.062 & 106.47 & 0.034 & 0.890 &  &  \\
\multirow{-3}{*}{\na} & \multirow{-3}{*}{\cmark} & 50\% context & 77.95 & 0.062 & 0.955 & 0.056 & 106.38 & 0.039 & 0.887 & \multirow{-3}{*}{0.554} & \multirow{-3}{*}{0.727} \\
\midrule
 &  & Unconditional & 73.53 & 0.076 & \best{0.439} & \best{0.070} & 70.31 & 0.039 & \na &  &  \\
 &  & 25\% context & \best{72.95} & 0.058 & 0.938 & 0.067 & 106.77 & 0.033 & 0.884 &  &  \\
\multirow{-3}{*}{\cmark} & \multirow{-3}{*}{\na} & 50\% context & 74.07 & 0.059 & 0.961 & 0.055 & 102.17 & 0.033 & \best{0.909} & \multirow{-3}{*}{\na} & \multirow{-3}{*}{\na} \\
\midrule
\oursrow  &  & Unconditional & \best{70.67} & \best{0.071} & \cellcolor{oursrowcolor}0.429 & \cellcolor{oursrowcolor}0.072 & \best{68.36} & \best{0.036} & \cellcolor{oursrowcolor}\na & \cellcolor{bestcellcolor} & \cellcolor{bestcellcolor} \\
\oursrow  &  & 25\% context & \cellcolor{oursrowcolor}73.84 & \best{0.056} & \cellcolor{oursrowcolor}0.940 & \cellcolor{oursrowcolor}0.065 & \best{101.73} & \best{0.029} & \best{0.892} & \cellcolor{bestcellcolor} & \cellcolor{bestcellcolor} \\
\oursrow \multirow{-3}{*}{\cmark} & \multirow{-3}{*}{\cmark} & 50\% context & \best{73.76} & \best{0.056} & \best{0.965} & \best{0.053} & \best{99.58} & \best{0.029} & \cellcolor{oursrowcolor}0.900 & \cellcolor{bestcellcolor}\multirow{-3}{*}{\textbf{0.578}} & \cellcolor{bestcellcolor}\multirow{-3}{*}{\textbf{0.731}} \\
\bottomrule
\end{tabularx}}
\end{table*}

\begin{table*}[t]
\centering
\begin{minipage}[t]{0.465\textwidth}
\centering
\caption{\textbf{Semantic loss weight $\lambda$.} $\lambda=0$ removes the semantic head, and $\lambda=1$ is our setting. The tokenizer is fixed across runs to isolate semantic supervision. CE is next-token cross-entropy, and FID and L-FID refer to unconditional generation as in \cref{tab:gen}. \bestbox{Blue} highlights the best result for each reported metric.}
\label{tab:lambda}
{\footnotesize\setlength{\tabcolsep}{1pt}\renewcommand{\arraystretch}{1.08}%
\begin{tabularx}{\linewidth}{*{6}{Y}}
\toprule
$\lambda$ & mIoU$\uparrow$ & mAcc$\uparrow$ & \mbox{Val CE}$\downarrow$ & FID$\downarrow$ & \mbox{L-FID}$\downarrow$ \\
\midrule
0 & \na & \na & 2.221 & 73.53 & 70.31 \\
\oursrow \textbf{1} & 0.578 & 0.731 & \best{2.213} & \best{70.67} & \best{68.36} \\
3 & \best{0.592} & \best{0.744} & 2.339 & 75.51 & 74.82 \\
\bottomrule
\end{tabularx}}
\end{minipage}\hfill
\begin{minipage}[t]{0.510\textwidth}
\centering
\caption{\textbf{Training scheme and objective.} The frozen backbone uses released GaussianGPT weights~\cite{von2026gaussiangpt}, with only the readout trained. Lovász-Softmax replaces per-cell semantic cross-entropy. CE denotes next-token cross-entropy on the training and validation splits. \bestbox{Blue} marks the best result in each column across training~variants.}
\label{tab:variants}
{\footnotesize\setlength{\tabcolsep}{1pt}\renewcommand{\arraystretch}{1.08}%
\begin{tabularx}{\linewidth}{l*{4}{Y}}
\toprule
Variant & Train$\downarrow$ & Val$\downarrow$ & mIoU$\uparrow$ & mAcc$\uparrow$ \\
\midrule
\oursrow \textbf{Joint training (ours)} & \best{2.122} & \best{2.213} & 0.578 & \best{0.731} \\
Frozen backbone & 2.870 & 2.854 & 0.342 & 0.561 \\
Lovász-Softmax objective~\cite{berman2018lovasz} & 2.294 & 2.317 & \best{0.584} & 0.722 \\
\bottomrule
\end{tabularx}}
\end{minipage}
\end{table*}

\paragraph{Semantic learning improves scene construction}
Because classifying a cell requires the AR state to resolve object identity and spatial context, we test in \cref{tab:factor} whether semantic supervision aids generation. Adding $\mathcal{L}_{\mathrm{sem}}$ improves layout FID, layout KID, and appearance KID in all six paired comparisons with and without $\mathcal{L}_{\mathrm{attr}}$, and raises 25\%-context CLIP similarity in both. Resolving component identity thus helps the state arrange coherent continuations. In parallel, $\mathcal{L}_{\mathrm{attr}}$ preserves complete object surfaces in the feature tokens (\cref{tab:tokenizer}). It lowers unconditional appearance FID in both semantic settings and lifts 3D mIoU from 0.554 to 0.578, so complete surfaces also sharpen recognition. Combining both designs gives the best layout FID and KID everywhere.

\paragraph{Learning semantics within the generative state}
With the tokenizer fixed, $\lambda=1$ improves appearance FID, layout FID, and next-token CE over $\lambda=0$ (\cref{tab:lambda}). Category supervision thus steers the state toward object structure and sharpens token prediction. Raising $\lambda$ to 3 lifts recognition to 0.592 mIoU while trading off CE and FID, so $\lambda=1$ balances both. By contrast, probing the frozen released multi-view GaussianGPT reaches 0.342 mIoU against 0.578 for the shared state trained jointly with generation (\cref{tab:variants}).

\paragraph{Readout capacity}
Because a heavy head can absorb context that would otherwise shape the shared AR state, we vary readout design in \cref{tab:readout}. Our 0.54M-parameter point-wise projection achieves the highest mAcc, lowest next-token CE, best appearance and layout FID, and fastest throughput. A 48 times larger transformer head worsens CE, layout FID, and accuracy. A Mask2Former query decoder~\cite{cheng2022masked} pools across cells inside the head and edges mIoU to 0.582, yet this pulls context out of the shared state, raising FID to 81.53 and slowing throughput to 2.21 it/s. The per-cell CLIP text readout also trails, as it ties categories to a frozen language embedding space instead of learning them from the shared state. A local readout thus keeps context in the shared state, serving both recognition and scene continuation.

\paragraph{Objective alignment}
Lov\'asz-Softmax~\cite{berman2018lovasz} targets overlap through a Jaccard surrogate and reaches 0.584 mIoU (\cref{tab:variants}). By contrast, per-cell cross-entropy optimizes the log-likelihood of \cref{eq:joint-scene} with higher mAcc and lower next-token CE. Because it shares one likelihood with token prediction, we adopt it as the default semantic objective.

\section{Conclusion}
\label{sec:conclusion}

We presented \method, a unified autoregressive framework for understanding and generating composable 3D Gaussian scenes. Because each cell holds an object fragment, supervising its category right after each feature token ties recognition to the causal state that drives continuation. Reading categories locally forces object context into the shared transformer. Such coupling improves generated layouts while the same causal state recognizes scenes more accurately than dedicated segmentation methods. In parallel, complete component targets and 3D attribute supervision preserve occluded backs, undersides, and covered floors. These hidden surfaces are recalled nearly as well as visible ones, so every generated component stays complete. Together, the two designs give one model state-of-the-art semantic segmentation, visual fidelity, and layout coherence across both scene understanding and generation.

\FloatBarrier
\begingroup
\setlength{\bibsep}{0.5pt plus 0.5pt minus 0.5pt}\interlinepenalty=10000
\raggedright
\bibliographystyle{unsrtnat}
\bibliography{main}
\endgroup

\ifincludesupp
  \clearpage
\appendix
\section*{Appendix}

\newcommand{\apxcls}[1]{\texttt{#1}}
\definecolor{c-void}{RGB}{40,40,40}        \definecolor{c-floor}{RGB}{150,130,110}
\definecolor{c-ceiling}{RGB}{200,200,210}  \definecolor{c-wall}{RGB}{225,220,210}
\definecolor{c-door}{RGB}{140,90,60}       \definecolor{c-window}{RGB}{120,190,230}
\definecolor{c-stair}{RGB}{110,110,140}    \definecolor{c-structure}{RGB}{170,170,170}
\definecolor{c-sofa}{RGB}{220,60,60}       \definecolor{c-chair}{RGB}{250,150,40}
\definecolor{c-stool}{RGB}{250,210,60}     \definecolor{c-bed}{RGB}{200,50,160}
\definecolor{c-table}{RGB}{60,180,80}      \definecolor{c-desk}{RGB}{30,130,90}
\definecolor{c-cabinet}{RGB}{60,110,220}   \definecolor{c-shelf}{RGB}{100,170,250}
\definecolor{c-wardrobe}{RGB}{30,60,170}   \definecolor{c-lamp}{RGB}{255,240,120}
\definecolor{c-appliance}{RGB}{150,80,200} \definecolor{c-sanitary}{RGB}{80,230,220}
\definecolor{c-decor}{RGB}{255,120,190}    \definecolor{c-furniture_other}{RGB}{190,140,90}
\definecolor{c-other}{RGB}{120,120,120}
\newcommand{\apxswatch}[1]{\textcolor{c-#1}{\rule{0.8em}{0.8em}}}

\newlength{\apxpw}
\newsavebox{\apxnat}\newlength{\apxtl}\newlength{\apxtr}\newlength{\apxtt}
\newcommand{\apxcut}[4]{%
  \setlength{\apxtl}{\dimexpr #2\wd\apxnat*#1\relax}\setlength{\apxtr}{\dimexpr\wd\apxnat-\apxtl-#3\wd\apxnat\relax}%
  \setlength{\apxtt}{#4\wd\apxnat}}
\def\apxgrab\includegraphics#1{\def\apxfile{#1}}
\newcommand{\apxpart}[2]{\apxgrab#1\sbox{\apxnat}{\includegraphics{\apxfile}}%
  \ifdim\ht\apxnat>0.34\wd\apxnat \apxcut{#2}{0.33618}{0.32765}{0.021331}\else\apxcut{#2}{0.33448}{0.33103}{0}\fi
  \includegraphics[trim={{\apxtl} 0 {\apxtr} {\apxtt}},clip,width=\apxpw]{\apxfile}}
\newcommand{\apxcase}[1]{\begin{tabular}{@{}c@{}}\apxpart{#1}{0}\\[1pt]\apxpart{#1}{1}\\[1pt]\apxpart{#1}{2}\end{tabular}}
\newcommand{\apxlabs}{\begin{tabular}{@{}c@{}}\rotatebox{90}{\makebox[\apxpw]{\footnotesize\rmfamily RGB}}\\[1pt]\rotatebox{90}{\makebox[\apxpw]{\footnotesize\rmfamily Ground truth}}\\[1pt]\rotatebox{90}{\makebox[\apxpw]{\footnotesize\rmfamily\textbf{Ours}}}\end{tabular}}
\newlength{\apxcw}

\section{Data construction}
\label{sec:supp-data}

Our training targets preserve the geometry of individual components before scene assembly. The empty room is fitted to renders with furniture removed, and each furniture asset is converted from its complete mesh. Composing the two with the 3D-FRONT layout~\cite{fu20213d} supplies surfaces hidden in the furnished room, such as the floor beneath a sofa or the back of a wardrobe, together with Gaussian category and instance annotations. \Cref{fig:supp-pipeline} summarizes the construction, and this section gives its parameters. Citations throughout the supplement use the main paper's bibliography.

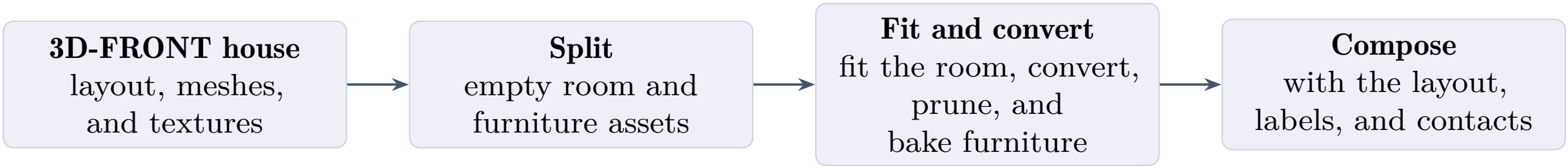
\begin{figure}[ht]
\centering
\begin{tikzpicture}[
  stage/.style={draw=ziplabline, fill=ziplabcard, rounded corners=3pt, align=center,
    font=\footnotesize, text width=0.2\linewidth, minimum height=1.3cm, inner sep=4pt},
  arr/.style={-{Stealth[length=5pt]}, ziplabgray, line width=0.7pt}]
\node[stage] (a) {\textbf{3D-FRONT house}\\layout, meshes,\\and textures};
\node[stage, right=18pt of a] (b) {\textbf{Split}\\empty room and\\furniture assets};
\node[stage, right=18pt of b] (c) {\textbf{Fit and convert}\\fit the room, convert,\\prune, and bake furniture};
\node[stage, right=18pt of c] (d) {\textbf{Compose}\\with the layout,\\labels, and contacts};
\draw[arr] (a) -- (b);
\draw[arr] (b) -- (c);
\draw[arr] (c) -- (d);
\end{tikzpicture}
\caption{\textbf{Per-house data construction.} Each composed scene is then tokenized with eight combinations of rotation and reflection.}
\label{fig:supp-pipeline}
\end{figure}

\textbf{Splitting furniture from the room.}
An instance is extracted as furniture if its footprint is at least 0.15\,m$^2$ or its height at least 0.6\,m, and railings and build elements are never extracted. Lamps with emissive materials remain in the empty scene as light sources but are made invisible to the camera, and their geometry is composed back as Gaussians like other furniture. Layout transforms come from Blender's world matrices and include reflections and anisotropic scale, as 3.5\% of 3D-FRONT furniture instances are mirrored.

\textbf{Rendering.}
All renders use BlenderProc with Cycles at $960\times960$ pixels and 16 samples per pixel, with a black world so that the room is lit by the 3D-FRONT ceiling emitters and lamps alone. Cameras follow a walk through every room at standing height. The camera looks at a point 3\,m ahead on the path, orbits each piece of furniture from four directions, and receives 150 additional poses chosen to cover surfaces the walk misses. The empty room is rendered with 175 views per 100\,m$^2$ of floor, with at least 120 and at most 600 views.

\textbf{Empty-room fitting.}
The empty room is fitted on the tokenizer's 2.5\,cm grid with at most one Gaussian per voxel. A Gaussian's center is its voxel anchor plus an offset $1.5\,v\tanh(\cdot)$ and its scale is $2v\,\sigma(\cdot)$ with $v=2.5$\,cm, so every Gaussian stays representable by the tokenizer with an extent of at most 5\,cm. The fit is initialized from Gaussians sampled on the room mesh with the mesh albedo as color and runs for 35,000 iterations, with pruning until iteration 17,500 and opacity resets until iteration 8,750, and 68 views are held out. Gaussians initialized from the mesh are never pruned, so walls and floors stay closed even where they are rarely seen. Structural Gaussians have a minimum scale of 1.8\,cm, which is applied to structure alone because a global minimum inflates small objects. Gaussians observed in fewer than 12 views are handled explicitly. Their colors are frozen if they are observed in fewer than 8 views, higher-order color is frozen below 32 observations and clamped to 0.3, and structural colors are set to the mesh albedo times a smooth per-object gain field obtained by kernel regression with $\sigma=0.25$\,m and weighted by observation count. Color gradients are applied to Gaussians at the first surface along each ray, with depth within two voxels of that surface.

\textbf{Furniture conversion.}
Each 3D-FUTURE mesh~\cite{fu20213dfuture} used by a layout is converted once into Gaussians without optimization. Points are sampled on each triangle in proportion to its area, at $2\times140^2$ samples per m$^2$. Each Gaussian is a flat disc in the triangle plane, as in SuGaR~\cite{guedon2024sugar} and GaMeS~\cite{waczynska2026games}. Its rotation is the triangle frame, its in-plane extents follow the local sample spacing with an overlap factor of 2.0, its aspect ratio is at most 4, its extent at most 2\,cm, and its opacity 0.99. The complete mesh gives each asset its back and underside, and the 11,034 assets hold $3.70\times10^9$ Gaussians.

\textbf{Furniture colors.}
Colors are transferred per placed instance from the furnished renders. Every Gaussian is projected into the renders and accepted where its depth agrees with the rendered depth inside an eroded instance mask, and the accepted observations are averaged. Gaussians that no camera observes take their texture color scaled by the gain of their observed neighboring Gaussians on the same object.

\textbf{Furniture pruning.}
Converted assets are about ten times denser than fitted rooms. Each asset is pruned with PUP~3D-GS~\cite{hanson2025pup} using Fisher-information scores in two rounds, each followed by 5,000 fine-tuning steps on renders of the isolated asset from an orbit with degree-0 color and a white background. We change two things. First, pruning is stratified over 2.5\,cm voxels. Gaussians are ranked within their voxel and survivors are taken from every voxel in turn, instead of by a global score that would concentrate survivors on silhouettes and hollow out flat regions. Second, scales are clamped to the tokenizer's limit of 5\,cm after every fine-tuning step. Since scores depend on color, an asset is pruned in a lit version given by the baked colors of its instance of median brightness, and every surviving Gaussian keeps the index of its source Gaussian so that each placed instance recovers its own baked colors. Pruning reduces the library from $3.70\times10^9$ to $2.71\times10^8$ Gaussians (7.3\%), with a median of 2.33 Gaussians per occupied voxel and none above 5\,cm. On 36 test assets, the stratified and clamped variant reaches 37.3\,dB PSNR, compared with 32.8\,dB for unmodified PUP and 20.6\,dB for random pruning to the same count.

\textbf{Composition and contacts.}
Each asset is placed with its layout transform. Covariances are transformed exactly, and reflected transforms are handled through the SVD of $A\,R\,\mathrm{diag}(s)$. Where furniture meets the room, three fixes remove artifacts of fitted floor Gaussians. Floor Gaussians within 10\,cm of furniture are replaced by flat up-facing discs of 1.5\,cm colored from the undisturbed floor around them, room Gaussians within 3\,cm of furniture are removed, and room Gaussians within 10\,cm have their extent capped at 2\,cm. When the tokenizer keeps one Gaussian per voxel, it keeps the most opaque one, and in voxels shared by furniture and room, furniture is given priority by raising its opacity logit just above the room's. Furniture Gaussians take the category and instance of their source object, and room Gaussians take the category of the room-mesh element from which they were initialized. Instances that 3D-FRONT stores as part of the room mesh belong to the room and take the \apxcls{structure} label. \Cref{tab:supp-dataset} summarizes the data.

\begin{table}[t]
\centering
\caption{\textbf{Statistics of the composed 3D-FRONT scenes.}}
\label{tab:supp-dataset}
\footnotesize
\begin{tabular}{@{}lr@{}}
\toprule
Quantity & Value \\
\midrule
Held-out chunks for semantic evaluation & 480 \\
Converted furniture assets & 11,034 \\
Furniture Gaussians before pruning & $3.70\times10^{9}$ \\
Furniture Gaussians after pruning & $2.71\times10^{8}$ \\
Token variants per house & 8 \\
\bottomrule
\end{tabular}
\end{table}

\section{Implementation details}
\label{sec:supp-impl}

\Cref{tab:supp-impl} lists the full configuration of the reported models.

\textbf{Matched fine-tuning.}
Every model in the paper, including \method, all controlled variants and ablations, and all fine-tuned semantic baselines, is trained on the same training split of the composed scenes for a fixed schedule of 6,000 steps, by which point training losses have converged and stop changing. Hyperparameters and checkpoints are therefore not selected on the evaluation data. \method and GaussianGPT \emph{w/ our data} start from the same released tokenizer and transformer weights. The controlled variants in \cref{tab:tokenizer,tab:readout,tab:factor,tab:lambda,tab:variants} specify the tokenizer objective, readout, or training scheme being compared. The semantic baselines use this same training split and category vocabulary, so recognition is evaluated using the same scene content and category definitions.

\textbf{Tokenizer.}
The tokenizer follows the sparse autoencoder architecture of~\cite{von2026gaussiangpt} and is fine-tuned from its released 3D-FRONT weights on the composed scenes. It is trained with the rendering, occupancy, and quantization terms of \cref{eq:ae} together with our attribute loss $\mathcal{L}_{\mathrm{attr}}$ with weight $\lambda_{\mathrm{attr}}=3$ on 2.5\,cm cells. Within each attribute group of \cref{eq:attr}, $|\cdot|$ averages absolute differences over channels, so the channel count does not set the weight of a group. Opacity is compared after the sigmoid, which avoids large logit differences near zero and one, and its target is the supplied value rather than a constant that would drive every primitive to full opacity. Log-scale differences capture relative changes in extent, and $\rho=3$ balances them against opacity and color.

\textbf{Transformer and semantic readout.}
The transformer follows the architecture of~\cite{von2026gaussiangpt}, is initialized from its released weights, and is trained on tokens of the fine-tuned tokenizer. Each latent voxel is a position token followed by a feature token. The position vocabulary enumerates the $20^3$ cells of a chunk, and sampling enforces increasing positions. The semantic readout is a two-layer MLP ($1024\rightarrow512\rightarrow23$ with SiLU) on the final hidden state of each feature token, trained jointly with next-token prediction.

\textbf{Readout variants.}
The variants of \cref{tab:readout} act on the same final hidden states and are trained with the same objective and training budget. The transformer branch adds transformer layers on top of the shared states before classification (25.7M parameters). The CLIP text classifier projects each state into the CLIP text space and classifies by similarity to the embedded category names (0.79M parameters). The query decoder follows Mask2Former~\cite{cheng2022masked}, in which learned queries cross-attend to the cell states to predict a semantic category and a spatial mask per query (3.98M parameters).

\textbf{Semantic baselines.}
All semantic baselines in \cref{tab:sem} are fine-tuned on the same training split of the composed scenes with our 23-class vocabulary, and they receive the same training data and a training budget matched to \method. Image-based methods receive RGB renderings of the training scenes from the evaluation camera distribution, and SceneSplat retains its Point Transformer V3 backbone~\cite{wu2024point} and learns directly from Gaussians of the composed scenes. Following its open-vocabulary design, SceneSplat has no classification head and pulls each Gaussian feature toward the SigLIP2 text embedding of its ground-truth class name with a cosine loss and an L2 loss of equal weight, and it predicts the class whose name embedding has the highest cosine similarity.

\begin{table*}[p]
\centering
\caption{\textbf{Configuration of the reported models.} The tokenizer encodes scenes, and the transformer predicts both tokens and categories.}
\label{tab:supp-impl}
\footnotesize
\begin{tabular}{@{}llp{0.66\linewidth}@{}}
\toprule
& Item & Value \\
\midrule
\multirow{6}{*}{Tokenizer}
& Base / latent voxel & 2.5\,cm / 20\,cm (three $2\times$ stages), one Gaussian per base voxel \\
& Encoder / decoder & sparse 3D CNN (MinkowskiEngine), embedding dim.\ 64, at most 512 channels \\
& Quantization & LFQ~\cite{yu2024language}, 4,096 codes, one token per latent voxel \\
& Gaussian attributes & offset, opacity, scale, rotation, base color (degree 0) \\
& Optimizer & AdamW, lr $10^{-4}$, no weight decay, cosine to $0.1\times$, no warm-up, bf16 \\
& Batch & 1 scene per GPU, 2 GPUs, gradient accumulation 4 (8 scenes per step) \\
\midrule
\multirow{9}{*}{Transformer}
& Architecture & 24 layers, width 1024, 16 heads, 3D RoPE on latent coordinates \\
& Context & 16,384 tokens, chunk of $20^3$ latent voxels (4\,m), $x$-major order \\
& Vocabulary & 8,000 position + 4,096 feature tokens + special tokens \\
& Optimizer & Muon for matrices (lr 0.02), AdamW $(\beta_1,\beta_2)=(0.8,0.95)$ for embeddings (0.2), output layer (0.004), and scalars (0.5), AdamW rates scaled by $(1024/768)^{-1/2}$ \\
& Weight decay & $0.2\cdot(12/24)^2=0.05$ on Muon groups, decayed linearly to 0 \\
& Schedule & cosine to $0.1\times$, no warm-up, bf16 \\
& Semantic readout & MLP $1024\rightarrow512\rightarrow23$ (SiLU), lr $10^{-3}$, $\lambda=1$ \\
& Batch & 4 chunks per GPU, 4 GPUs, accumulation 4 (64 chunks per step) \\
& Augmentation & 4 rotations $\times$ reflection of $x$, chunk locations with $\ge$30\% occupancy \\
\bottomrule
\end{tabular}
\end{table*}

\section{Evaluation protocol}
\label{sec:supp-protocol}

\begin{table*}[p]
\centering
\caption{\textbf{Semantic classes and the 3D-FRONT categories folded into each.} The mapping groups the 99 categories of 3D-FRONT into 23 classes. The three residual classes are excluded from semantic evaluation, leaving the 20 classes used for all reported recognition metrics.}
\label{tab:supp-classes}
\footnotesize
\setlength{\tabcolsep}{4pt}
\begin{tabular}{@{}lp{0.80\linewidth}@{}}
\toprule Class & 3D-FRONT categories \\ \midrule
\multicolumn{2}{@{}l}{\emph{Structure}} \\
\apxswatch{floor}\ \apxcls{floor} & Floor, SlabBottom \\
\apxswatch{ceiling}\ \apxcls{ceiling} & Ceiling, SmartCustomizedCeiling, CustomizedCeiling, ExtrusionCustomizedCeilingModel, SlabTop \\
\apxswatch{wall}\ \apxcls{wall} & WallInner, WallOuter, WallTop, WallBottom, Baseboard, Pocket, CustomizedFeatureWall, CustomizedBackgroundModel, ExtrusionCustomizedBackgroundWall, Customized\_wainscot \\
\apxswatch{door}\ \apxcls{door} & Door \\
\apxswatch{window}\ \apxcls{window} & Window, BayWindow \\
\apxswatch{stair}\ \apxcls{stair} & Stair \\
\midrule
\multicolumn{2}{@{}l}{\emph{Furniture and fixtures}} \\
\apxswatch{sofa}\ \apxcls{sofa} & sofa, two-seat sofa, three-seat / multi-person sofa, L-shaped sofa, chaise longue sofa, lazy sofa \\
\apxswatch{chair}\ \apxcls{chair} & chair, dining chair, armchair, lounge chair / book-chair / computer chair, dressing chair, classic Chinese chair \\
\apxswatch{stool}\ \apxcls{stool} & footstool / sofastool / bed end stool / stool, pier / stool, barstool \\
\apxswatch{bed}\ \apxcls{bed} & bed, double bed, single bed, kids bed, bunk bed, bed frame \\
\apxswatch{table}\ \apxcls{table} & table, dining table, tea table, round end table, corner / side table, dressing table \\
\apxswatch{desk}\ \apxcls{desk} & desk \\
\apxswatch{cabinet}\ \apxcls{cabinet} & cabinet, kitchen cabinet, children cabinet, storage unit, media unit, TV stand, nightstand, drawer chest / corner cabinet, sideboard / side cabinet / console, cabinet / shelf / desk, cabinet / lightband \\
\apxswatch{shelf}\ \apxcls{shelf} & shelf, bookcase / jewelry armoire \\
\apxswatch{wardrobe}\ \apxcls{wardrobe} & wardrobe \\
\apxswatch{lamp}\ \apxcls{lamp} & ceiling lamp, pendant lamp, lighting, lightband \\
\apxswatch{appliance}\ \apxcls{appliance} & appliance, electric, electronics, wine cooler \\
\apxswatch{sanitary}\ \apxcls{sanitary} & basin, bath \\
\apxswatch{decor}\ \apxcls{decor} & plants, art, accessory, mirror \\
\apxswatch{furniture_other}\ \apxcls{furniture\_other} & customized furniture, customized fixed furniture, outdoor furniture \\
\midrule
\multicolumn{2}{@{}l}{\emph{Residual}} \\
\apxswatch{void}\ \apxcls{void} & no category \\
\apxswatch{other}\ \apxcls{other} & others, recreation, CustomizedPersonalizedModel, 200 -- on the floor, 300 -- on top of others, 400 -- attach to wall, 500 -- attach to ceiling \\
\apxswatch{structure}\ \apxcls{structure} & Beam, Column, Flue, Cornice, SewerPipe, Hole, Build Element, SlabSide, CustomizedPlatform, Front, Back \\
\bottomrule
\end{tabular}
\end{table*}

\begin{figure*}[t]
\centering
\renewcommand{\qhd}[1]{\makebox[\qfW]{\small\rmfamily #1}}%
\renewcommand{\qrow}[1]{\parbox[c][\qfH][c]{\qfL}{\centering\rotatebox{90}{\footnotesize\rmfamily #1}}}%
\setlength{\qfL}{11pt}%
\setlength{\qfG}{1pt}%
\setlength{\qfW}{\dimexpr(\linewidth-\qfL-5\qfG-0.5pt)/6\relax}%
\setlength{\qfH}{0.75\qfW}%
\qhdrow\qhd{Input}\qgap\qhd{Ground truth}\qgap\qhd{\textbf{Ours}}\qgap\qhd{IGGT~\cite{li2025iggt}}\qgap\qhd{3DGS-GBP~\cite{joseph2025gradient}}\qgap\qhd{SceneSplat~\cite{li2025scenesplat}}\qhdskip
\qrow{Living room}%
\qimg{\includegraphics{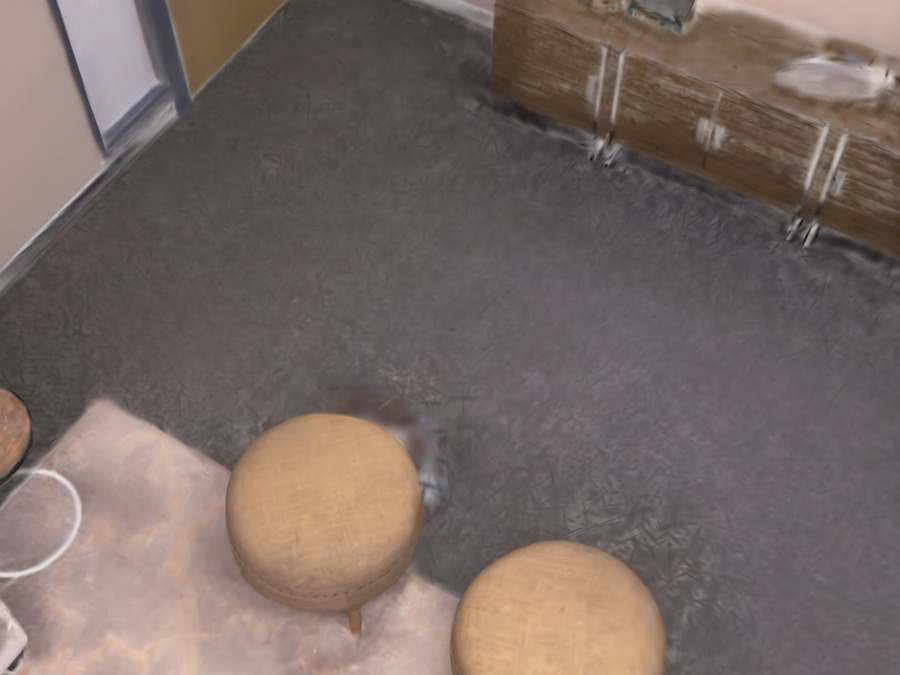}}\qgap
\qimg{\includegraphics{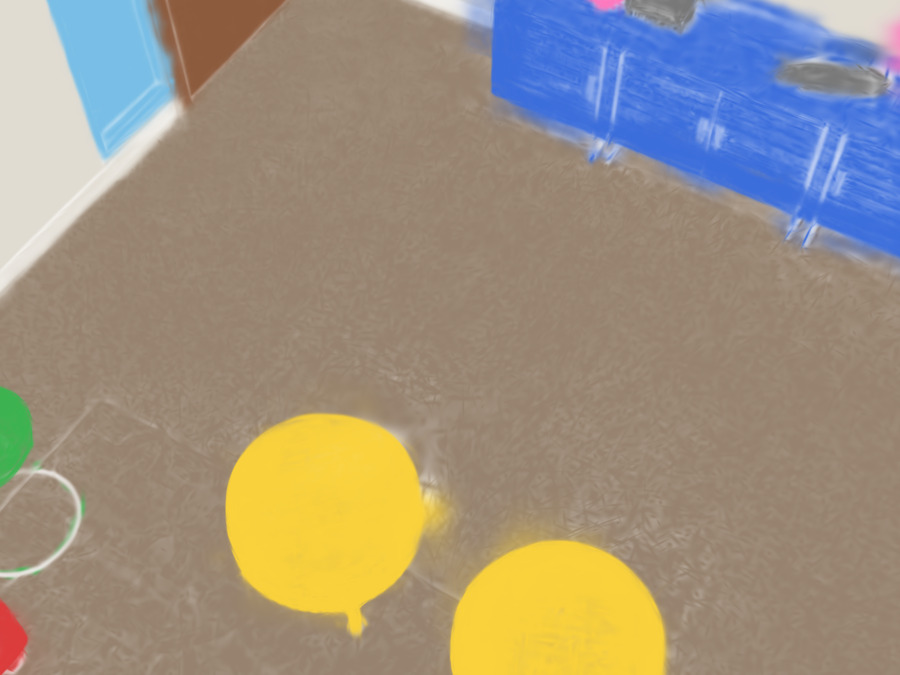}}\qgap
\qimg{\includegraphics{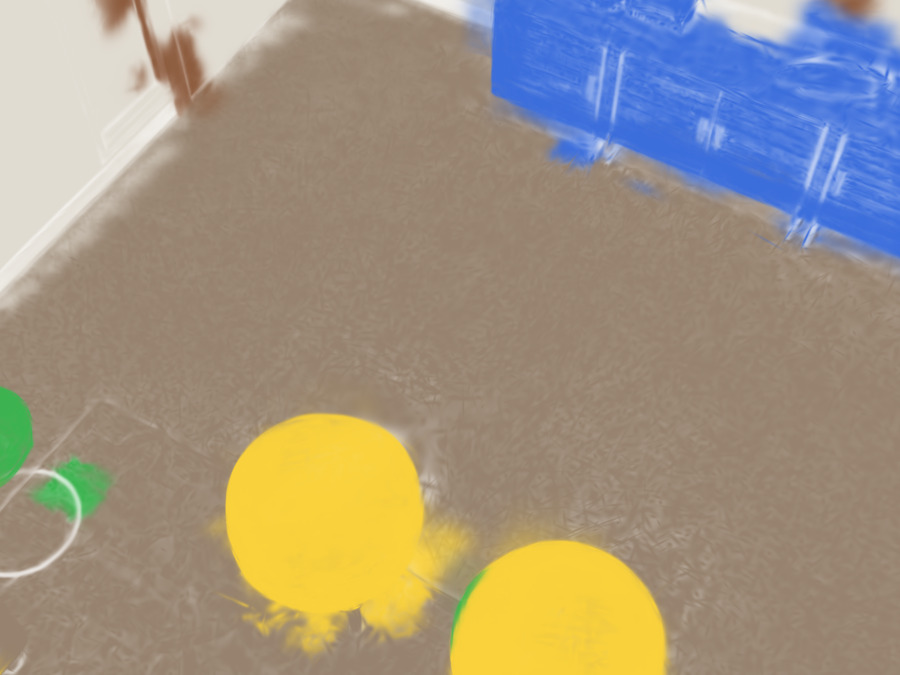}}\qgap
\qimg{\includegraphics{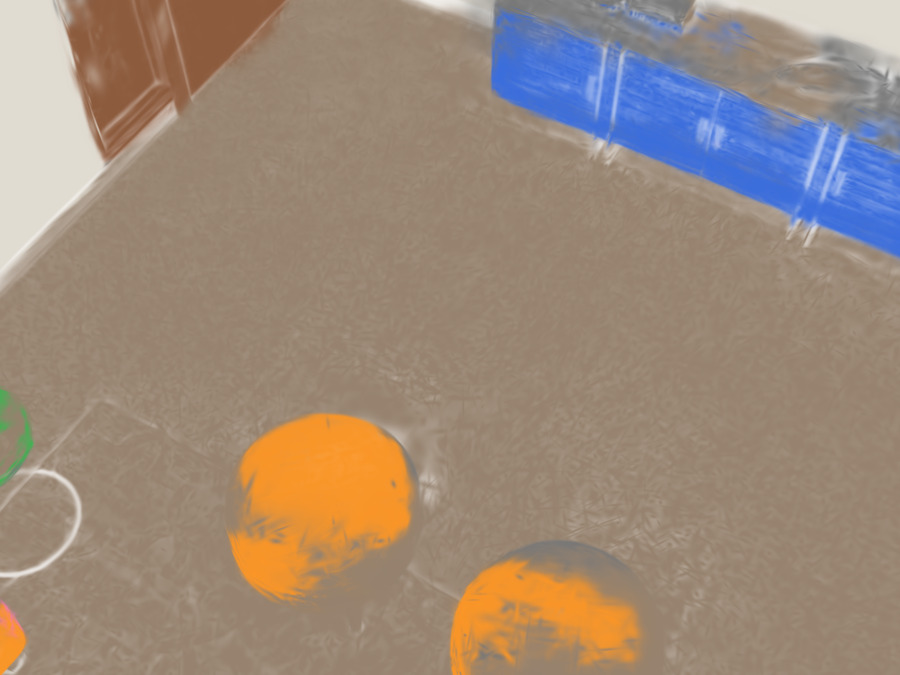}}\qgap
\qimg{\includegraphics{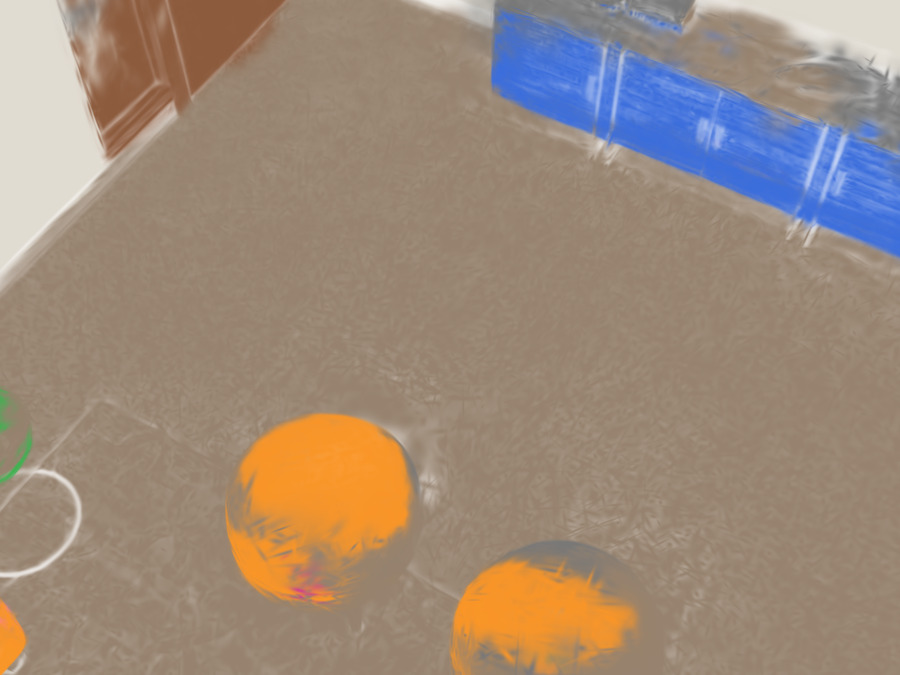}}\qgap
\qimg{\includegraphics{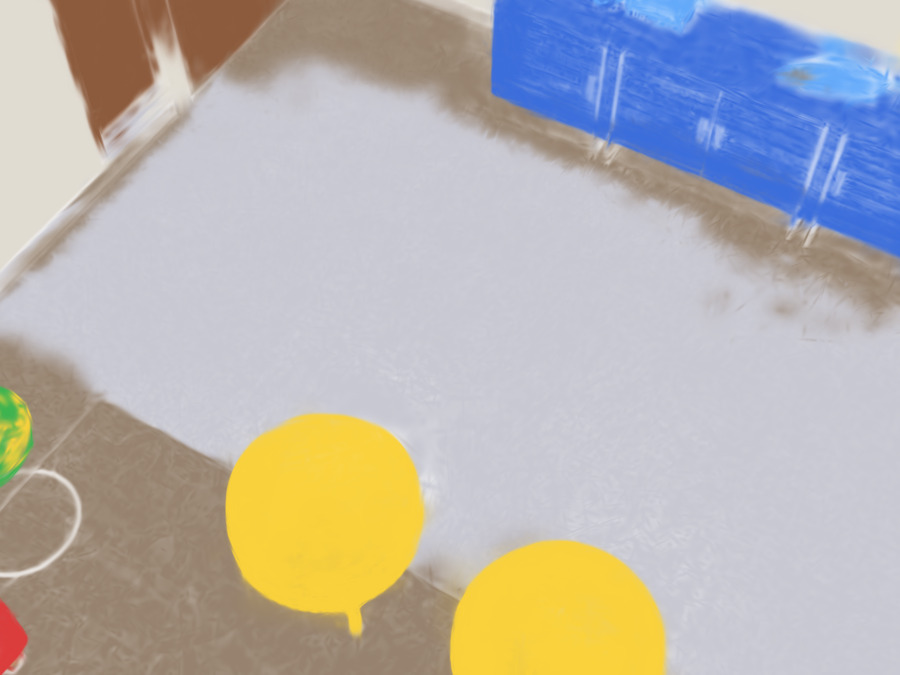}}\qrowskip
\qrow{Meeting room}%
\qimg{\includegraphics{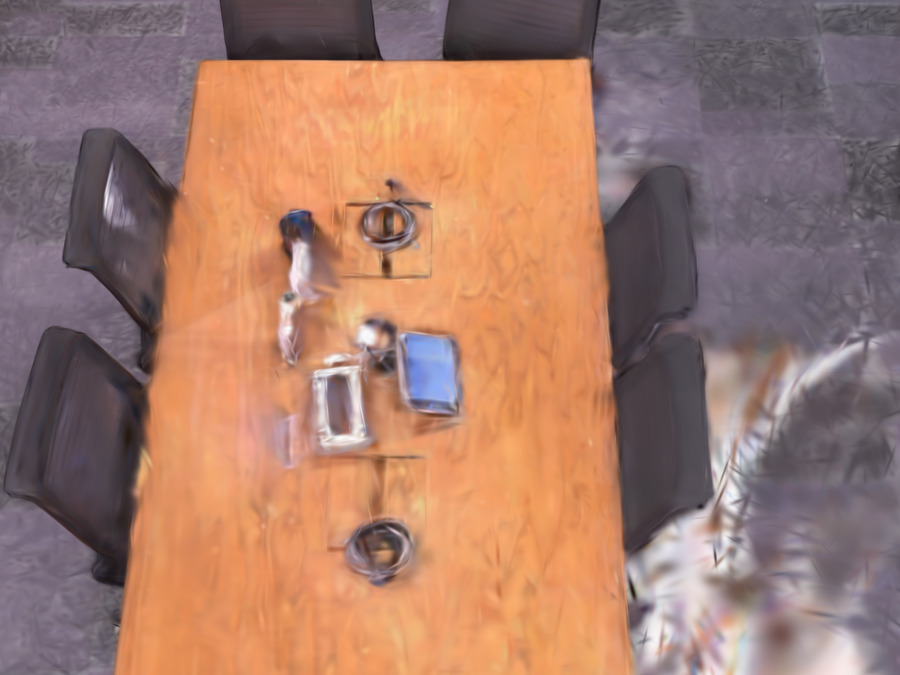}}\qgap
\qimg{\includegraphics{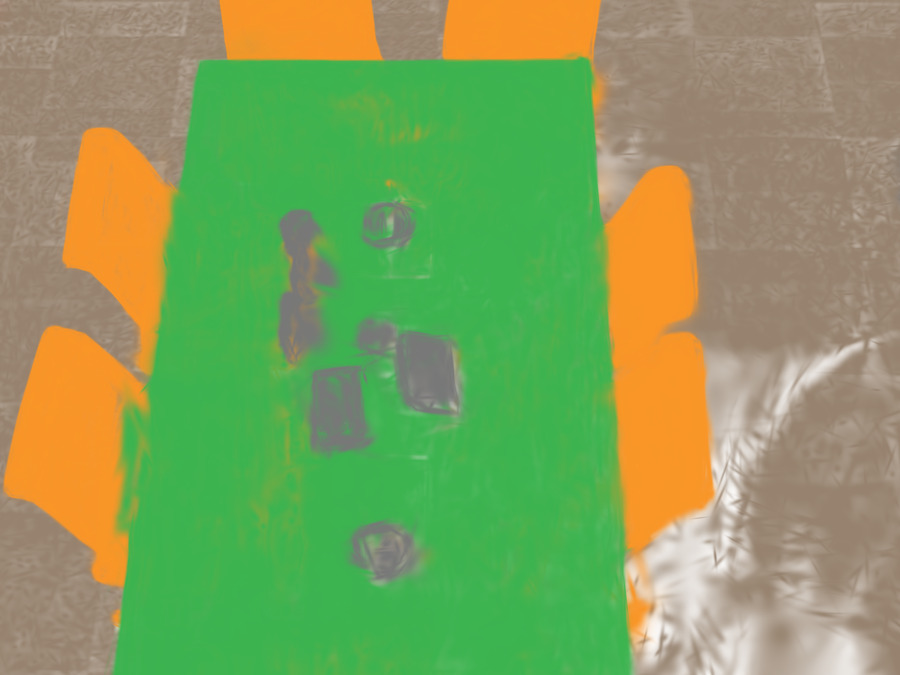}}\qgap
\qimg{\includegraphics{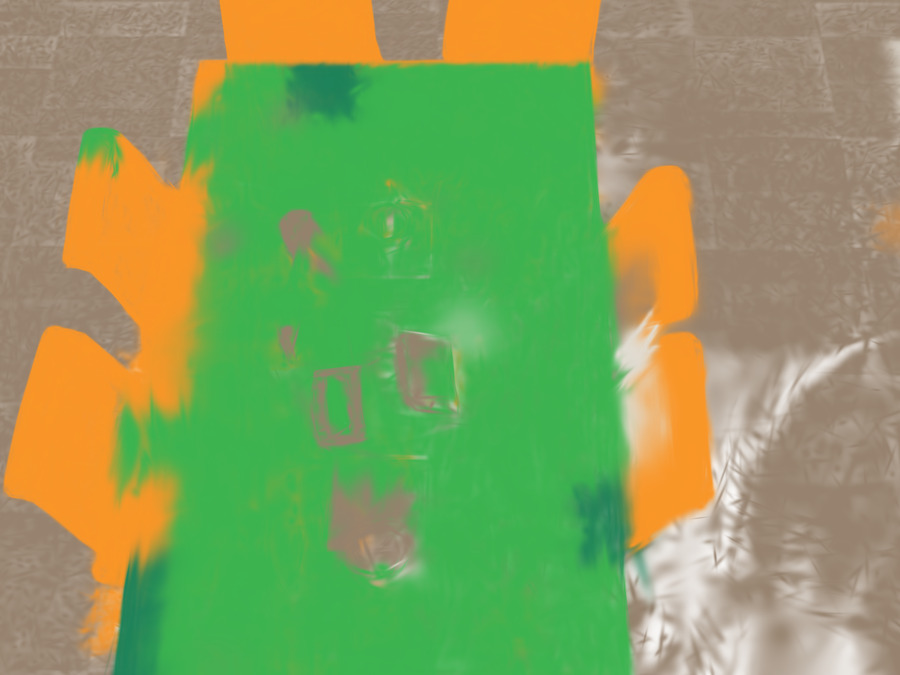}}\qgap
\qimg{\includegraphics{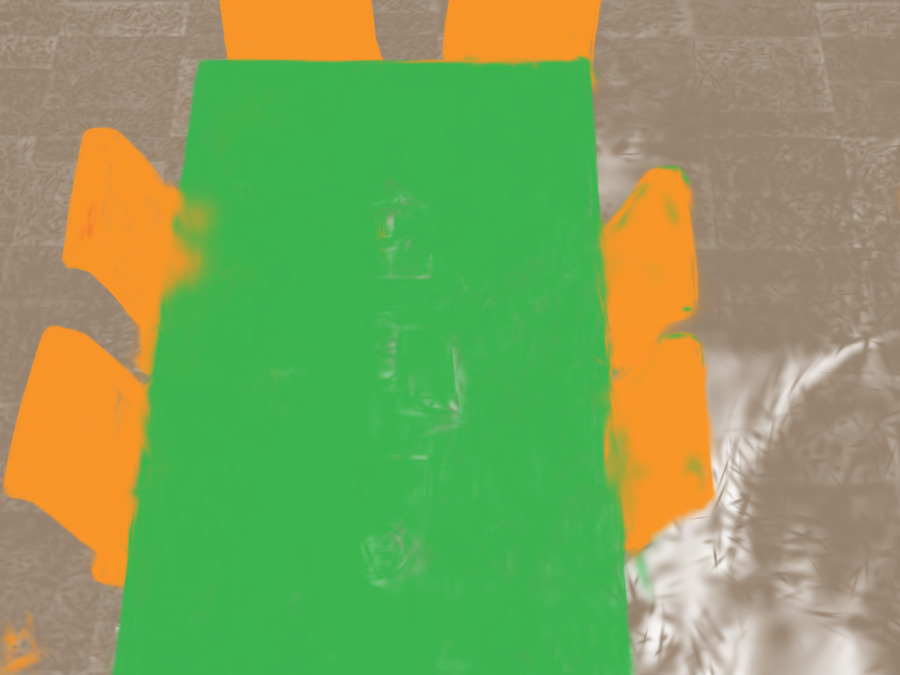}}\qgap
\qimg{\includegraphics{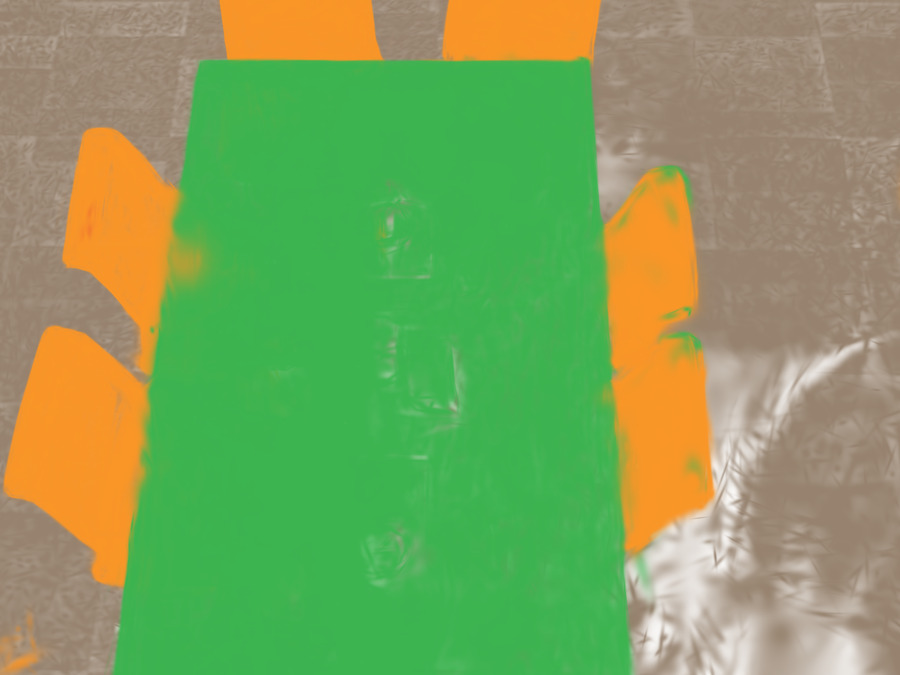}}\qgap
\qimg{\includegraphics{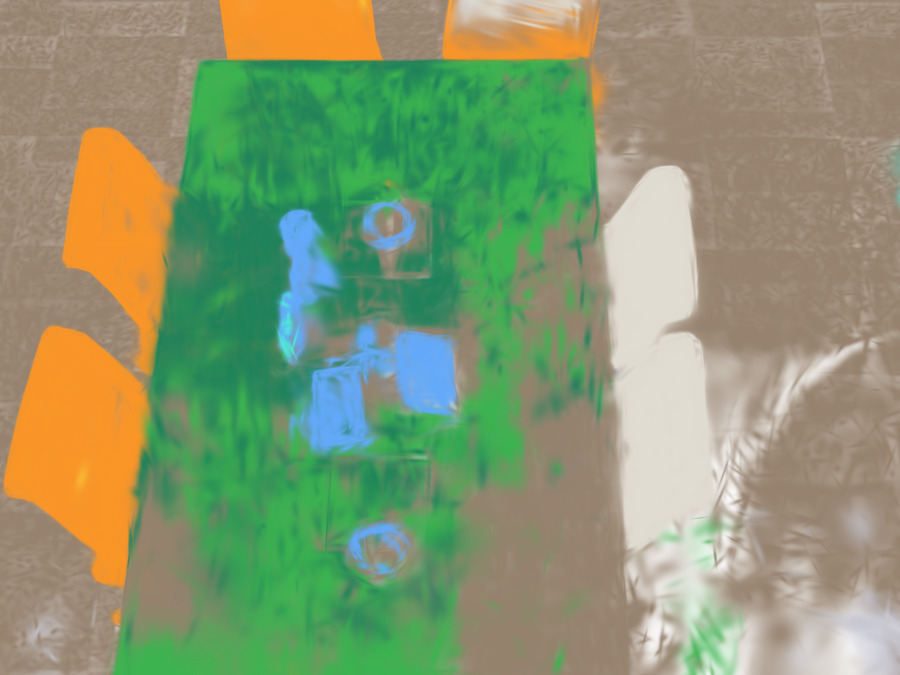}}\par
\caption{\textbf{Zero-shot generalization to Replica reconstructions.} All models are trained on composed 3D-FRONT alone and applied without fine-tuning. \textbf{Top}\,\,\method recognizes both ottomans of a reconstructed living room as stools, which IGGT and 3DGS-GBP label as chairs, and keeps the floor that SceneSplat assigns to the ceiling. \textbf{Bottom}\,\,In a reconstructed meeting room, it recovers the table and all surrounding chairs, where SceneSplat labels the tabletop items as cabinets and assigns wall labels to part of the surrounding floor surface.}
\label{fig:supp-zeroshot}
\end{figure*}

\begin{figure*}[t]
\centering
\setlength{\apxpw}{\dimexpr(\linewidth-20pt)/8\relax}%
\setlength{\tabcolsep}{0.5pt}\renewcommand{\arraystretch}{0.6}%
\begin{tabular}{@{}c@{\hspace{2pt}}cccccccc@{}}
\apxlabs & \apxcase{\includegraphics{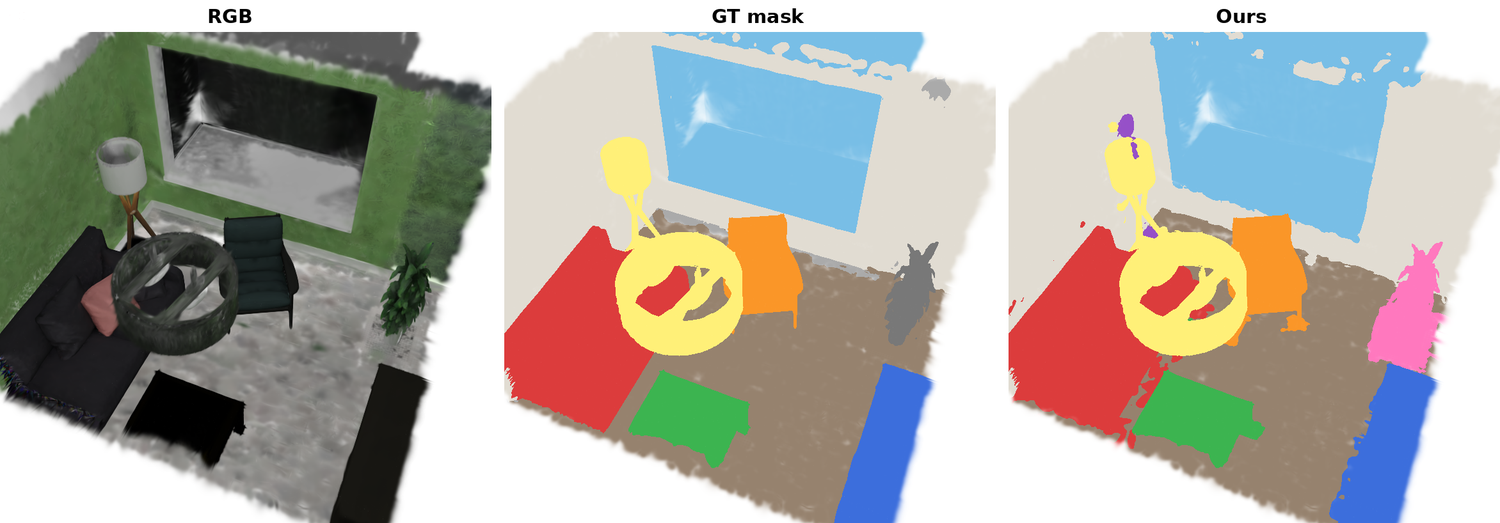}} & \apxcase{\includegraphics{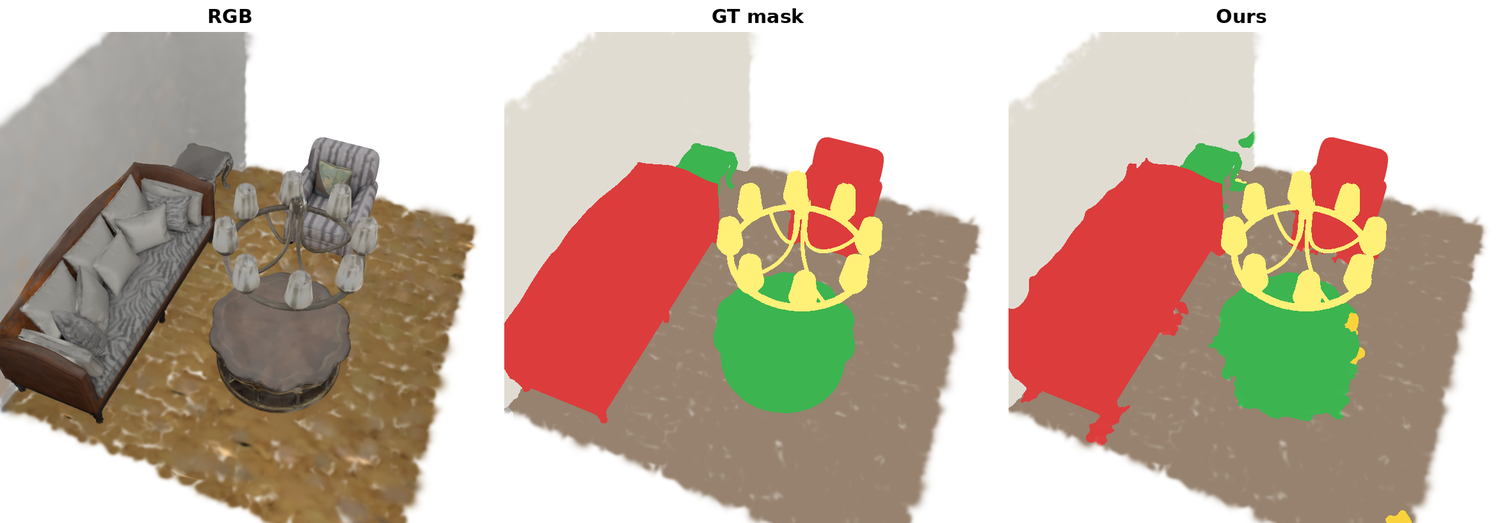}} & \apxcase{\includegraphics{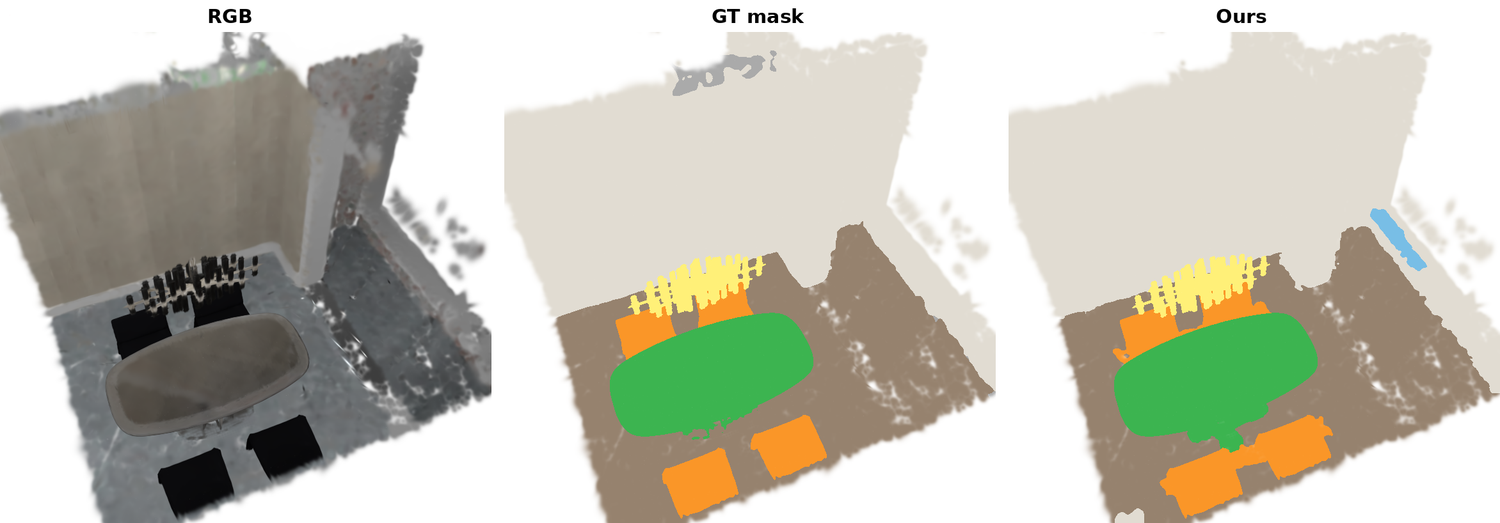}} & \apxcase{\includegraphics{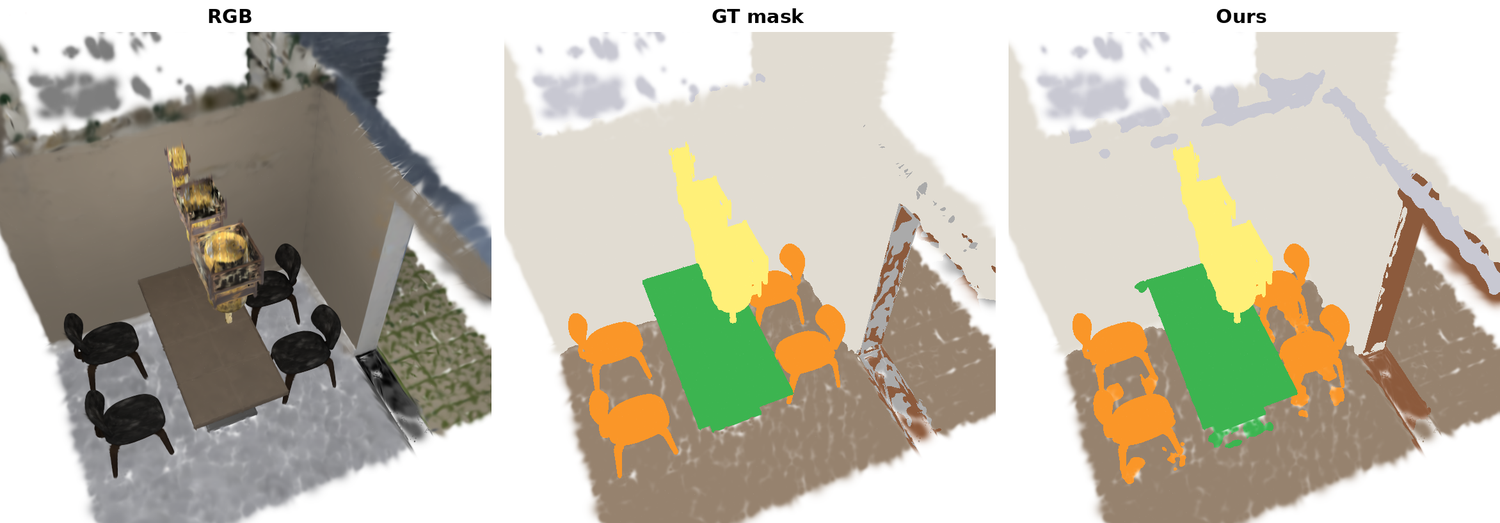}} & \apxcase{\includegraphics{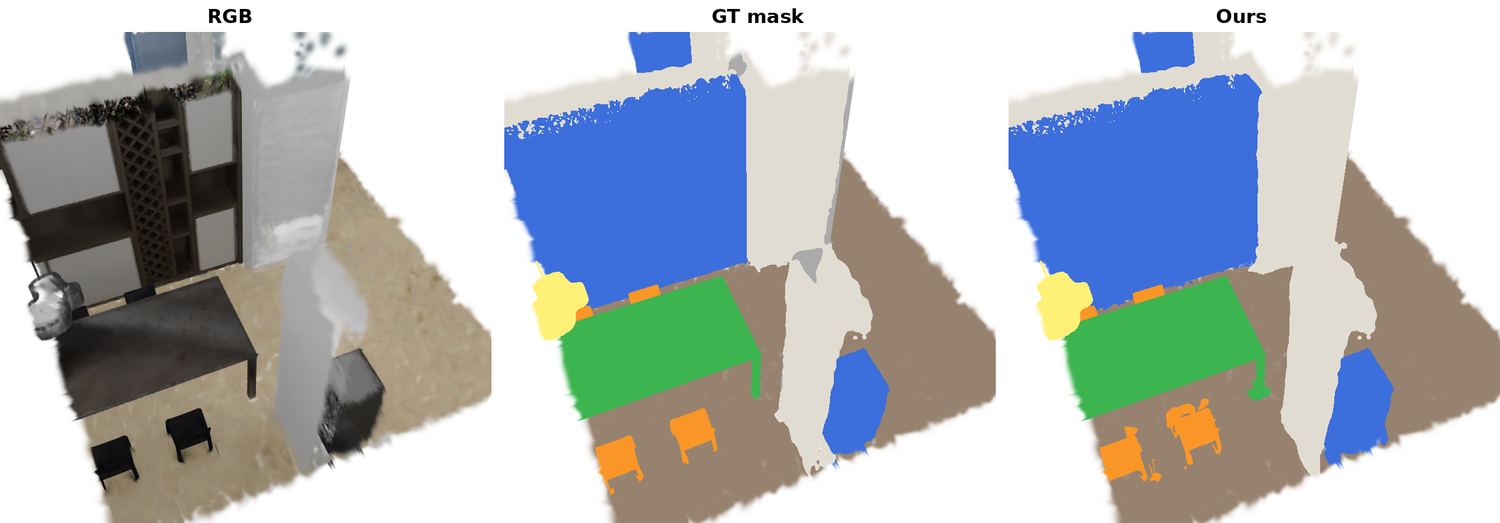}} & \apxcase{\includegraphics{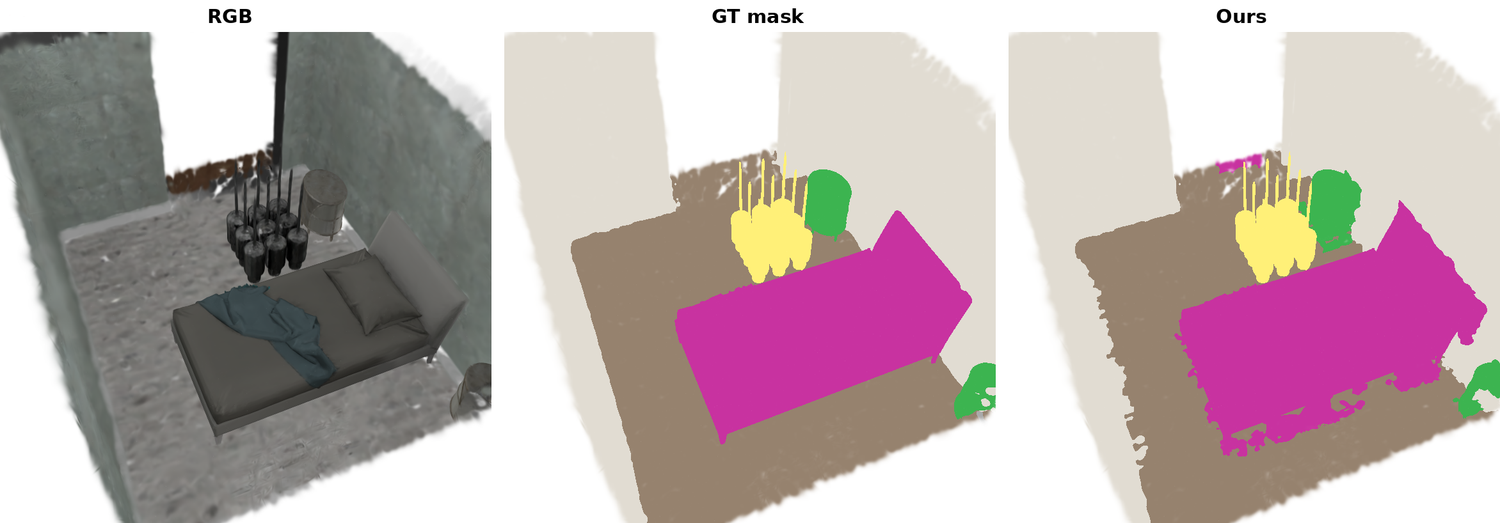}} & \apxcase{\includegraphics{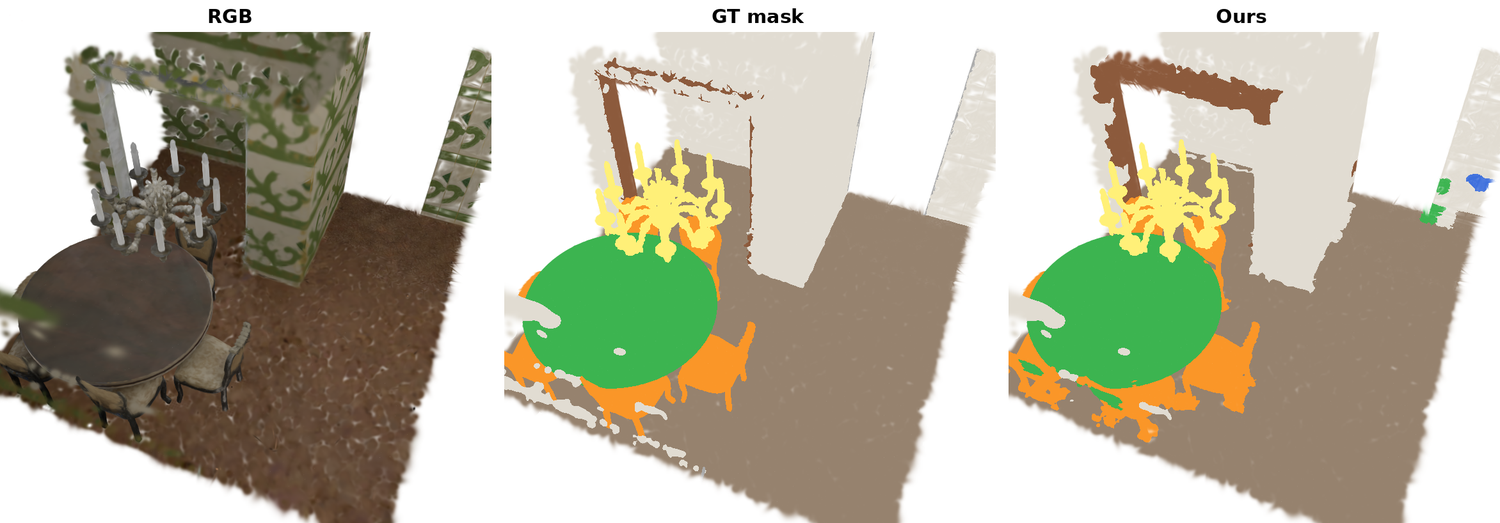}} & \apxcase{\includegraphics{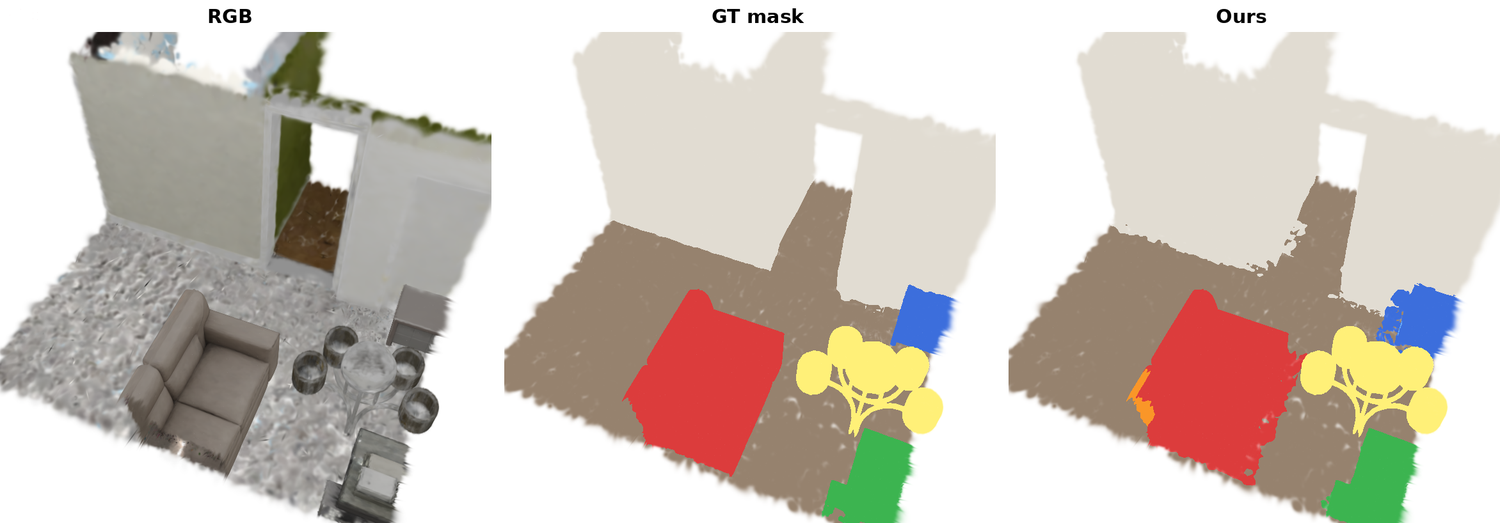}} \\
\end{tabular}
\caption{\textbf{Semantic understanding on held-out chunks.} RGB, ground truth, and \method predictions by teacher forcing, rendered from the same Gaussians and camera with the ceiling removed. Each column shows one chunk rendered from a shared viewpoint.}
\label{fig:supp-sem}
\end{figure*}

\begin{figure*}[t]
\centering
\setlength{\apxcw}{\dimexpr(\linewidth-16pt)/8\relax}%
\setlength{\tabcolsep}{0.5pt}\renewcommand{\arraystretch}{0.6}%
\begin{tabular}{@{}cccc@{\hspace{6pt}}cccc@{}}
\footnotesize Context & \footnotesize Ground truth & \footnotesize Completion 1 & \footnotesize Completion 2 &
\footnotesize Context & \footnotesize Ground truth & \footnotesize Completion 1 & \footnotesize Completion 2 \\[2pt]
\includegraphics[width=\apxcw]{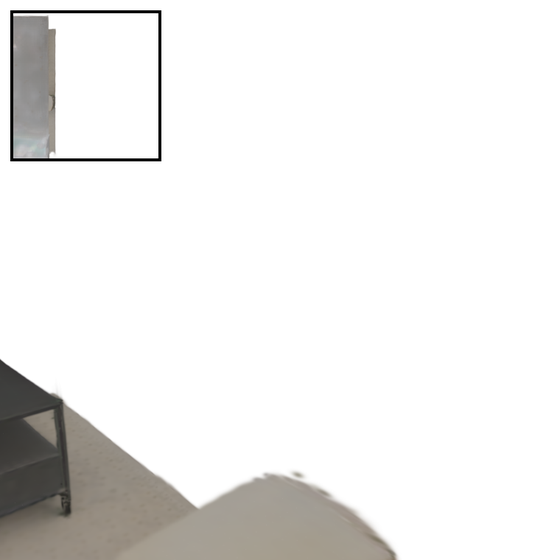} & \includegraphics[width=\apxcw]{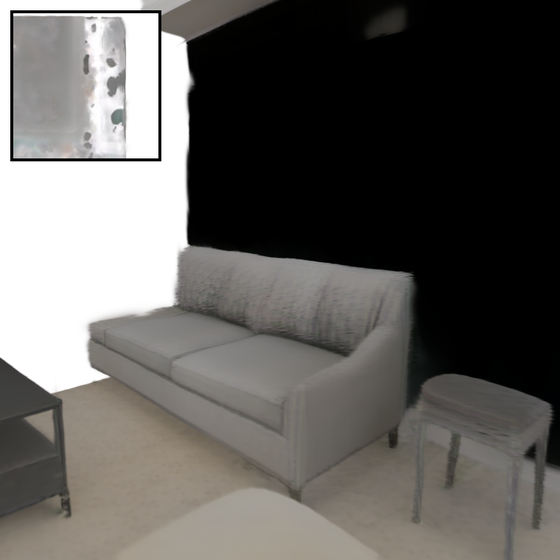} & \includegraphics[width=\apxcw]{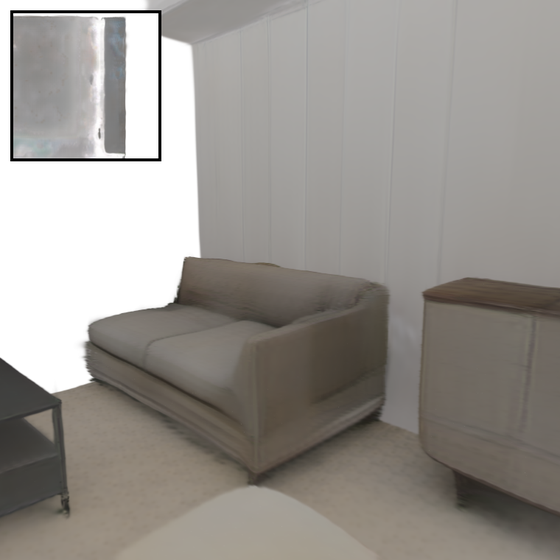} & \includegraphics[width=\apxcw]{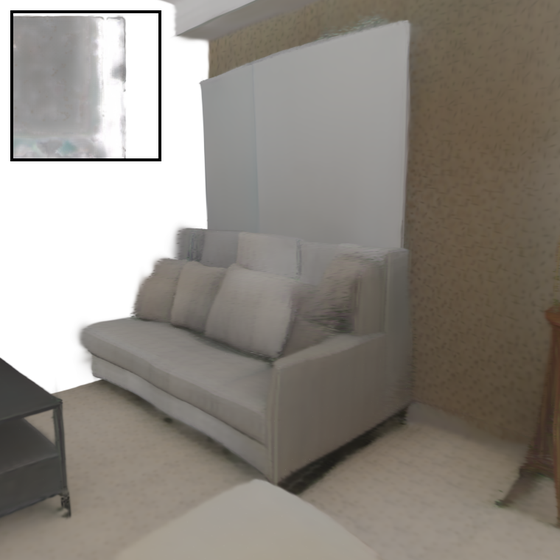} &
\includegraphics[width=\apxcw]{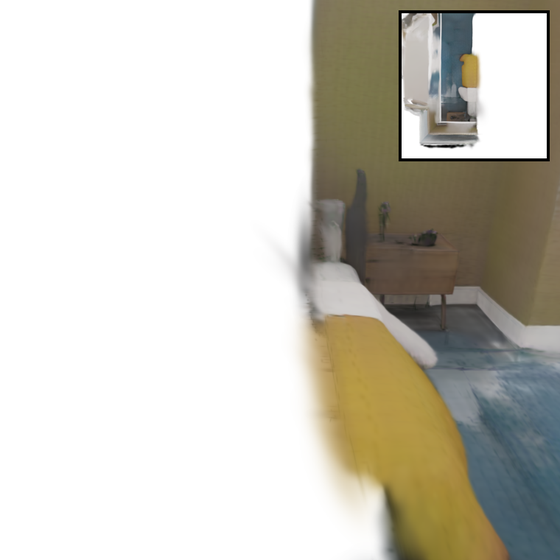} & \includegraphics[width=\apxcw]{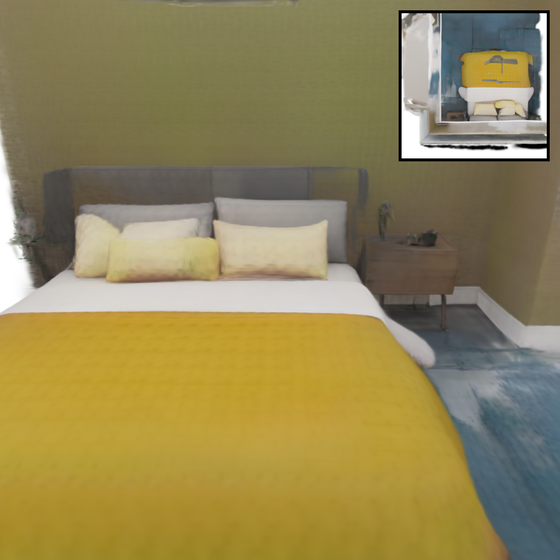} & \includegraphics[width=\apxcw]{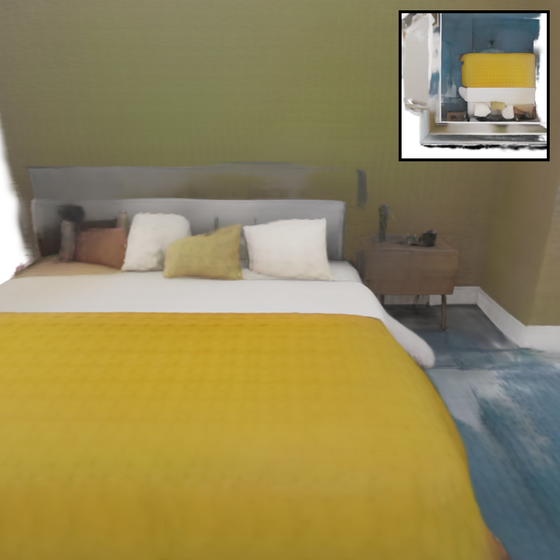} & \includegraphics[width=\apxcw]{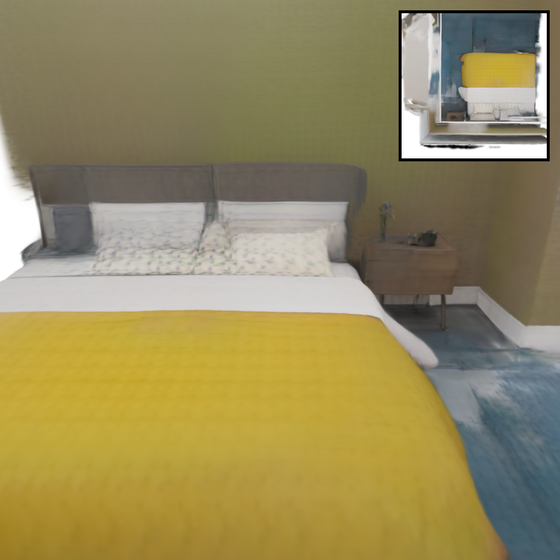} \\
\includegraphics[width=\apxcw]{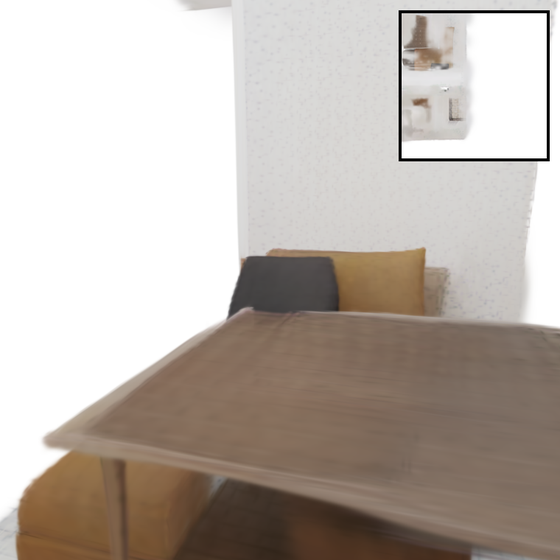} & \includegraphics[width=\apxcw]{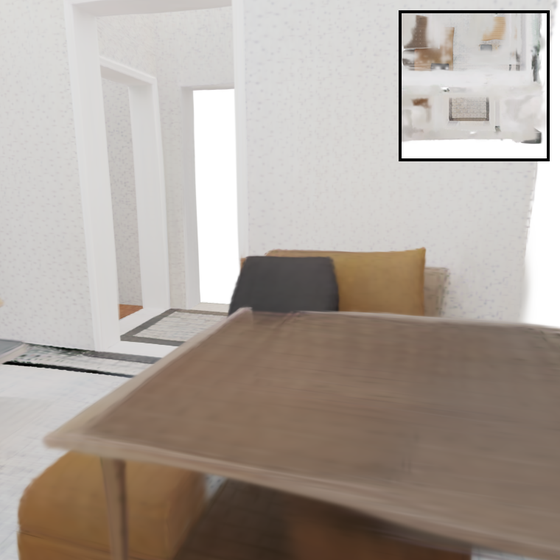} & \includegraphics[width=\apxcw]{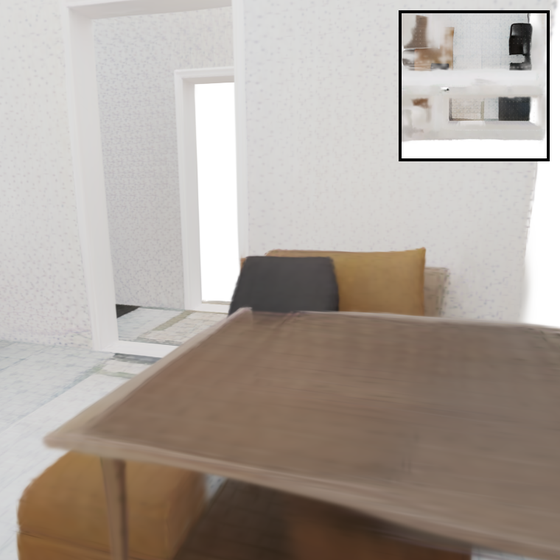} & \includegraphics[width=\apxcw]{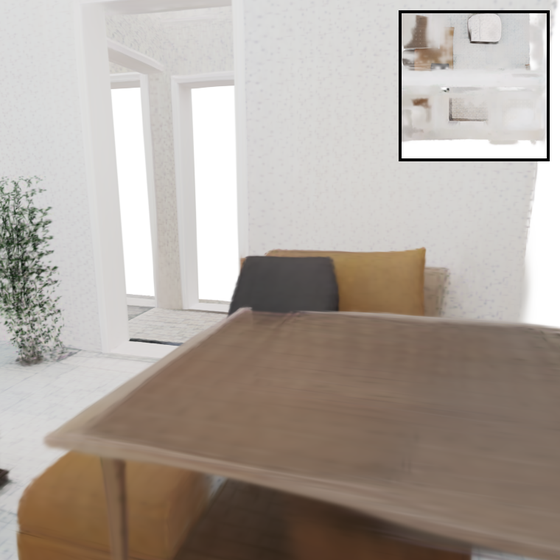} &
\includegraphics[width=\apxcw]{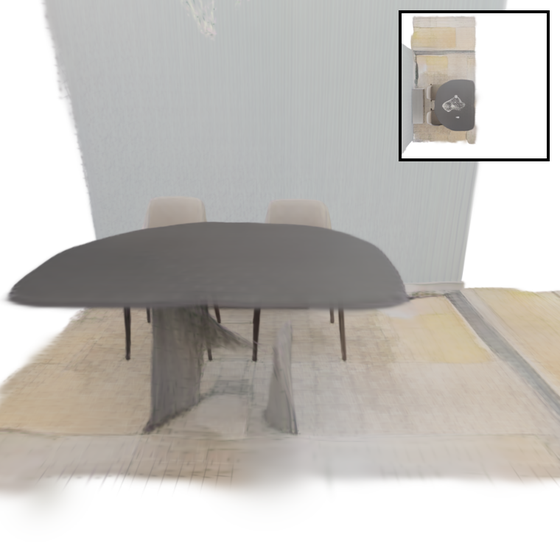} & \includegraphics[width=\apxcw]{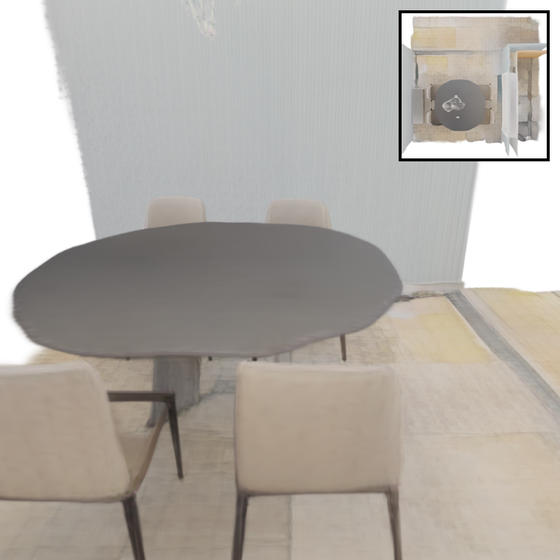} & \includegraphics[width=\apxcw]{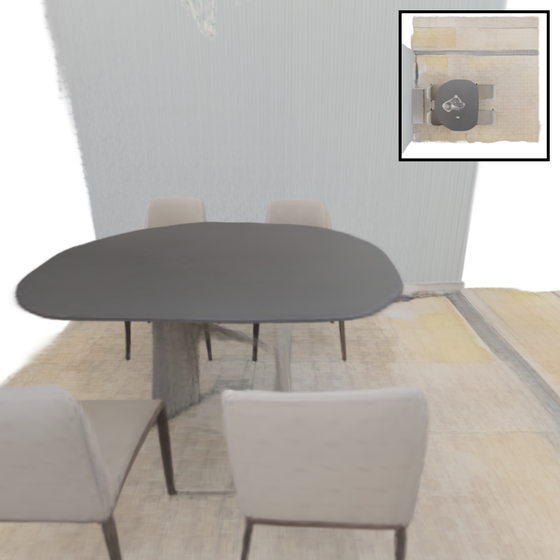} & \includegraphics[width=\apxcw]{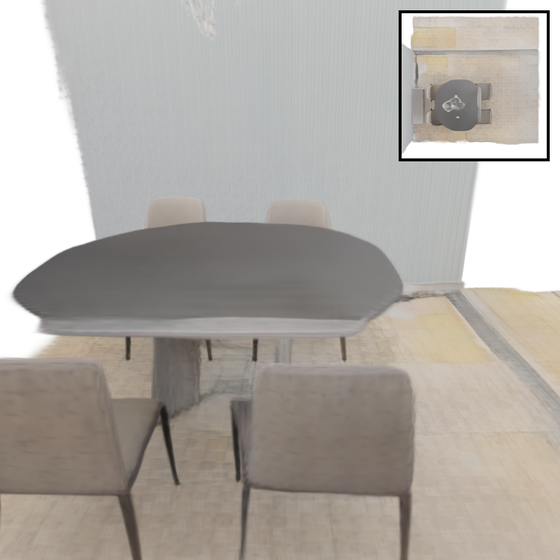} \\
\includegraphics[width=\apxcw]{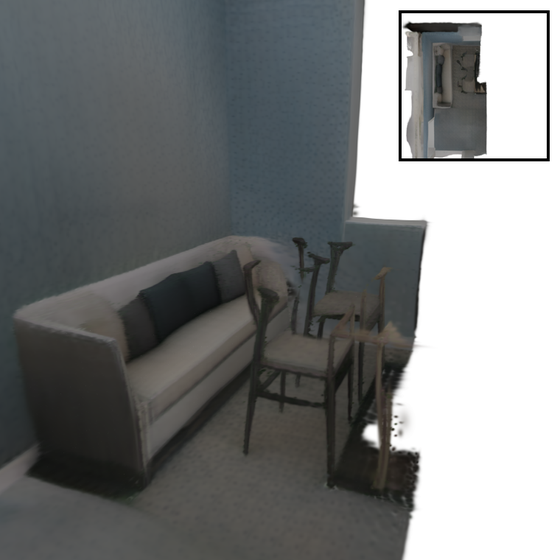} & \includegraphics[width=\apxcw]{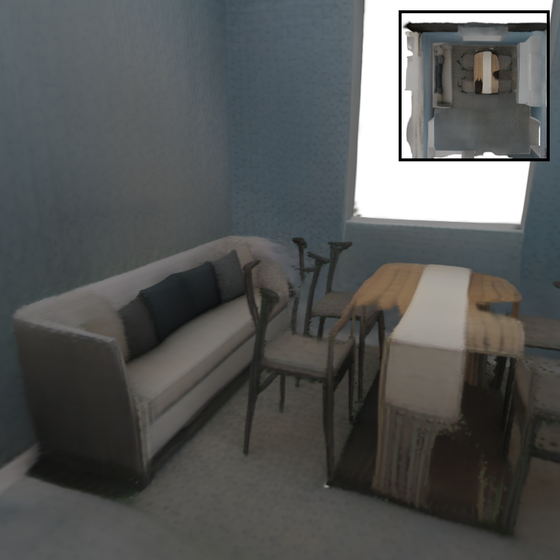} & \includegraphics[width=\apxcw]{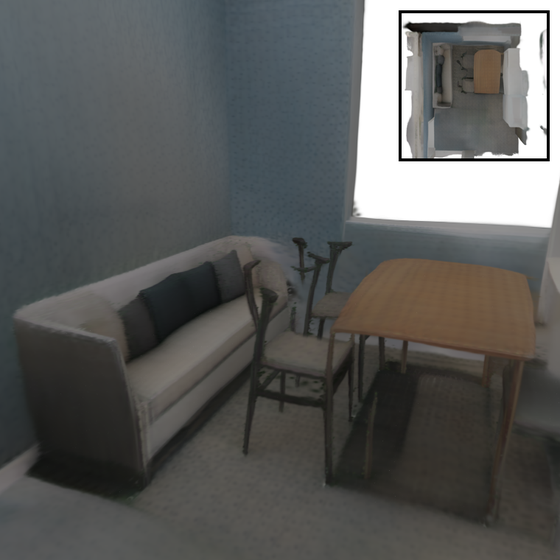} & \includegraphics[width=\apxcw]{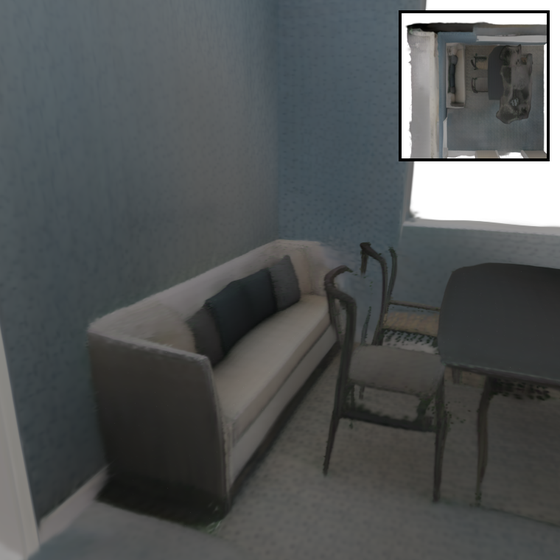} &
\includegraphics[width=\apxcw]{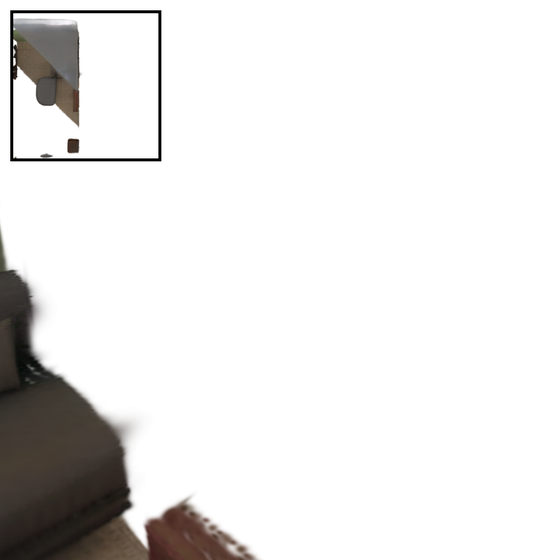} & \includegraphics[width=\apxcw]{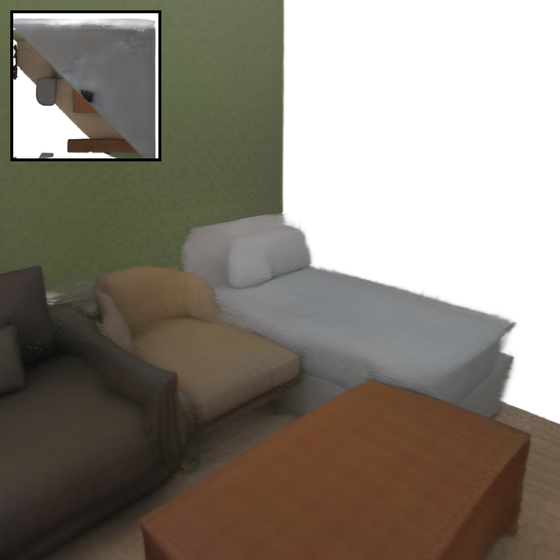} & \includegraphics[width=\apxcw]{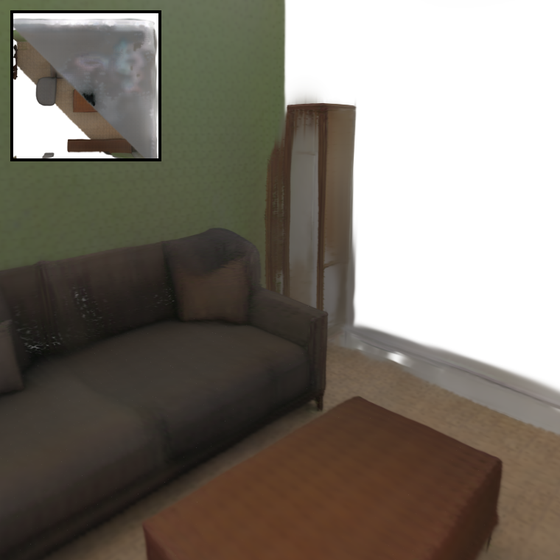} & \includegraphics[width=\apxcw]{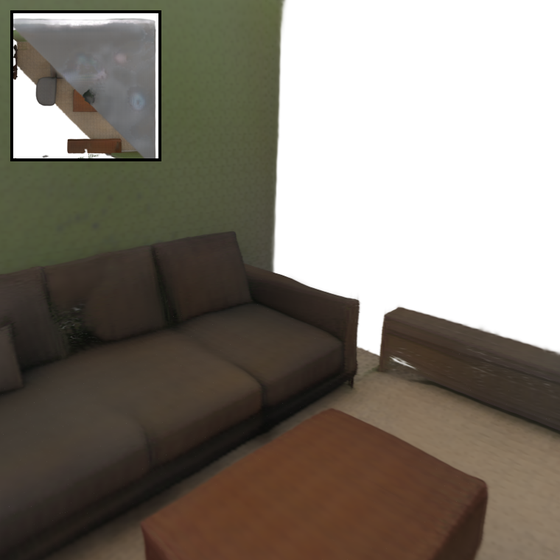} \\
\end{tabular}
\caption{\textbf{Scene completion from spatial context.} For each case, the context, the ground truth, and two completions by \method. The insets expose the spatial layouts of sampled continuations through top-down views with the ceiling removed.}
\label{fig:supp-cond}
\end{figure*}


\textbf{Semantic evaluation.}
All methods in \cref{tab:sem} are scored on the same 480 chunks of the original composed Gaussians, which come from 120 held-out houses with four $4\,\mathrm{m}$ chunks each. Every method is first reduced to one class label per reference Gaussian, and a single scorer then derives both the 3D and the 2D columns from these labels. Image-based methods receive RGB renderings of the reference Gaussians at $448^2$ from known cameras, and their per-pixel outputs are back-projected onto the reference Gaussians with gradient-based back-projection~\cite{joseph2025gradient}. Each Gaussian accumulates the pixel outputs over all views, weighting every pixel by the Gaussian's alpha-blending contribution to it, and the sum is then normalized by the Gaussian's total weight. Gaussians that receive no weight from any view carry no image evidence and are excluded from the scores of image-based methods. 3DGS-GBP and IGGT back-project LSeg~\cite{li2022language} features and assign each Gaussian the class whose name embedding has the highest cosine similarity to its feature. SegVGGT instead back-projects its per-pixel classes as one-hot vectors, and each Gaussian takes the class with the largest accumulated weight. Because the cameras and the geometry are given, no method relies on its own pose or depth estimates. \method labels the latent cells of the tokenized reference window in one teacher-forced pass, and each reference Gaussian takes the label of the $0.2\,\mathrm{m}$ cell that contains it. \Cref{fig:supp-sem} shows such predictions on eight further held-out chunks.

For the 3D columns, the per-Gaussian labels of every method are majority-voted within each $0.2\,\mathrm{m}$ latent cell. For the 2D columns, the predicted labels of every method and the reference labels are rasterized as one-hot vectors through the same reference Gaussians from the same 72 views per window, and each pixel takes the class with the largest blended weight. All 2D labels therefore share one geometry, including ours, which are rendered through the reference Gaussians rather than through Gaussians decoded by our model. The 72 views combine six free-space positions with six azimuths and two pitches of $-15^\circ$ and $+20^\circ$ and are rendered at $480^2$ pixels with a $90^\circ$ field of view. A pixel is scored when its rendered opacity exceeds 0.6 and its reference class is not excluded. LSeg has no 3D output and is therefore scored directly on its per-pixel predictions from RGB rendered with the same cameras and geometry.

\textbf{Hidden and visible Gaussians.}
\label{sec:supp-hidden}
For every held-out chunk, we decide for each reference Gaussian whether any rendered view of its house observes it. We project the center of the Gaussian into every view and compare its depth with the rendered depth at that pixel. The Gaussian passes the test in a view when the two depths agree within $5\,\mathrm{cm}$, which means that no other surface lies in front of it. A reference Gaussian is visible when it passes the test in at least one view and hidden when it passes in none of them, so the hidden set contains exactly the content that no view sees, such as the floor under a sofa or the back of a wardrobe. These labels are computed once on the reference Gaussians and are shared by every tokenizer in a comparison, so all tokenizers are evaluated on the same hidden and visible sets. After a tokenizer encodes and decodes the chunk, decoded Gaussians whose opacity does not exceed 0.15 are discarded, and a reference Gaussian counts as recalled when a remaining decoded Gaussian lies within $5\,\mathrm{cm}$ of its center. Hidden recall and visible recall are the recalled shares of the hidden and the visible reference Gaussians. The GaussianGPT row of \cref{tab:tokenizer} uses the released tokenizer without fine-tuning, and the \emph{w/ our data} row fine-tunes it on the same composed scenes with a training budget matched to ours but without $\mathcal{L}_{\mathrm{attr}}$.

\textbf{Generation baselines.}
The comparisons in \cref{tab:gen} include released models and a matched-data control. GaussianGPT~\cite{von2026gaussiangpt} and WorldGrow~\cite{li2026worldgrow} use their released weights. GaussianGPT \emph{w/ our data} fine-tunes both its tokenizer and transformer on the same composed scenes with the same initialization and a training budget matched to \method. It corresponds to the first training configuration in \cref{tab:factor}, isolating gains beyond the data and fine-tuning protocol. The additional examples in \cref{fig:supp-cond} show two completions per context to illustrate the variation in sampled scene continuations.

\textbf{Zero-shot Replica scenes.}
\label{sec:supp-replica}
Replica~\cite{straub2019replica} provides high-fidelity reconstructions of real indoor spaces, and the RGB-D frames we use are rendered from these reconstructions. The Replica scenes of \cref{fig:zeroshot,fig:supp-zeroshot} are fitted with the Gaussian fitter of the training data. We use the Replica sequences of the NICE-SLAM release~\cite{zhu2022nice} and keep every fifth frame, which gives 400 rendered RGB-D frames with poses per scene. RGB and depth are resampled to one centered pinhole camera and transformed into the training frame, with $z$ pointing up, metric units, the floor at $z=0$, and walls aligned with the $x$ and $y$ axes. The yaw is estimated automatically from a histogram of surface normals. Each scene is fitted with the empty-room recipe of \cref{sec:supp-data} on the same $2.5\,\mathrm{cm}$ grid for 35,000 iterations, initialized from back-projected depth instead of a room mesh. Held-out PSNR is 34--42\,dB, so the fitted Gaussians closely reproduce the reconstructions.

\section{Component decomposition}
\label{sec:supp-edit}


\textbf{Semantic selection and geometric refinement.}
Predicted categories identify the content to operate on, and spatial connectivity separates components within each category. Gaussian centers are voxelized onto a $0.10\,\mathrm{m}$ occupancy grid, with face-sharing occupied voxels forming 6-connected components. An empty voxel therefore separates neighboring components. After discarding small components, we select the largest valid component of the user-specified category. A single boundary expansion includes adjacent Gaussians outside the floor, wall, and ceiling classes, refining the selection around thin parts such as legs and fringes while preserving room structure. Removal deletes the selected Gaussians, rotation turns them about the vertical axis, and duplication copies them to a noncolliding offset. Selection and refinement run automatically from the category name and predicted labels, and each operation modifies the selected component while leaving the remaining scene Gaussians in place.

\textbf{Nearby instances of one category.}
For chairs and stools arranged around a table or in a row, geometric refinement also separates adjacent instances within a connected region. Components wider than a single instance are split by ground-plane $k$-means, with $k$ set by the number of instance footprints that fit inside the component. This refinement separates nearby objects that share a semantic category.

\textbf{Instance separation.}
Because generated scenes do not carry instance ground truth, we evaluate our decomposition procedure on held-out 3D-FRONT houses from the semantic evaluation split, where every placed asset retains its object identity. Each sample is a $4\,\mathrm{m}$ window corresponding to the $20\times 20\times 20$ latent chunk processed by the model. The model reads ground-truth tokens under teacher forcing using the same semantic readout that labels generated scenes, and the tokenizer decodes the tokens into Gaussians that each inherit the identity of the nearest reference Gaussian within $6\,\mathrm{cm}$. An object is eligible when it belongs to an editable category, lies fully inside the window with $0.10\,\mathrm{m}$ clearance, and contains at least $500$ reference Gaussians. Visiting houses and window positions in fixed random orders, we take one window per house that contains at least two eligible objects of the same category and score every eligible instance, yielding $327$ objects in $100$ windows from $100$ held-out houses, which we group by distance to the nearest same-category neighbor. An object counts as separated when a single editable component of its category reaches an intersection over union of at least $0.5$ over its decoded Gaussians, and as merged when the editable component overlapping it most draws at least $20\%$ of its Gaussians from another object of the same category. As reported in \cref{tab:supp-instance}, the procedure separates $83.8\%$ of all evaluated objects and $87.6\%$ of objects with no same-category neighbor within $50\,\mathrm{cm}$, without a single merge in that group. Even when same-category objects touch within $10\,\mathrm{cm}$, the ground-plane $k$-means split separates more than two thirds of them. The remaining $30$ objects that are neither separated nor merged fall into three outcomes. For $14$, a connected component of their category matches them before the ground-plane split, and the size, floor, or minimum-count test then splits or rejects that component. Another $7$ match no connected component of their category at an intersection over union of $0.5$, and $9$ carry their category on fewer than half of their Gaussians. Across categories, chairs, the most frequent class, are separated in $146$ of $158$ cases, sofas in $15$ of $17$, tables in $46$ of $55$, and cabinets in $53$ of $79$, while all $6$ beds, $5$ of $7$ shelves, and $3$ of $5$ stools are separated.

\par\medskip\noindent\begin{minipage}{\columnwidth}
\centering
\captionof{table}{\textbf{Instance separation by distance to the nearest same-category object.} Separation rates on 327 held-out objects with 95\% Wilson intervals, and the number of objects merged with a same-category~neighbor.}
\label{tab:supp-instance}
\footnotesize
\setlength{\tabcolsep}{2.5pt}
\begin{tabular}{@{}lccc@{}}
\toprule
Same-category neighbor & Separated & 95\% CI & Merged \\
\midrule
All objects & 274/327, 83.8\% & [79.4, 87.4] & 23/327 \\
\midrule
Beyond $50\,\mathrm{cm}$ & 113/129, 87.6\% & [80.8, 92.2] & 0/129 \\
$10$ to $50\,\mathrm{cm}$ & 113/130, 86.9\% & [80.1, 91.7] & 8/130 \\
Within $10\,\mathrm{cm}$ & 48/68, 70.6\% & [58.9, 80.1] & 15/68 \\
\bottomrule
\end{tabular}
\end{minipage}\par\medskip

\textbf{Exposed surfaces after removal.}
To verify quantitatively that our model generates complete hidden surfaces beneath the furniture it places, we evaluate the floor exposed after removing objects from generated scenes, where each scene serves as its own reference because novel generations have no ground truth. We draw $100$ scene chunks at random from the held-out test split, give the model about the first third of each token sequence, and let it generate the rest. Editable objects are found by our component editing procedure from the semantic labels that the model predicts for its own generated tokens, and an object is scored only when at least $97\%$ of its Gaussians lie in the generated part of the scene, so that every evaluated object was synthesized by the model. Of the $862$ editable objects in the $100$ continuations, $251$ qualify, and removal deletes the refined object together with the Gaussians beneath its legs as in \cref{fig:edit}. We define the footprint of an object as the set of $10\,\mathrm{cm}$ floor cells beneath its deleted Gaussians and the reference ring as the set of cells $10$ to $30\,\mathrm{cm}$ around the footprint that lie under no other editable object. Taking the median height of the floor Gaussians in the ring as the local floor height, a cell counts as covered when a remaining Gaussian lies within $5\,\mathrm{cm}$ of that height. Each object is scored against three criteria, requiring the footprint to be covered at least $0.9$ times as fully as the ring for no hole, remaining Gaussians of the object category more than $3\,\mathrm{cm}$ above the footprint floor to amount to at most $5\%$ of the deleted Gaussians for no residue, and the mean color of the exposed floor to differ from the mean floor color in the ring by at most $10$ CIELAB $\Delta E$ units for color match. As reported in \cref{tab:supp-exposed}, $94.0\%$ of removed objects leave no hole and $94.4\%$ leave no residue, reflecting that the model, trained on complete composed targets, generates the floor beneath the furniture it places. The exposed floor also matches the surrounding floor color within $10\,\Delta E$ for $75.3\%$ of removed objects.

\par\medskip\noindent\begin{minipage}{\columnwidth}
\centering
\captionof{table}{\textbf{Exposed floor quality after object removal in generated scenes.} Pass rates across 251 synthesized objects in 100 generated continuations with 95\% Wilson intervals.}
\label{tab:supp-exposed}
\footnotesize
\setlength{\tabcolsep}{6pt}
\begin{tabular}{@{}lcc@{}}
\toprule
Check & Passed & 95\% CI \\
\midrule
No hole & 236/251, 94.0\% & [90.4, 96.3] \\
No residue & 237/251, 94.4\% & [90.9, 96.6] \\
Color match, $\Delta E \le 10$ & 189/251, 75.3\% & [69.6, 80.2] \\
\bottomrule
\end{tabular}
\end{minipage}\par\medskip

\fi

\end{document}